\documentclass{article}

\usepackage{microtype}
\usepackage{amsmath}
\usepackage{amssymb}
\usepackage{graphicx}
\usepackage{booktabs}
\usepackage{longtable}
\usepackage{xspace}
\usepackage{xcolor}
\usepackage{array}
\usepackage{multirow}
\usepackage{hyperref}
\usepackage{xurl}            %

\usepackage[accepted]{mlsys2025}
\makeatletter
\renewcommand{\Notice@String}{Preprint.}
\makeatother
\usepackage{enumitem}
\setlist[itemize]{leftmargin=1.2em, topsep=2pt, itemsep=2pt, parsep=0pt, partopsep=0pt}
\usepackage[capitalise,noabbrev]{cleveref}

\hypersetup{
  pdfstartview={Fit},
  pdfpagelayout={SinglePage}
}

\newcommand{\vllm}{vLLM\xspace}
\newcommand{\sglang}{SGLang\xspace}
\newcommand{\hf}{Hugging Face Transformers\xspace}
\newcommand{\hfshort}{Hugging Face\xspace}

\newcommand{\sys}{\textsc{NNbench}\xspace}
\newcommand{\nnsight}{NNsight\xspace}
\newcommand{\ndif}{NDIF\xspace}
\newcommand{\transformerlens}{TransformerLens\xspace}
\newcommand{\tlvllm}{TransformerLens\xspace}
\newcommand{\pyvene}{pyvene\xspace}

\newcommand{\interpengine}{interp-engine\xspace}
\newcommand{\vllmlens}{vLLM-Lens\xspace}
\newcommand{\vllmhook}{vLLM-Hook\xspace}
\newcommand{\mia}{MIA\xspace}
\newcommand{\easysteer}{EasySteer\xspace}
\newcommand{\dmilib}{DMI-Lib\xspace}
\newcommand{\xmix}{xMIx\xspace}
\newcommand{\nnterp}{nnterp\xspace}
\newcommand{\tdhook}{TDHook\xspace}

\newcommand{\causalab}{CausaLab\xspace}

\newcommand{\counterfact}{CounterFact\xspace}
\newcommand{\mibioi}{MIB IOI\xspace}
\newcommand{\wikitext}{WikiText\xspace}
\newcommand{\ultrachat}{UltraChat-200k\xspace}
\newcommand{\wikitextraw}{WikiText-103\xspace}

\newcommand{\llamaseventy}{Qwen2.5-72B-Instruct\xspace}
\newcommand{\qwenseven}{Qwen2.5-7B-Instruct\xspace}
\newcommand{\qwenfourteen}{Qwen2.5-14B-Instruct\xspace}
\newcommand{\qweneight}{Qwen3-8B\xspace}
\newcommand{\qwenthirtytwo}{Qwen3-32B\xspace}
\newcommand{\qwenseventytwo}{Qwen2.5-72B-Instruct\xspace}
\newcommand{\qwenthreefive}{Qwen3.5-4B\xspace}
\newcommand{\nemotronthirty}{Nemotron-3-Nano-30B-A3B\xspace}

\newcommand{\gemmascope}{Gemma Scope\xspace}

\newcommand{\mlperf}{MLPerf Inference\xspace}

\newcommand{\tp}{\textnormal{TP}\xspace}
\newcommand{\pp}{\textnormal{PP}\xspace}
\newcommand{\sae}{\textnormal{SAE}\xspace}
\newcommand{\das}{\textnormal{DAS}\xspace}

\definecolor{suppbg}{HTML}{E6F4EA}
\definecolor{suppfg}{HTML}{137333}
\definecolor{partbg}{HTML}{FEF3C7}
\definecolor{partfg}{HTML}{B45309}
\definecolor{failbg}{HTML}{FCE8E6}
\definecolor{failfg}{HTML}{C5221F}
\newcommand{\cmark}{{\setlength{\fboxsep}{1.5pt}\colorbox{suppbg}{\makebox[1.5em][c]{\textcolor{suppfg}{\textbf{$\checkmark$}}}}}}
\newcommand{\pmark}{{\setlength{\fboxsep}{1.5pt}\colorbox{partbg}{\makebox[1.5em][c]{\textcolor{partfg}{\textbf{$\circ$}}}}}}
\newcommand{\xmark}{{\setlength{\fboxsep}{1.5pt}\colorbox{failbg}{\makebox[1.5em][c]{\textcolor{failfg}{\textbf{$\times$}}}}}}
 
\newcommand{\mytitle}{\sys: Benchmarking White-Box Interpretability Systems}

\mlsystitlerunning{\mytitle}

\begin{document}

\twocolumn[
\mlsystitle{\mytitle}

\begin{mlsysauthorlist}
\mlsysauthor{Zikai Wang}{neu}
\mlsysauthor{Jaden Fried Fiotto-Kaufman}{neu}
\mlsysauthor{Adam Belfki}{neu}
\mlsysauthor{Gabriele Sarti}{parallax}\\
\mlsysauthor{Emma Bortz}{neu}
\mlsysauthor{Cheng Tan}{neu}
\mlsysauthor{David Bau}{neu}
\end{mlsysauthorlist}

\mlsysaffiliation{neu}{Northeastern University}
\mlsysaffiliation{parallax}{Parallax}
\mlsyscorrespondingauthor{Zikai Wang}{wang.zikai1@northeastern.edu}

\mlsyskeywords{Interpretability, LLM serving, Benchmark}

\vskip 0.3in

\begin{abstract}
White-box interpretability methods inspect and modify the internal activations of large language
models (LLMs) to localize computations, monitor safety, and steer generation.
Driven by strong community demand, several systems now bring such interpretability to production inference engines.
However, our survey of 156 interpretability works (2017--2026) and 12 existing interpretability systems reveals a gap between today's system capabilities and workload requirements.
To characterize this gap, we present \sys,
    the first benchmark for white-box interpretability serving systems
    to systematically capture the workloads identified in our survey
    through four primitive operations (\emph{readout}, \emph{edit},
    \emph{gradient}, and \emph{record}) and four arrival patterns.
We evaluate six interpretability systems using \sys on models ranging from 4B to 72B parameters under realistic variable-length serving feeds (\ultrachat with 64-step decode and uncropped \wikitextraw) and $K$-layer cardinality sweeps.
Our evaluation yields three findings.
(1)~No evaluated serving system supports all 14 workloads: engine optimizations
    discard backward gradients and attention matrices, restrictive interfaces
    block data-dependent conditional monitors and hybrid architectures, and
    distributed sharding, 4\,GiB IPC limits, and engine state conventions can
    break or silently corrupt interventions.
(2)~Under realistic variable-length prompts, eager PyTorch loses its short-prompt
    offline advantage---stalling from right-padding and hitting OOM at $B=256$---whereas
    compiled serving engines achieve $5\text{--}10.5\times$ higher 1-GPU offline
    throughput (up to $95\%$ of stock \vllm on steering), $3.6\text{--}8.9\times$
    higher online decode throughput with pre-registered hooks (up to $4{,}561$ output
    tok/s and $9.9$\,ms TPOT at $C=64$), and $14.6\text{--}26.4\times$ higher
    throughput on multi-GPU 14B--72B models.
(3)~Overhead scales sharply with hook cardinality and export volume: breakable
    CUDA graphs collapse $13.1\times$ when steering all 35 layers during decode
    (vs.\ $3.3\times$ for static tables), and returning 36-layer activations over
    reply IPC incurs $15.7\text{--}50.3\times$ overhead (vs.\ $4.3\times$ in-process),
    demonstrating the need for graph-preserving hooks, in-worker reduction, and
    out-of-band worker export stores.

\end{abstract}
]

\printAffiliationsAndNotice{}

\section{Introduction}
\label{sec:intro}

There are two approaches for analyzing a large language model (LLM): we can \emph{evaluate} its
outputs as a black box, or we can \emph{interpret} its internal calculations as a white box.
Black-box evaluation varies the input and reads the output, appearing to the serving system as
ordinary inference requests; in this paper, we benchmark systems for white-box analysis.\looseness=-1

Interpreting the internal calculations of LLMs is increasingly important as model
capabilities grow. As models are trained to pursue complex goals, they frequently
learn to produce outputs that omit, contradict, or misrepresent the internal computations that
produced them~\citep{chen2025reasoning,baker2025monitoring}. Rather than relying solely on generated text, researchers decode and test intermediate
representations directly to verify how a model reaches decisions.

Methods for analyzing model internals reach into neural network computations that the system does
not normally expose: researchers attach \textbf{new computations} (such as probes or lenses) to
intermediate values, \textbf{edit} them layer by layer, calculate \textbf{gradients}, or
\textbf{record} them to storage across prompts and generation steps. Historically, researchers ran
these methods in eager PyTorch code on a single GPU, where every intermediate tensor is directly
addressable via forward and backward hooks. However, as open-weight models grow beyond single-device
memory (32B to 72B+ parameters), offline causal sweeps scale to thousands of runs, and safety probes
and steering vectors move into live per-token generation~\citep{goodfire2026baseten,cunningham2026constitutional,openai2026detecting,wilhelm2026monitoring},
executing white-box workflows increasingly requires production inference engines such as
\vllm~\citep{kwon2023efficient} and \sglang~\citep{zheng2024sglang}. Unlike eager frameworks,
serving engines optimize throughput through operator fusion, SRAM-tiled attention, captured CUDA
graphs, continuous batching, and multi-GPU sharding, which discard, fuse, or partition the very
intermediate states that white-box methods read and write.

To bridge this divide across offline research studies and online generation monitoring, several
interpretability systems have emerged across eager and serving runtimes, including
\nnsight~\citep{fiottokaufman2025nnsight}, \vllmlens~\citep{cooney2026vllmlens},
Neuronpedia's \interpengine~\citep{lin2026interpengine},
\transformerlens~\citep{nanda2022transformerlens,transformerlens2026drivers}, and
\vllmhook/\mia~\citep{ko2026vllm,fang2026mia}, which we analyze in \Cref{sec:systems-on-engines}.

Despite rapid development, these systems were built independently and evaluated only on
bespoke examples~\citep{fiottokaufman2025nnsight,cooney2026vllmlens,lin2026interpengine,ko2026vllm,xu2026easysteer,yu2026enabling},
leaving three critical system gaps:

\begin{enumerate}
\item \textbf{No common specification or interface design.} Each system defines its own
  abstractions for addressing internal sites and expressing operations, from arbitrary Python module
  tracing (\nnsight) and residual-stream closures (\vllmlens) to fixed catalogs of parameterized
  hooks (\interpengine, \transformerlens, \vllmhook), with no shared specification of what
  primitives an interpretability runtime should expose.
\item \textbf{Undocumented support and correctness boundaries.} Systems support different subsets
  of methods, model architectures, parallel sharding modes, and generation loops. Without a shared
  test suite and reference verification, researchers cannot tell ahead of time whether a workload is
  supported on a target model and engine, will fail with runtime errors, or will silently return
  corrupted outputs.
\item \textbf{Incomparable performance claims across regimes and engine versions.} Existing works
  evaluate individual systems on isolated microbenchmarks and unmatched engine releases, leaving no
  common baseline for when eager execution outperforms serving engines, how concurrent traffic and
  multi-GPU scale shift bottlenecks, or which engine-integration techniques cut runtime overhead.\looseness=-1
\end{enumerate}

Existing interpretability benchmarks and causal protocols~\citep{mueller2025mib,karvonen2025saebench,huang2024ravel,wu2025axbench,goodfire2026causalab}
evaluate the \emph{scientific quality} of methods, such as whether a patching algorithm recovers a
circuit or a steering vector changes behavior, within a single software library. We instead hold the
method fixed and benchmark the \emph{systems} that execute it. Regardless of the library, any
white-box interpretability method reduces to a small set of invariant operations on intermediate
tensors, varying across offline studies and online deployment in request shape and arrival pattern.
Expressing classical methods as fixed-semantics workloads over these operations lets every system
implement each workload through its public interface and be evaluated against standardized
baselines~\citep{reddi2020mlperf,hao2023torchbench}.

This paper makes the following contributions:

\begin{itemize}[leftmargin=1.4em, labelindent=0pt, itemindent=*, labelsep=0.4em, align=left]
    \item[\textbf{\S\ref{sec:workloads}}] \textbf{Categorizing interpretability primitives and arrival patterns.}
  We characterize white-box interpretability methods by four primitive operations on intermediate
  states (\emph{readout}, \emph{edit}, \emph{gradient}, and \emph{record}) and four arrival
  patterns (\emph{interactive}, \emph{offline batch sweeps}, \emph{multi-step generation}, and
  \emph{concurrent online traffic}), and validate across a 156-work survey (2017--2026) that
  they express all 148 frozen-model workflows ($100\%$).

\item[\textbf{\S\ref{sec:benchmark}}] \textbf{Standardized workload and serving-regime benchmark suite.}
  We develop 14 interpretability workloads (13 classical methods plus data-dependent conditional
  generation monitoring) and $K$-layer cardinality sweeps over realistic variable-length serving
  feeds (\ultrachat, \wikitextraw, $T_{\text{out}}=64$), with first-class TTFT/TPOT and token
  throughput metrics, automated effect and reference equivalence verification, and containerized
  version-matched native inference baselines.

\item[\textbf{\S\ref{sec:evaluation}--\ref{sec:lessons}}]
    \textbf{Cross-system evaluation of support, serving performance, and scaling cliffs.}
    Benchmarking six interpretability systems~\citep{fiottokaufman2025nnsight,cooney2026vllmlens,lin2026interpengine,nanda2022transformerlens,transformerlens2026drivers,ko2026vllm,fang2026mia}
    at their latest public releases across 4B--72B models and hybrid architectures shows
  that: (1)~no current serving system supports all 14 workloads, as engine optimizations discard
  backward gradients and attention matrices, non-programmable APIs block data-dependent conditional
  monitoring, and 4\,GiB IPC limits, distributed sharding, and engine state conventions can break
  or silently corrupt interventions;
  (2)~on realistic variable-length prompts, padded eager PyTorch stalls and OOMs at $B=256$,
  whereas compiled serving engines deliver $5\text{--}10.5\times$ higher 1-GPU offline throughput
  (reaching $95\%$ of stock \vllm on steering), $4{,}561$ output tok/s ($9.9$\,ms TPOT) under
  $C=64$ concurrent 64-step decode, and $14.6\text{--}26.4\times$ higher throughput across
  14B--72B multi-GPU models; and
  (3)~scaling hooked layers $K \in \{1..L\}$ exposes two sharp cliffs: breakable CUDA graphs
  collapse $13.1\times$ on all-layer decode steering (vs.\ $3.3\times$ for static tables), and
  returning 36-layer harvests over reply IPC incurs $15.7\text{--}50.3\times$ overhead (vs.\
  $4.3\times$ in-process), motivating graph-preserving hooks, in-worker reduction, and out-of-band
  worker export stores.\looseness=-1
\end{itemize}
\section{Interpretability Workloads}
\label{sec:workloads}

\begin{figure*}[t]
\centering
\includegraphics[width=\textwidth]{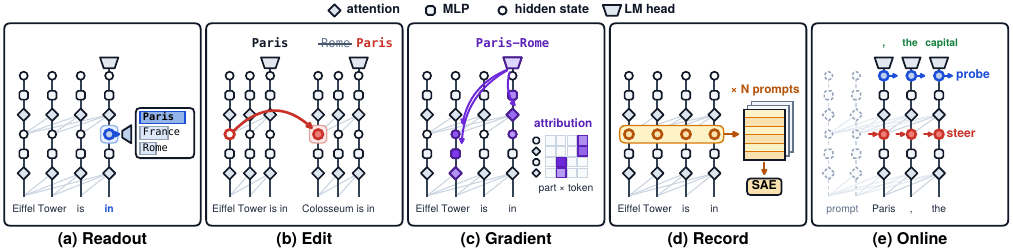}
\vspace{-14pt}
\caption{White-box interpretability workloads across four primitive operations and online generation:
\textbf{(a) Readout} projects hidden states to vocabulary or concept space;
\textbf{(b) Edit} modifies activations in flight across counterfactual runs;
\textbf{(c) Gradient} backpropagates derivatives for component attribution;
\textbf{(d) Record} exports batched activations to host storage; and
\textbf{(e) Online} applies readouts and edits at each generation step.}
\label{fig:workload-operations}
\end{figure*}

\subsection{Categorizing Interpretability by Data Access Patterns}
\label{sec:workloads-methodology}

We characterize interpretability workloads from a systems perspective along two
runtime axes: (1)~the \textbf{primitive data-access operation} performed on
internal tensors and (2)~the \textbf{request shape and arrival pattern} through
which these operations reach the system.
The first axis comprises four primitives:
\emph{readout}, which attaches an auxiliary forward computation;
\emph{edit}, which modifies activations in flight;
\emph{gradient}, which propagates backward derivatives;
and \emph{record}, which exports raw intermediate tensors to host memory or storage.
Each operation also captures its internal site and targeted tensor shape.
The second axis captures four execution patterns: single-prompt interactive
queries, offline batch sweeps over a dataset, multi-step autoregressive
generation, and concurrent online request streams.
We elaborate on both axes in \Cref{sec:workloads-primitives}.

\textbf{Taxonomy coverage.}
Our taxonomy captures the breadth of modern white-box interpretability workloads.
To validate its coverage, we survey 156 interpretability works published between 2017 and 2026 across
machine learning and NLP venues and frontier lab technical reports (\Cref*{sec:app-workloads},
\Cref*{tab:app-survey-coverage}; catalog in \Cref*{sec:app-survey-catalog}), classifying each method by its primitive tensor operations and
arrival pattern. Of these 156 works, 8 update model weights through fine-tuning or persistent
parameter editing (such as ROME and MEMIT), which we exclude because our scope is inference on a
frozen model, likewise setting aside the offline fitting of external probes, lenses, or sparse
autoencoders after activations are exported. Across the remaining 148 frozen-model works, all 148
($100\%$) decompose into either a single primitive ($34.5\%$) or a multi-pass composition of these
four operations ($65.5\%$), with \emph{edit} appearing in $69.6\%$, \emph{record} in $62.8\%$,
\emph{readout} in $33.8\%$, and \emph{gradient} in $25.0\%$. Beyond offline dataset sweeps ($100\%$)
and interactive exploration ($6.8\%$), 31 works ($20.9\%$) operate across multi-step generation and
12 ($8.1\%$) target online monitoring or steering on live serving traffic, 2 of which report running
in production~\citep{kramar2026building,cunningham2026constitutional}.

\textbf{Prior interpretability taxonomies.}
Prior interpretability surveys classify methods by their scientific role, distinguishing
observational probing from causal localization, bottom-up circuit analysis from top-down
representation control, or locate--steer--improve pipelines for actionable
interpretability~\citep{bereska2024mechanistic,ferrando2024primer,zou2023representation,mueller2025mib,zhang2026locate}.
Closer to our goal, several theoretical frameworks and toolkits formalize common structure across
methods: causal abstraction~\citep{geiger2025causal} unifies patching, scrubbing, steering, and
sparse autoencoders as mechanism interventions on a computation graph; \pyvene~\citep{wu2024pyvene}
and \nnterp~\citep{dumas2025nnterp} standardize target site coordinates and intervention
types across model architectures; and \causalab~\citep{goodfire2026causalab} expresses
causal experiments as declarative JSON protocols specifying target sites, activation swaps or
learned subspace alignments, and evaluation metrics.
Compared with \sys,
these specifications describe
what mathematical transformation a method applies,
rather than how an execution system
accesses, computes on, and moves internal tensors.\looseness=-1

\subsection{Primitive Operations and Arrival Patterns}
\label{sec:workloads-primitives}

Consider a concrete example (\Cref{fig:workload-operations}): a language model answers ``The Eiffel
Tower is in'' with ``Paris''. Where does that prediction form inside the network, and which
components produce it? Interpretability methods answer these questions through four primitive
operations on intermediate values across offline and online arrival patterns.

\textbf{Readouts (new computations).} \emph{Where does the answer form?}
A transformer processes the prompt layer by layer (\Cref{fig:workload-operations}a). After each layer, every token has a
representation vector (the hidden state, or residual stream), and the output head turns the final
layer's vector at the last token into a distribution over the next word. Applying that same output
head to intermediate hidden states traces how candidate tokens develop, showing ``Paris'' rise from
near-zero probability to the top prediction before the final layer (the logit lens;~\citealp{nostalgebraist2020interpreting}). Because early layers have not yet
passed through the rest of the network, a tuned~\citep{belrose2023eliciting} or Jacobian lens~\citep{gurnee2026verbalizable} first multiplies the
hidden state by a linear matrix approximating the remaining layers before applying the output
head. Other methods attach a linear classifier to detect a concept (a probe;~\citealp{alain2017understanding,belinkov2022probing}) or encode the state into a
sparse autoencoder (\sae;~\citealp{huben2024sparse}). Whereas purely static weight-matrix analyses
(such as singular-value decomposition or $W_Q^\top W_K$ circuit products) operate offline on
checkpoint files without an inference runtime, in-flight parameter reads that access the model's
own normalization or output-head weights at intermediate layers execute as part of these projections.
All of these are \emph{readouts}: the engine taps intermediate tensors at a given layer and token
position and runs an auxiliary forward computation on them.

\textbf{Edits.} \emph{Which part of the model produces it?}
Projecting hidden states reveals where a representation correlates with the answer, but observation
alone cannot prove causation. Determining which intermediate states drive the output
requires an intervention (\Cref{fig:workload-operations}b): change an internal activation during execution and watch whether the
prediction moves. The model runs on ``The Eiffel Tower is in'',
and its hidden state at layer 18 is saved. The model then runs on a counterfactual prompt,
``The Colosseum is in'', and at that same layer and token, the saved vector is written over
the model's own; if the answer flips from ``Rome'' to ``Paris'', layer 18 at that token
causally determines the fact (activation patching;~\citealp{vig2020investigating,meng2022locating,zhang2024towards}).
Locating the responsible site by testing candidates one at a time requires $L \times T$ forward passes across $L$ layers and $T$ tokens.
Overwriting a component's
output with zeros or a dataset mean disables it (ablation, across heads, MLPs, or residual
slices;~\citealp{wang2023interpretability,conmy2023towards}), while adding a fixed vector shifts the model toward or away from a behavior (steering;
\citealp{turner2023steering,zou2023representation,rimsky2024steering}) without retraining.
Per-request weight changes, such as rank-one knowledge
updates~\citep{meng2022locating}, likewise execute in
flight as affine transformations on module activations. In every case, the engine executes a
forward pass that modifies internal activations in flight (an \emph{edit}; writing a weight
change permanently into the checkpoint is training, which our workloads set aside).

\textbf{Gradients.} \emph{Can every component be checked at once?}
Sweeping $L \times T$ forward passes evaluates only a single prompt, and a study evaluates
thousands. Instead of testing candidate sites one by one through forward simulation, backpropagation
computes the sensitivity of the output to every internal state in a single reverse sweep
(\Cref{fig:workload-operations}c).
Multiplying this gradient by the activation difference between two runs estimates the impact of patching
every layer and position simultaneously (attribution patching;~\citealp{nanda2023attribution,syed2024attribution,kramar2024atp}), while attribution
graphs~\citep{ameisen2025circuit} trace these gradients across intermediate layers to map multi-step dependencies.
Gradients also train interventions directly: distributed alignment search (\das;~\citealp{geiger2024finding})
uses gradient descent to learn an orthogonal rotation of the hidden space isolating a target
concept into a linear subspace for patching. All of these
require a \emph{gradient} computation (backward pass) through a loaded model, requiring
autograd support, activation caching, and roughly twice the compute of forward inference.\looseness=-1

\textbf{Recording.} \emph{Where do the lenses and probes come from?}
The probes, lenses, and sparse autoencoders used in readouts are not built into the model; they must be
trained on raw intermediate activations recorded across broad datasets (\Cref{fig:workload-operations}d). Finding where a concept
resides requires extracting hidden states from dozens of layers across millions of tokens and
streaming them to host storage for offline training. Training sparse autoencoders scales this bulk
activation recording to billions of tokens (\gemmascope;~\citealp{lieberum2024gemma}), and probe training sets similarly
collect labeled activations across thousands of prompt variations. Other workloads record internal
attention probability matrices across heads or capture hidden-state trajectories at every
autoregressive decode step to trace latent drift. While forward-only recording streams
activations directly off the accelerator, Jacobian export~\citep{gurnee2026verbalizable} computes the layer-to-layer
derivative matrices that fit a Jacobian lens, combining backward passes with host export. All of these
\emph{record} raw internal tensors and move them off the accelerator to host memory or storage,
bounded by device-to-host bandwidth and I/O.

\textbf{Execution and arrival patterns.} \emph{How do these operations reach the system?}
The four primitive operations arrive at a system under distinct execution patterns depending on
whether the workflow is an offline study or an online deployment. Offline studies issue single
interactive prompts during exploration or sweep large batches of static prompts across datasets and
intervention grids (patching in \Cref{fig:workload-operations}b or bulk activation recording in
\Cref{fig:workload-operations}d), where total dataset
throughput is the primary objective. In online deployment (\Cref{fig:workload-operations}e), the same operations execute step by step
during autoregressive generation and under concurrent multi-client traffic: a probe computes a
readout at each generated token to flag misuse, jailbreaks, or reward
hacking~\citep{kramar2026building,cunningham2026constitutional,openai2026detecting,bergen2026monitoring,wilhelm2026monitoring},
and a steering vector edits the residual stream at every decode step to stabilize persona or
suppress sycophancy~\citep{lu2026assistant,chen2026persona}. Together, the four primitive
operations (\emph{readouts}, \emph{edits}, \emph{gradients}, and \emph{recording}) and their arrival
patterns (\emph{interactive}, \emph{offline batch sweeps}, \emph{multi-step generation}, and
\emph{concurrent online traffic}) define the white-box interpretability workload space (\Cref*{sec:app-case-studies}, \Cref*{fig:app-case-jlens}--\Cref*{fig:app-case-online}).\looseness=-1
\begin{table*}[t]
\caption{Benchmark workloads across primitive operations, target sites and mechanisms, and execution regimes. Counts under each operation report its prevalence across the 148 frozen-model works of our 156-work literature survey (2017--2026; \Cref{sec:workloads-methodology}, \Cref*{sec:app-workloads}); percentages sum to $>100\%$ because $65.5\%$ of these works compose multiple operations across passes.}
\label{tab:workloads}
\centering
\footnotesize
\setlength{\tabcolsep}{5.5pt}
\begin{tabular}{@{}llll@{}}
\toprule
Operation & Workload & Target Site \& Mechanism & Regimes \\
\midrule
\multirow{2}{*}{\begin{tabular}[c]{@{}l@{}}Readout\\[-1pt]{\scriptsize (50/148, 34\%)}\end{tabular}}
  & Logit lens & Block residual $\rightarrow$ output-head projection & Interactive, batched \\
  & Jacobian lens & Block residual $\rightarrow$ external linear map $J_\ell$ + output head & Interactive \\
\midrule
\multirow{6}{*}{\begin{tabular}[c]{@{}l@{}}Edit\\[-1pt]{\scriptsize (103/148, 70\%)}\end{tabular}}
  & Representation steering & Block residual + static $[d]$ or token-norm scaled vector & Interactive, batched, offline \\
  & Decode steering & Block residual + vector at every decode step ($K \in \{1..L\}$) & Generation (64 steps), online \\
  & Conditional gen.\ monitor & Early-layer probe $\rightarrow$ per-request late-layer steer ($p \in \{0,0.5,1\}$) & Generation (64 steps), online \\
  & Component ablation & Intra-layer attention or MLP output $\rightarrow$ zero replacement & Interactive, batched \\
  & Activation patching & Cross-run block residual swap ($[d]$ single \& $[T, d]$ all pos) & Interactive \\
  & Decode patching & Cross-run block residual swap + decode continuation & Generation (5 steps) \\
\midrule
\multirow{3}{*}{\begin{tabular}[c]{@{}l@{}}Gradient\\[-1pt]{\scriptsize (37/148, 25\%)}\end{tabular}}
  & Attribution patching & Cross-run forward + single backward pass on residuals & Interactive \\
  & Alignment search (\das) & Subspace rotation swap (apply) + AdamW backward (train) & Interactive \\
  & Jacobian export & Batched VJP backward pass across layers $\rightarrow$ host & Interactive \\
\midrule
\multirow{3}{*}{\begin{tabular}[c]{@{}l@{}}Record\\[-1pt]{\scriptsize (93/148, 63\%)}\end{tabular}}
  & Attention pattern & Internal $T \times T$ attention probabilities $\rightarrow$ host & Interactive \\
  & Activation export & Block residual (all prompt tokens, $K \in \{1..L\}$) $\rightarrow$ host/store & Batched, offline \\
  & Decode capture & Block residual (per decode step, $K \in \{1..L\}$) $\rightarrow$ host & Generation (64 steps), offline \\
\bottomrule
\end{tabular}
\end{table*}
 
\section{Benchmark Design}
\label{sec:benchmark}

\subsection{Workload Suite}
\label{sec:suite}

\Cref{tab:workloads} describes \sys's workloads. Translating the taxonomy in \Cref{sec:workloads} into a standardized
suite, \sys selects 14 workloads (13 classical methods plus data-dependent conditional generation monitoring) spanning
the four primitive operations and arrival patterns across diverse target sites, tensor shapes, and data-movement paths.
Each benchmark cell evaluates one workload in a version-pinned container against standardized baselines
(\Cref*{sec:app-benchmark}). To capture realistic serving behavior rather than uniform short prompts, serving-scale
sweeps bind variable-length \ultrachat opening turns (256 prompts, $10\text{--}1{,}293$ tokens, median $90$, $T_{\text{out}}=64$
decode steps) for chat/monitoring workloads and uncropped \wikitextraw paragraphs (256 paragraphs, $87\text{--}490$
tokens, median $163$) for activation harvesting, alongside classical \counterfact~\citep{meng2022locating},
\mibioi~\citep{wang2023interpretability,mueller2025mib}, and multi-hop prompts~\citep{gurnee2026verbalizable} for
correctness and capability verification (\Cref*{sec:app-workloads}, \Cref*{tab:workload-detail}). Alongside the 14
end-to-end workloads, controlled \textbf{regime sweeps, $K$-layer cardinality sweeps ($K \in \{1, 4, 16, L\}$), and
phase-profiled breakdowns} isolate model execution, compilation, hook dispatch, graph-break scaling, and data transfer
(\Cref{sec:eval-cost,sec:eval-breakdown,sec:eval-layers}).

\subsection{Execution Regimes and Load Patterns}
\label{sec:regimes}

Each workload is evaluated across the request shapes and traffic patterns that match how it is used
in practice. An \textbf{execution regime} fixes the shape of a single request at the engine boundary:
\emph{interactive} ($B=1$) models exploratory notebook debugging on a single prompt or counterfactual
pair, where turnaround latency dominates; \emph{batched} ($B=16$, swept across $B \in \{1, 16, 64, 256\}$) models dataset-wide causal scans and
activation harvesting across grouped prompts; and \emph{generation} ($T$ decode steps) models live
safety monitors, persona steering, and trajectory capture that execute at every generated token.

A \textbf{load pattern} fixes how requests arrive at the server: \emph{offline} sweeps issue batch
chunks back-to-back over a held corpus ($B \in \{1, 16, 64, 256\}$, using length-stratified sampling capped at
16 calls for $B=1$ so low-batch sweeps cover the full prompt-length distribution in bounded time) to measure
aggregate throughput (prompts/s and input/output tokens/s); \emph{closed-loop concurrency} ($C \in \{1, 4, 16, 64\}$
parallel clients with concurrency-scaled length-stratified budgets and steady-state windowing; \Cref*{sec:app-load})
models bounded-concurrency worker pools that saturate continuous batching; and \emph{open-loop} Poisson
arrivals~\citep{schroeder2006open} at offered rate $R \in \{4, 16, 64\}$\,req/s (with saturation early-stop) model
shared multi-tenant services such as \ndif~\citep{fiottokaufman2025nnsight} and live production traffic. For all
generating workloads ($T_{\text{out}}=64$), \sys records per-request \textbf{TTFT} (prefill), \textbf{TPOT} (decode),
end-to-end latency, output token throughput, and SLO-constrained goodput.\looseness=-1

\textbf{Interpretability-specific serving constraints.} Unlike plain LLM serving benchmarks (\mlperf, AIPerf),
white-box evaluation imposes two semantic constraints: (1)~\emph{prefix caching is disabled}
(\texttt{enable\_prefix\_caching=False}) because no public interpretability system currently implements hook-aware KV
cache keying---a cache hit skips layer forward passes on cached prefix tokens (silently dropping prompt hooks), and a
write hook on a shared prefix corrupts subsequent unhooked requests; and (2)~\emph{decode length is fixed}
($\texttt{min\_tokens}=\texttt{max\_tokens}=64$, greedy) so 1-bit \texttt{bf16} rounding differences cannot trigger
early EOS divergence and confound FLOPs, transfer bytes, or numerical oracle verification.\looseness=-1

\subsection{Measurement Protocol}
\label{sec:measurement}

\textbf{Implementation modes.} A workload specification fixes model-agnostic target depth fractions, sites,
and perturbation parameters, while system-specific execution options live in each system's adapter
(\Cref*{sec:app-cells}, \Cref*{fig:app-case-jlens}--\Cref*{fig:app-case-online}). \sys evaluates every supported workload through each system's public API in two
modes: its documented \emph{default} mode and its \emph{fastest public} mode (using built-in
optimization or pre-registration APIs), while off-API worker modifications are
reported separately as \emph{headroom}. Missing capabilities are declared \emph{unsupported} with a
source-verified reason.

\textbf{Status and effect check.} Executed cells yield \emph{supported}, \emph{unsupported},
\emph{error}, \emph{hang}, or \emph{silently wrong} (\Cref*{sec:app-pipeline}). Every write workload
checks on the eager reference that the perturbation moves its control output (total variation $> 0.2$
or $<50\%$ top-1 agreement) and compares each candidate system against that reference; runs that
complete cleanly but diverge beyond numerical tolerance are inspected manually to separate precision
drift from \emph{silently wrong} execution.

\textbf{Timing and denominators.} Each supported run is normalized against two denominators:
(1)~\emph{marginal intervention overhead}, dividing intervened latency by the same system's
unperturbed request in the same job; and (2)~\emph{total serving overhead}, dividing intervened
latency by version- and mode-matched stock \vllm. Because each interpretability system pins a
different \vllm release (\Cref*{sec:app-roster}, \Cref*{tab:roster-detail}), we report normalized relative overheads when
comparing systems so that baseline engine version differences do not confound system overhead, and
provide the raw wall-clock performance numbers in \Cref*{sec:app-memory-fp32} (\Cref*{tab:app-memory-fp32}). Trial warmup counts,
synchronization, and workload memory overhead measurements are detailed in
\Cref*{sec:app-benchmark}.
\section{Evaluation}
\label{sec:evaluation}
\label{sec:findings}
\label{sec:systems-on-engines}

We evaluate six white-box interpretability systems using \sys to answer four questions:
\begin{enumerate}[leftmargin=1.4em, topsep=2pt, itemsep=2pt, parsep=0pt]
\item Which workloads and primitives do current serving systems support, and where do they fail (\Cref{sec:eval-support})?
\item How do variable-length prompts, online arrivals, and multi-GPU scaling affect end-to-end performance (\Cref{sec:eval-cost})?
\item Where does single-request overhead originate inside serving engines, and how effectively do engine integrations remove it (\Cref{sec:eval-breakdown})?
\item How does runtime overhead scale with hooked depth $K$ and activation export volume (\Cref{sec:eval-layers})?
\end{enumerate}

\subsection{Experimental Setup}
\label{sec:setup}
\label{sec:candidates}

\paragraph{Hardware and models.}
Experiments run on an 8$\times$NVIDIA H100-SXM5-80GB node (900\,GB/s NVSwitch, NUMA-pinned \texttt{cpuset} per GPU socket) in \texttt{bfloat16}, paired with \texttt{float32} reference controls.
We use \qweneight~\citep{yang2025qwen3} (36 layers) on 1 GPU for all 14 workloads, online serving, and $K$-layer sweeps; \qwenseven for single-request latency breakdowns; \qwenfourteen ($\tp=2$), \qwenthirtytwo ($\tp=2$), and \qwenseventytwo ($\tp=4$) for multi-GPU scaling; and \qwenthreefive~\citep{qwen2026qwen35,yang2025gated} (hybrid Gated DeltaNet) and \nemotronthirty~\citep{nvidia2025nemotron3nano,dao2024transformers} (Mamba-2/MoE, $\tp=2$) for architecture portability.

\paragraph{Evaluated systems and design axes.}
We evaluate five \vllm-backed serving systems: \nnsight v0.8.2~\citep{fiottokaufman2025nnsight}, \vllmlens v1.3.0~\citep{cooney2026vllmlens}, \interpengine v1.14.3~\citep{lin2026interpengine}, \transformerlens v4.0.0~\citep{nanda2022transformerlens,transformerlens2026drivers}, and \vllmhook/\mia v1.0.1~\citep{ko2026vllm,fang2026mia}.
We compare them against an eager reference stack (\nnsight on \hf~\citep{wolf2020transformers}, spanning single-GPU eager execution, sequential multi-GPU placement, and tensor parallelism) and version-matched stock \vllm~\citep{kwon2023efficient} baselines (v0.27.1--0.32.0) in compiled and forced-eager modes.
Across these systems and surveyed engine forks (\easysteer~\citep{xu2026easysteer}, \dmilib~\citep{yu2026enabling}), implementations separate along three axes.
First, \emph{interface expressiveness} separates programmable systems that execute Python intervention blocks (\nnsight) or general residual closures (\vllmlens) from fixed-catalog plugins (\interpengine, \tlvllm, \vllmhook) limited to built-in parameterized operations.
Second, \emph{compilation coupling} separates dynamic per-request hooks that force eager worker execution from pre-registered hooks that preserve piecewise or breakable CUDA graphs~\citep{nvidia2026cudagraphs} (\nnsight taps, \interpengine static tables) or install affine buffers before compilation (\tlvllm).
Third, \emph{client dispatch} separates synchronous call-scoped wrappers (which serialize concurrent callers per replica) from asynchronous clients that feed \vllm's continuous batch scheduler~\citep{yu2022orca}.
Naming wrappers (\nnterp;~\citealp{dumas2025nnterp}), eager-only hook libraries (\tdhook;~\citealp{poupart2025tdhook}), and single-purpose forks (\xmix;~\citealp{blum2026xmix}) are excluded.

\paragraph{Workloads and protocol.}
Each system runs in an isolated container under both its default and fastest public modes (\Cref{sec:measurement}; pinned environments in \Cref*{sec:app-roster,tab:roster-detail}).
Below, we refer to each system's optimized mode using its shorthand: \nnsight taps (pre-registered breakable graphs, with async dispatch online), \vllmlens opt (persistent closures), and \interpengine static (pre-allocated static tables).
Throughput sweeps drive variable-length \ultrachat prompts ($10\text{--}1{,}293$ tokens, 64-step greedy decode) and uncropped \wikitextraw passages for activation harvesting.

\subsection{Workload Support and Failure Boundaries}
\label{sec:eval-support}
\label{sec:findings-support}
\label{sec:engine-implications}

\begin{table}[t]
\caption{Workload support on \qweneight at latest public releases (\cmark: supported; \pmark: partial or host fallback; \xmark: unsupported; $^\dagger$: off-engine driver-GPU $J_\ell$ fallback, \das unsupported; $^*$: direct $T\times T$ blocked by SRAM tiling, \pmark\ exposes Q/K capture). Full matrices in \Cref*{sec:app-eval-support}.}
\label{tab:eval-support}
\centering
\scriptsize
\setlength{\tabcolsep}{2.0pt}
\renewcommand{\arraystretch}{1.15}
\begin{tabular}{@{}lcccccc@{}}
\toprule
& \multicolumn{5}{c}{\textbf{\vllm-Backed Serving Systems}} & \textbf{Eager} \\
\cmidrule(lr){2-6} \cmidrule(l){7-7}
\textbf{Workload}
  & \begin{tabular}[b]{@{}c@{}}\nnsight\\(\vllm)\end{tabular}
  & \begin{tabular}[b]{@{}c@{}}\vllm-\\Lens\end{tabular}
  & \begin{tabular}[b]{@{}c@{}}interp-\\engine\end{tabular}
  & \begin{tabular}[b]{@{}c@{}}TL-\\\vllm\end{tabular}
  & \begin{tabular}[b]{@{}c@{}}\vllm-\\Hook\end{tabular}
  & \begin{tabular}[b]{@{}c@{}}\nnsight\\(HF)\end{tabular} \\
\midrule
Logit lens (Readout)          & \cmark & \cmark & \cmark & \pmark & \pmark & \cmark \\
Jacobian lens / \das\ (apply) & \cmark & \cmark & \pmark$^\dagger$ & \pmark$^\dagger$ & \pmark$^\dagger$ & \cmark \\
\midrule
Steering (mean / norm)        & \cmark & \cmark & \cmark & \pmark & \xmark & \cmark \\
Component ablation            & \cmark & \pmark & \xmark & \cmark & \xmark & \cmark \\
Act.\ patch (last / all)      & \cmark & \cmark & \pmark & \pmark & \xmark & \cmark \\
\midrule
Attr.\ / \das / Jac.\ (Grad.) & \xmark & \xmark & \xmark & \xmark & \xmark & \cmark \\
\midrule
Hidden state export           & \cmark & \cmark & \cmark & \cmark & \cmark & \cmark \\
Attention matrix              & \pmark$^*$ & \pmark$^*$ & \pmark$^*$ & \xmark$^*$ & \pmark$^*$ & \cmark \\
\midrule
Decode steer / capture        & \cmark & \cmark & \pmark & \xmark & \pmark & \cmark \\
Conditional gen.\ monitor     & \cmark & \xmark & \xmark & \xmark & \xmark & \cmark \\
\bottomrule
\end{tabular}
\end{table}

\Cref{tab:eval-support} summarizes workload support on \qweneight (full primitive and 14-workload matrices in \Cref*{sec:app-eval-support}).
On eager \hfshort, every intermediate tensor lives in global GPU memory and supports PyTorch forward and backward hooks, so all 14 workloads run.
Moving onto serving engines introduces four capability boundaries.

\paragraph{Disabled autograd and fused kernels.}
Production serving workers disable gradient tracking, discarding forward activation caches and the backward tape; all five \vllm-backed systems therefore fail on gradient workloads (attribution patching, \das training, and Jacobian collection), requiring artifacts to be trained on an eager stack.
Fused kernels similarly keep internal states in registers or on-chip SRAM: FlashAttention and PagedAttention~\citep{dao2022flashattention,kwon2023efficient} never materialize the $T \times T$ attention matrix in HBM, while fused MLP and MoE kernels hide pre-gate and per-expert activations.
Accessing these states requires intercepting module inputs and recomputing the intermediate off-kernel, as \nnsight, \interpengine, \vllmhook, and \vllmlens do to reconstruct $Q K^\top$ from captured queries and keys~\citep{su2024roformer}.

\paragraph{Fixed catalogs and architecture portability.}
Even when target tensors reside in HBM, declarative interfaces (\interpengine, \tlvllm, \vllmhook, and \vllmlens's built-in steering path) restrict hooks to a closed catalog of operations and sites, such as block outputs, static 1D steering vectors, or single-pass forwards.
These restrictions block general intra-layer ablation, position-varying $[T, d]$ swaps, or multi-step decode loops unless the system exposes general Python closures (\vllmlens, \nnsight), while data-dependent conditional monitors run only on programmable \nnsight.
Across architectures, all five serving systems transfer to standard dense decoders (\qwenseven, \qweneight), and four (\nnsight, \vllmlens, \interpengine, \vllmhook) also transfer layer-boundary hooks to hybrid linear-attention (\qwenthreefive) and Mamba-2/MoE (\nemotronthirty) checkpoints once given family module paths and norm offsets.
By contrast, \tlvllm's static \texttt{DecoderOnlyOverlay} crashes on both hybrid architectures because it assumes fixed dense-transformer module paths, and \vllmlens's positional pre-hook breaks on \qwenthreefive's keyword-only MLP forward.

\paragraph{Distributed parallelism.}
Multi-GPU serving partitions state across five dimensions (\tp, \pp, EP, CP, and DP/PD; \Cref*{sec:app-parallelism}).
Under \tp, block-end all-reduce replicates layer-boundary residuals across ranks, so boundary hooks work across all five systems, whereas the vocabulary-sharded output head and intra-block attention/MLP states are rank-sharded.
Systems handle sharded states differently: \nnsight and \interpengine auto-gather sharded tensors in-worker, \vllmlens all-gathers sharded weights inside hooks, \tlvllm gathers over host RPC, and \vllmhook v0.2.0 reads rank~0 (\mia v1.0.1 exposes per-rank shards).
Layer-local boundary hooks also succeed across stateless DP (all five systems) and EP (\nnsight, \vllmlens, and \interpengine).
Under \pp, they succeed only when systems skip non-local layer stubs and merge stage captures over RPC (\vllmlens and single-prompt \tlvllm; \nnsight, \interpengine, and \vllmhook fail on non-local stubs or rank-0 collection).
Operations that cross partitioned axes or target fused kernels require remote weight prefetching or coordinate remapping, including all-layer logit lens under \pp, per-expert edits inside fused MoE Triton kernels~\citep{tillet2019triton} under EP, token slicing under CP, and decode hooks across disaggregated PD workers.

\paragraph{Silent corruption and numerical drift.}
Unlike eager frameworks that raise immediate errors, serving optimizations can silently invalidate an intervention while returning normal-looking outputs (\Cref*{sec:app-memory-fp32,sec:app-case-studies}).
Manual inspection of runs that diverge from eager references reveals three recurring failure modes:
(1)~deferred residual addition, where \vllm layers return separate \texttt{(hidden, residual)} tuples rather than their sum as in \hfshort, so reading or scaling only \texttt{output[0]} drops the accumulated stream;
(2)~stale static decode buffers that fail to refresh across steps (observed in \interpengine v1.12.0 dropping decode steps 1--7 with $\text{TV}=0.78$, later fixed in v1.13.1); and
(3)~in-place buffer reuse in \vllm's fused RMSNorm and sampler processors, which silently overwrites uncloned tensor references saved by hooks.
Separately, fused CUDA kernels on hybrid architectures can introduce baseline numerical drift: on \nemotronthirty, \vllm's Mamba-2/MoE kernels diverge from naive \hfshort on logit lens ($\text{top-1}\!\approx\!81\%$, $\text{TV}\!\approx\!0.11$), even while all four \vllm wrappers agree with one another ($98\text{--}100\%$ within the same \vllm release; \Cref*{tab:app-memory-fp32}).

\begin{figure*}[t]
\centering
\includegraphics[width=\textwidth]{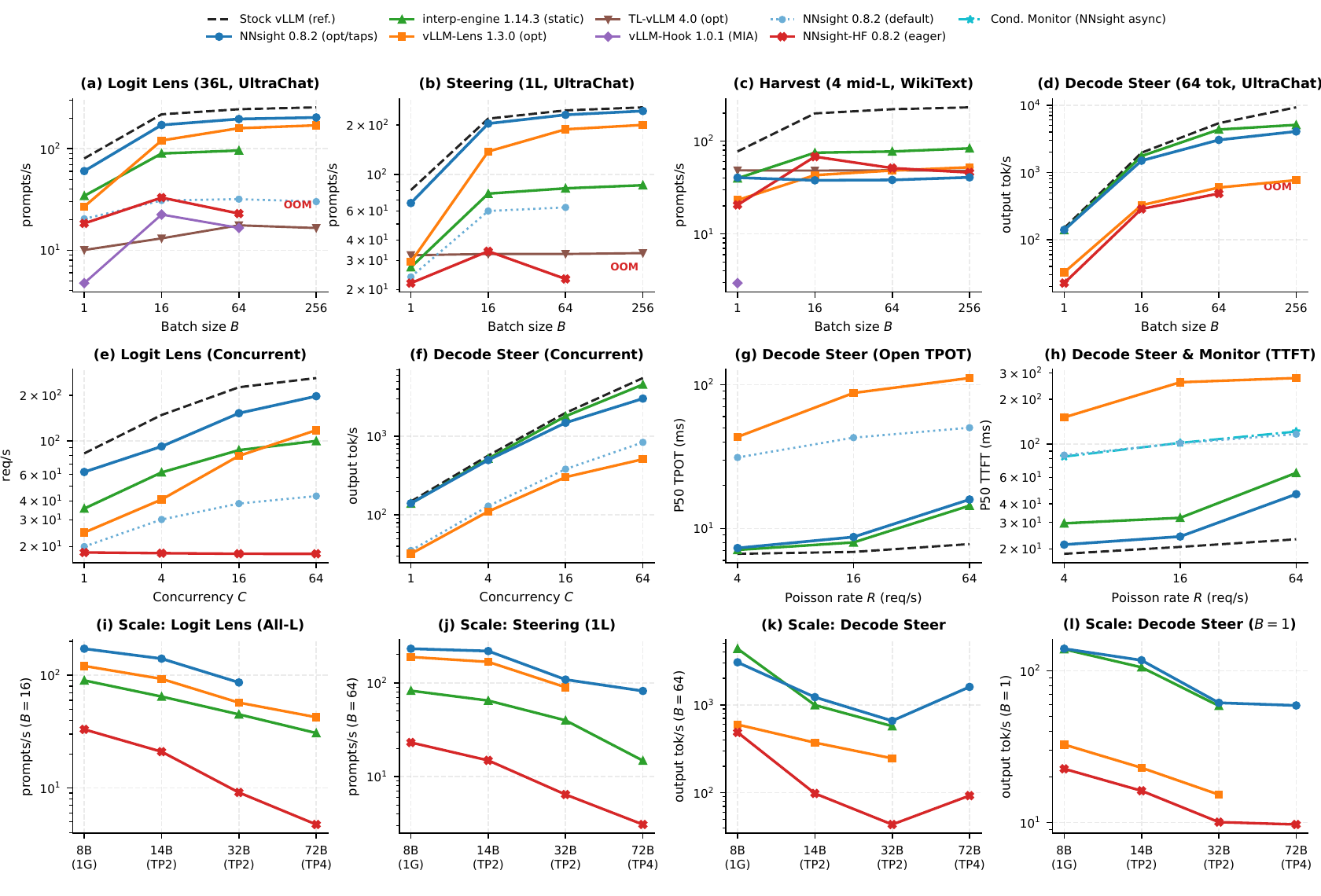}
\caption{End-to-end serving performance on realistic variable-length feeds (\ultrachat, $T_{\text{out}}=64$; \wikitextraw for harvest) across latest public releases. \textbf{Top (a--d):} 1-GPU offline batch sweep on \qweneight ($B \in \{1, 16, 64, 256\}$; \hfshort hits OOM at $B=256$ from right-padding). \textbf{Middle (e--h):} 1-GPU online serving on \qweneight (concurrent throughput $C \in \{1, 4, 16, 64\}$ and open-loop Poisson P50 TPOT/TTFT at $R \in \{4, 16, 64\}$\,req/s, including data-dependent conditional monitoring on \nnsight async). \textbf{Bottom (i--l):} Multi-GPU Qwen scaling from \qweneight (1G) $\rightarrow$ \qwenfourteen ($\tp=2$) $\rightarrow$ \qwenthirtytwo ($\tp=2$) $\rightarrow$ \qwenseventytwo ($\tp=4$; $T_{\text{out}}=8$ at 14B/32B, $T_{\text{out}}=64$ at 8B/72B).}
\label{fig:eval-regimes}
\end{figure*}

\subsection{End-to-End Serving Performance}
\label{sec:eval-cost}
\label{sec:findings-perf}

\Cref{fig:eval-regimes} compares readout, edit, record, and decode workloads across 1-GPU offline sweeps, online arrivals, and 8B--72B multi-GPU scaling (full tables in \Cref*{tab:app-v2-serving,tab:app-memory-fp32}).

\paragraph{Offline batching (Top, a--d).}
Under variable-length \ultrachat prompts ($10\text{--}1{,}293$ tokens), eager \nnsight-\hfshort loses the offline advantage it holds on uniform short prompts: right-padding every sequence to the batch maximum $S_{\max}$ wastes attention and MLP compute, stalls throughput at $23\text{--}34\text{ prompts/s}$ on prefill and $486\text{ tok/s}$ on 64-step decode, and triggers CUDA OOM at $B=256$ across all \ultrachat workloads.
Compiled serving engines instead process only valid tokens via ragged prefill and paged KV caches, scaling cleanly to $B=256$.
At $B=256$ on \qweneight, \nnsight taps reaches $203.5\text{ prompts/s}$ on 36-layer logit lens ($79\%$ of stock \vllm, $6.1\times$ over \hfshort at $B=16$) and $243.3\text{ prompts/s}$ on steering ($95\%$ of stock \vllm, $10.5\times$ over \hfshort at $B=64$), ahead of \vllmlens opt ($170.3$ and $200.2\text{ prompts/s}$).
On 64-step decode steering at $B=256$, graph-preserving \interpengine static leads at $5{,}100\text{ output tok/s}$ ($\text{TPOT}=17.5$\,ms), followed by \nnsight taps ($4{,}070\text{ tok/s}$; $3{,}046\text{ tok/s}$ at $B=64$, $6.3\times$ over \hfshort), whereas \vllmlens opt drops $5.3\text{--}6.6\times$ behind ($768\text{ tok/s}$) because its hook manager forces eager execution.
On 4-layer \wikitextraw harvesting (\Cref{fig:eval-regimes}c), \interpengine static leads at $83.5\text{ prompts/s}$, ahead of \vllmlens opt ($52.2$), \tlvllm ($47.8$), \hfshort ($45.9$), and \nnsight taps ($40.7$).

\paragraph{Online serving (Middle, e--h).}
Online arrivals separate graph-preserving asynchronous engines from both synchronous wrappers and eager-trace systems.
Synchronous \nnsight-\hfshort serializes concurrent callers, staying flat at ${\sim}18\text{ req/s}$ on logit lens and timing out at 6\,h on 64-step decode.
At $C=64$ concurrent decode steering requests (\Cref{fig:eval-regimes}f), \interpengine static reaches $4{,}561\text{ output tok/s}$ ($83\%$ of stock \vllm, $\text{TPOT}=9.9$\,ms) by avoiding per-step graph breaks inside its static table.
\nnsight taps follows at $3{,}028\text{ tok/s}$ ($55\%$ of stock \vllm, $\text{TPOT}=16.8$\,ms), beating default eager-trace \nnsight ($840\text{ tok/s}$) by $3.6\times$ and forced-eager \vllmlens opt ($513\text{ tok/s}$) by $5.9\times$.
Under open-loop Poisson arrivals at $R=64\text{ req/s}$ (\Cref{fig:eval-regimes}g--h), both graph-preserving systems hold median TTFT to $46\text{--}64$\,ms and TPOT to $14.4\text{--}15.9$\,ms ($1.8\text{--}2.0\times$ stock \vllm), while \vllmlens opt saturates and queues to $277$\,ms TTFT and $111$\,ms TPOT.
Only programmable \nnsight runs data-dependent conditional monitoring ($p=0.5$), sustaining $851\text{ output tok/s}$ ($\text{TPOT}=47.8$\,ms) at $C=64$.

\paragraph{Multi-GPU scaling (Bottom, i--l).}
Scaling from \qweneight (1 GPU) through \qwenfourteen ($\tp=2$) and \qwenthirtytwo ($\tp=2$) to \qwenseventytwo ($\tp=4$) widens the serving advantage monotonically.
Sequential \hfshort placement activates one GPU at a time while copying padded activations across devices, whereas \vllm executes all \tp ranks concurrently over NVSwitch inside CUDA graphs.
At $B=64$, \nnsight taps widens its steering lead over \hfshort from $10.0\times$ at 8B to $14.6\times$ at 14B, $16.7\times$ at 32B, and $26.4\times$ at 72B ($81.9$ vs.\ $3.1\text{ prompts/s}$).
On decode steering at $B=64$, its speedup similarly grows from $12.5\times$ at 14B and $15.1\times$ at 32B to $17.2\times$ at 72B ($1{,}599$ vs.\ $92.7\text{ tok/s}$, reaching $2{,}330\text{ tok/s}$ at $B=256$ where \hfshort OOMs).
Large models also expose an IPC boundary on unreduced readouts: on 72B all-layer logit lens ($L=80$, $V=152{,}064$), \vllmlens opt ($8.9\times$ \hfshort) and \interpengine static ($6.5\times$) scale cleanly at $B=16$, but at $B=256$ the $[80, 256, V]$ \texttt{bfloat16} readout reaches $6.23$\,GB and crashes \vllm's 4\,GiB ($2^{32}-1$) \texttt{msgspec} output-socket limit unless reduced in-worker.

\subsection{Single-Request Latency Breakdown}
\label{sec:eval-breakdown}
\label{sec:findings-breakdown}

\begin{figure}[t]
\centering
\includegraphics[width=\columnwidth]{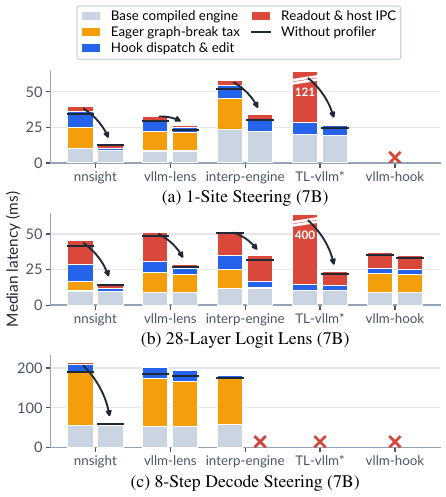}
\vspace{-14pt}
\caption{Paired \textbf{Default (left) $\rightarrow$ System Solution (right)} latency breakdown on \qwenseven
(1$\times$H100, \texttt{bfloat16}). Black ticks mark unprofiled median latency, and bars clipped at the axis top list total ms. In (a), \interpengine and \tlvllm run two forwards per call (\texttt{*}: driver-GPU headroom; \textcolor{failfg}{$\times$}: unsupported or excluded; \Cref*{sec:app-memory-fp32}).}
\label{fig:eval-breakdown}
\end{figure}

\Cref{fig:eval-breakdown} decomposes default (left) and optimized (right) single-request latency on \qwenseven into base compiled execution ($T_{\text{base}}$), forced-eager tax ($\Delta T_{\text{eager}}$), hook dispatch/edit, and readout/host IPC (full per-component tables in \Cref*{tab:app-memory-fp32}).
Single-request overhead concentrates in two places: graph breaks plus dispatch on edits and decode (\Cref{fig:eval-breakdown}a,c), and projection plus IPC on multi-layer readouts (\Cref{fig:eval-breakdown}b).

\paragraph{CUDA graphs and hook dispatch.}
In default mode, dynamic hooks force eager PyTorch execution and per-request hook registration.
On 1-site steering (\Cref{fig:eval-breakdown}a), forced-eager execution and dispatch add $26$\,ms to default \nnsight and $21$\,ms to default \vllmlens; across 8-step decode (\Cref{fig:eval-breakdown}c), forced-eager tax compounds to $59\text{--}64\%$ of total latency ($118\text{--}135$\,ms) in default \nnsight, \vllmlens, and \interpengine.
Systems remove these costs through three mechanisms:
\begin{itemize}
\item \emph{Persistent closures:} Pre-registering hooks in \vllmlens opt eliminates per-request registration RPCs, halving steering dispatch ($7.4 \rightarrow 3.7$\,ms) while leaving eager execution intact.
\item \emph{Breakable CUDA graphs:} Splitting CUDA graphs only at hooked layers in \nnsight taps eliminates the forced-eager tax, cuts dispatch $4.1\text{--}6.2\times$, and lowers unprofiled latency to $1.1\times$ stock \vllm on steering ($34.7 \rightarrow 12.9$\,ms) and $1.06\times$ stock \vllm on 8-step decode ($189.5 \rightarrow 58.1$\,ms). Preserving graphs is equally critical for multi-GPU scaling: on \qwenfourteen 8-step decode ($96$ all-reduces per step), moving from $\tp=1$ to $\tp=4$ \emph{slows} forced-eager runs ($284.2 \rightarrow 320.1$\,ms) due to exposed collective launches, whereas breakable graphs recover a $2.0\times$ speedup ($101.2 \rightarrow 50.6$\,ms, matching stock \vllm).
\item \emph{Pre-compiled and static buffers:} Installing affine buffers before compilation (\tlvllm) or binding static buffers into piecewise graphs (\interpengine static) likewise eliminates forced-eager tax. Although norm-scaled steering in \Cref{fig:eval-breakdown}a requires two forward passes in both systems, single-pass edits reach $1.1\text{--}1.5\times$ stock \vllm.
\end{itemize}

\paragraph{Readout projection and host IPC.}
On 28-layer logit lens (\Cref{fig:eval-breakdown}b), transferring hidden states to the host CPU and projecting \texttt{float32} logits in \tlvllm accounts for $385$\,ms of its $400$\,ms runtime, while per-layer closures and eager execution add $17\text{--}21$\,ms of readout/IPC in default \nnsight, \vllmlens, and \interpengine.
Systems eliminate this bottleneck in two ways.
First, \emph{worker-side top-1 reduction} returns compact token IDs ($224$\,B instead of $8.5$\,MB of $28 \times V$ logits): paired with breakable graphs, \nnsight taps cuts readout/IPC $4.3\times$ and lowers unprofiled latency to $13.9$\,ms ($1.2\times$ stock \vllm).
Similarly, a single deepest-layer hook in \vllmlens opt cuts readout/IPC $6.4\times$ (total unprofiled $48.4 \rightarrow 26.7$\,ms), and \interpengine static removes the forced-eager tax (total $50.6 \rightarrow 31.5$\,ms).
Second, \emph{driver-GPU projection} ships compact $[28, d]$ hidden states ($0.20$\,MB) and projects them on a driver GPU copy of \texttt{lm\_head} ($2.2$\,GB): this slashes \tlvllm's readout/IPC $40.7\times$ to $9.5$\,ms (total unprofiled $412.5 \rightarrow 21.9$\,ms), while \vllmhook transfers compact hidden states over RPC or shared memory ($2.8\times$ faster via shared memory than RPC at $B=16$ export).

\subsection{Hook-Cardinality and Export-Volume Scaling}
\label{sec:eval-layers}

\begin{figure*}[t]
\centering
\includegraphics[width=\textwidth]{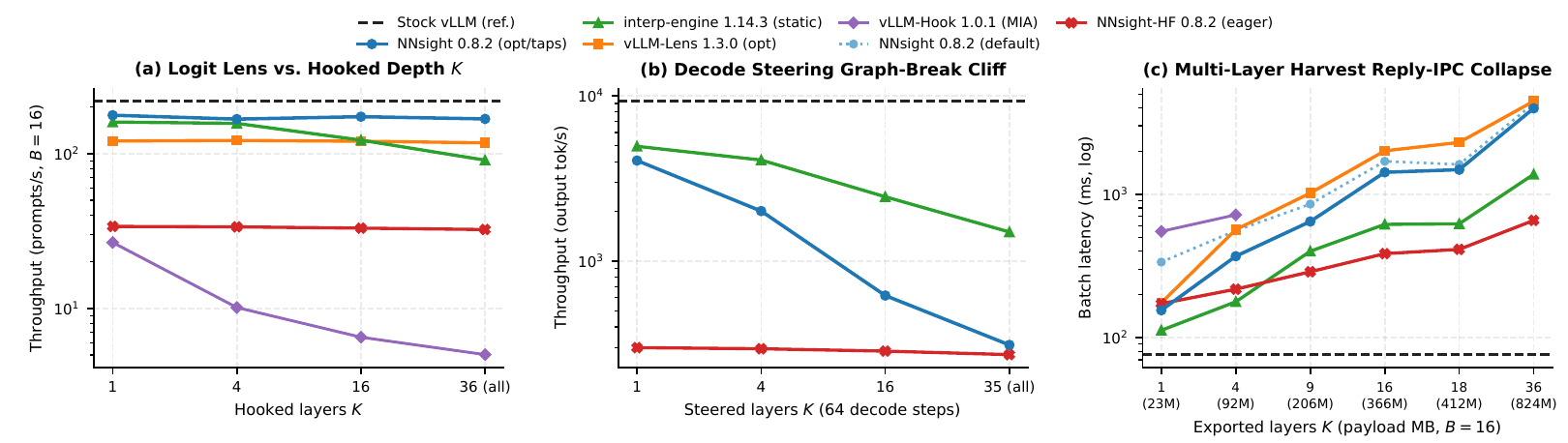}
\caption{Hook-cardinality and export-volume scaling on \qweneight (1$\times$H100, \texttt{bfloat16}).
\textbf{(a)}~Logit lens ($B=16$, \ultrachat) stays flat across $K \in \{1,4,16,36\}$ under in-worker reduction (\nnsight taps, \vllmlens opt) while host-transfer wrappers degrade or OOM at $B=256$.
\textbf{(b)}~64-step decode steering ($B=256$, \ultrachat) exposes a $13.1\times$ graph-break cliff in \nnsight taps vs.\ $3.3\times$ in \interpengine static.
\textbf{(c)}~Multi-layer activation harvesting ($B=16$, \wikitextraw, $23\rightarrow 826$\,MB) collapses reply-IPC serving ($15.7\text{--}50.3\times$ overhead at $K=36$; timeout on \vllmhook for $K \ge 9$) vs.\ $4.3\times$ in-process \hfshort.}
\label{fig:eval-layers}
\end{figure*}

Sweeping hooked depth $K \in \{1..L\}$ on \qweneight (\Cref{fig:eval-layers}) exposes three distinct scaling regimes across readout, decode edit, and recording workloads.

\paragraph{In-worker reduction across $K$ layers (a).}
On multi-layer logit lens (\Cref{fig:eval-layers}a), systems that reduce activations inside the worker remain nearly invariant from $K=1$ to $K=36$: \nnsight taps holds $177 \rightarrow 168\text{ prompts/s}$ at $B=16$ ($206 \rightarrow 202$ at $B=256$), and \vllmlens opt holds $121 \rightarrow 118$ ($175 \rightarrow 168$ at $B=256$).
Because each hooked layer emits a single scalar token ID without retaining raw hidden states, memory and IPC stay negligible.
By contrast, \interpengine static and \vllmhook stage $K$-layer hidden tensors before projection, so HBM and transfer grow linearly with $K \cdot B$: throughput drops $1.8\times$ and $5.3\times$ at $B=16$, and both OOM at $B=256, K=36$.

\paragraph{Graph-break cliff in multi-layer decode steering (b).}
During 64-step decode steering at $B=256$ (\Cref{fig:eval-layers}b), sweeping hooked depth from $K=1$ to $K=35$ exposes a sharp divergence between breakable graphs and static intervention tables.
\nnsight taps drops $13.1\times$ ($4{,}064 \rightarrow 311\text{ tok/s}$) because breakable CUDA graphs split the forward pass into $K+1$ fragments with a host resume boundary at every hooked layer, degenerating toward eager per-layer dispatch as $K \rightarrow L$.
\interpengine static instead indexes pre-allocated GPU steering vectors inside piecewise graphs without returning to Python per layer, dropping only $3.3\times$ ($4{,}954 \rightarrow 1{,}501\text{ tok/s}$, $\text{TPOT}=18.0 \rightarrow 20.4$\,ms) and finishing $4.8\times$ faster than \nnsight taps at $K=35$.

\paragraph{Reply-IPC cliff in multi-layer activation harvesting (c).}
Exporting all valid \wikitextraw tokens at $B=16$ (\Cref{fig:eval-layers}c) scales the returned payload from $23$\,MB at $K=1$ to $826$\,MB at $K=36$.
Because serving wrappers ship captured tensors back through \vllm's request-reply IPC path (GPU$\rightarrow$CPU copies plus ZMQ/pickle serialization), batch latency explodes at $K=36$ to $3{,}970$\,ms ($50.3\times$ stock \vllm) in \nnsight taps, $4{,}453$\,ms ($46.1\times$) in \vllmlens opt, and $1{,}376$\,ms ($15.7\times$) in \interpengine static, while \vllmhook hits 60\,s timeouts for all $K \ge 9$.
In-process \nnsight-\hfshort accesses tensors directly without IPC and incurs only $4.3\times$ overhead ($657$\,ms), demonstrating that high-volume activation recording on serving engines requires out-of-band worker export stores rather than reply IPC.\looseness=-1
\section{Lessons and Discussion}
\label{sec:lessons}

\textbf{For interpretability researchers.}
The best system stack for white-box interpretability depends on the operation being performed, the arrival regime, and the programmability needs: gradient attribution and direct $T\times T$ attention inspection remain bound to eager frameworks (\Cref{sec:eval-support}), which also avoid reply-IPC serialization overhead on bulk multi-layer activation harvests (\Cref{sec:eval-layers}), whereas realistic variable-length prompts, multi-GPU models (14B--72B), 64-step decode edits, and concurrent traffic decisively favor serving engines (\Cref{sec:eval-cost}). Within serving engines, static intervention tables (\interpengine) scale far better than breakable CUDA graphs when steering many layers during decode ($4.8\times$ faster at $K=35$), whereas programmable hook or trace APIs (\nnsight, \vllmlens) remain essential for data-dependent conditional monitors, composed edits, and hybrid architectures.\looseness=-1

\textbf{For runtime and engine developers.} Native white-box serving requires five primitives beyond standard generation:
(1)~graph-preserving hooks that do not fragment linearly with hooked depth $K$ (static intervention tables or fused hook dispatch);
(2)~in-worker token slicing and GPU unembedding so multi-layer readouts stay flat across $K$ without hitting 4\,GiB IPC limits;
(3)~out-of-band worker-side export stores (bypassing request reply IPC) for multi-layer activation harvesting;
(4)~coordinate virtualization that auto-gathers sharded states across \tp/\pp ranks and exposes pre-kernel Q/K and router hooks; and
(5)~stable hook contracts (including hook-aware KV prefix isolation) that abstract fused \texttt{(hidden, residual)} tuples and protect saved tensors from in-place buffer reuse. These gaps motivate both a dedicated interpretability inference engine and a distributed training-backend engine (Megatron-LM~\citep{shoeybi2019megatron,narayanan2021efficient} or FSDP) for gradients.\looseness=-1

\textbf{Limitations.} Our study focuses on autoregressive text LLMs (dense, MoE, and hybrid Transformer models) with
open-source wrappers on stock \vllm/\hfshort in isolated single-workload cells with prefix caching disabled; multimodal
(e.g., vision-language and audio) and diffusion models, custom-modified engines, mixed-tenant hooked/unhooked traffic,
hook-aware prefix caching, long-context/agentic reasoning, and automated distributed verification remain open.\looseness=-1
 
\nocite{neuronpedia2026jlens}
\bibliography{refs}

\begin{thebibliography}{73}
\providecommand{\natexlab}[1]{#1}
\providecommand{\url}[1]{\texttt{#1}}
\expandafter\ifx\csname urlstyle\endcsname\relax
  \providecommand{\doi}[1]{doi: #1}\else
  \providecommand{\doi}{doi: \begingroup \urlstyle{rm}\Url}\fi

\bibitem[Alain \& Bengio(2017)Alain and Bengio]{alain2017understanding}
Alain, G. and Bengio, Y.
\newblock Understanding intermediate layers using linear classifier probes.
\newblock In \emph{5th International Conference on Learning Representations,
  Workshop Track}, 2017.

\bibitem[Ameisen et~al.(2025)Ameisen, Lindsey, Pearce, Gurnee, Turner, Chen,
  Citro, Abrahams, Carter, Hosmer, Marcus, Sklar, Templeton, Bricken,
  McDougall, Cunningham, Henighan, Jermyn, Jones, Persic, Qi, Thompson,
  Zimmerman, Rivoire, Conerly, Olah, and Batson]{ameisen2025circuit}
Ameisen, E., Lindsey, J., Pearce, A., Gurnee, W., Turner, N.~L., Chen, B.,
  Citro, C., Abrahams, D., Carter, S., Hosmer, B., Marcus, J., Sklar, M.,
  Templeton, A., Bricken, T., McDougall, C., Cunningham, H., Henighan, T.,
  Jermyn, A., Jones, A., Persic, A., Qi, Z., Thompson, T.~B., Zimmerman, S.,
  Rivoire, K., Conerly, T., Olah, C., and Batson, J.
\newblock Circuit tracing: Revealing computational graphs in language models.
\newblock \emph{Transformer Circuits Thread}, 2025.
\newblock URL
  \url{https://transformer-circuits.pub/2025/attribution-graphs/methods.html}.

\bibitem[Baker et~al.(2025)Baker, Huizinga, Gao, Dou, Guan, Madry, Zaremba,
  Pachocki, and Farhi]{baker2025monitoring}
Baker, B., Huizinga, J., Gao, L., Dou, Z., Guan, M.~Y., Madry, A., Zaremba, W.,
  Pachocki, J., and Farhi, D.
\newblock Monitoring reasoning models for misbehavior and the risks of
  promoting obfuscation.
\newblock \emph{arXiv preprint arXiv:2503.11926}, 2025.

\bibitem[Belinkov(2022)]{belinkov2022probing}
Belinkov, Y.
\newblock Probing classifiers: Promises, shortcomings, and advances.
\newblock \emph{Computational Linguistics}, 48\penalty0 (1):\penalty0 207--219,
  2022.
\newblock \doi{10.1162/coli_a_00422}.

\bibitem[Belrose et~al.(2023)Belrose, Ostrovsky, McKinney, Furman, Smith,
  Halawi, Biderman, and Steinhardt]{belrose2023eliciting}
Belrose, N., Ostrovsky, I., McKinney, L., Furman, Z., Smith, L., Halawi, D.,
  Biderman, S., and Steinhardt, J.
\newblock Eliciting latent predictions from transformers with the tuned lens.
\newblock \emph{arXiv preprint arXiv:2303.08112}, 2023.

\bibitem[Bereska \& Gavves(2024)Bereska and Gavves]{bereska2024mechanistic}
Bereska, L. and Gavves, E.
\newblock Mechanistic interpretability for {AI} safety -- a review.
\newblock \emph{Transactions on Machine Learning Research}, 2024.

\bibitem[Bergen et~al.(2026)Bergen, Bhalla, Lee, Widawsky, Nasvytis, Watts,
  Boppana, Baskaran, Hazra, Byun, Geiger, Lewis, Kowal, Shyam, Fel, McGrath,
  Lubana, and Merullo]{bergen2026monitoring}
Bergen, L., Bhalla, U., Lee, A., Widawsky, B., Nasvytis, L., Watts, C.,
  Boppana, S., Baskaran, S., Hazra, D., Byun, M., Geiger, A., Lewis, O., Kowal,
  M., Shyam, V., Fel, T., McGrath, T., Lubana, E.~S., and Merullo, J.
\newblock Monitoring and discovering reward hacking with internal
  representations during {LLM} evaluations.
\newblock \emph{arXiv preprint arXiv:2609.19101}, 2026.

\bibitem[Blum et~al.(2026)Blum, Silberstein, and David]{blum2026xmix}
Blum, M., Silberstein, M., and David, Y.
\newblock {xMIx}: High-performance serving-time platform for mechanistic
  interpretability apps.
\newblock \emph{arXiv preprint arXiv:2607.22595}, 2026.

\bibitem[Chen et~al.(2026)Chen, Arditi, Sleight, Evans, and
  Lindsey]{chen2026persona}
Chen, R., Arditi, A., Sleight, H., Evans, O., and Lindsey, J.
\newblock Persona vectors: Monitoring and controlling character traits in
  language models.
\newblock In \emph{Advances in Neural Information Processing Systems}, 2026.

\bibitem[Chen et~al.(2025)Chen, Benton, Radhakrishnan, Uesato, Denison,
  Schulman, Somani, Hase, Wagner, Roger, Mikulik, Bowman, Leike, Kaplan, and
  Perez]{chen2025reasoning}
Chen, Y., Benton, J., Radhakrishnan, A., Uesato, J., Denison, C., Schulman, J.,
  Somani, A., Hase, P., Wagner, M., Roger, F., Mikulik, V., Bowman, S.~R.,
  Leike, J., Kaplan, J., and Perez, E.
\newblock Reasoning models don't always say what they think.
\newblock \emph{arXiv preprint arXiv:2505.05410}, 2025.

\bibitem[Conmy et~al.(2023)Conmy, Mavor-Parker, Lynch, Heimersheim, and
  Garriga-Alonso]{conmy2023towards}
Conmy, A., Mavor-Parker, A., Lynch, A., Heimersheim, S., and Garriga-Alonso, A.
\newblock Towards automated circuit discovery for mechanistic interpretability.
\newblock In \emph{Advances in Neural Information Processing Systems},
  volume~36, pp.\  16318--16352. Curran Associates, Inc., 2023.
\newblock \doi{10.52202/075280-0719}.

\bibitem[Cooney \& Black(2026)Cooney and Black]{cooney2026vllmlens}
Cooney, A. and Black, S.
\newblock {vLLM-Lens}: Fast interpretability tooling that scales to
  trillion-parameter models.
\newblock LessWrong, April 2026.
\newblock URL \url{https://www.lesswrong.com/posts/3bs27nZQuEcKhXf7q}.
\newblock Code at \url{https://github.com/UKGovernmentBEIS/vllm-lens}.

\bibitem[Cunningham et~al.(2026)Cunningham, Wei, Wang, Persic, Peng,
  Abderrachid, Agarwal, Chen, Dau, Dimitriev, Howard, Hua, Gilson, Lin, Liu,
  Mikulik, Mittapalli, O'Hara, Pan, Saxena, Silverstein, Song, Zhou, Leike,
  Kaplan, Perez, and Sharma]{cunningham2026constitutional}
Cunningham, H., Wei, J., Wang, Z., Persic, A., Peng, A., Abderrachid, J.,
  Agarwal, R., Chen, B., Dau, A., Dimitriev, A., Howard, L., Hua, Y., Gilson,
  R., Lin, M., Liu, C., Mikulik, V., Mittapalli, R., O'Hara, C., Pan, J.,
  Saxena, N., Silverstein, A., Song, Y., Zhou, G., Leike, J., Kaplan, J.,
  Perez, E., and Sharma, M.
\newblock {Constitutional} {Classifiers++}: Efficient production-grade defenses
  against universal jailbreaks.
\newblock In \emph{The Fourteenth International Conference on Learning
  Representations}, pp.\  48038--48054, 2026.

\bibitem[Dao \& Gu(2024)Dao and Gu]{dao2024transformers}
Dao, T. and Gu, A.
\newblock Transformers are {SSM}s: Generalized models and efficient algorithms
  through structured state space duality.
\newblock In \emph{Proceedings of the 41st International Conference on Machine
  Learning}, volume 235 of \emph{Proceedings of Machine Learning Research},
  pp.\  10041--10071. PMLR, 2024.

\bibitem[Dao et~al.(2022)Dao, Fu, Ermon, Rudra, and
  R\'{e}]{dao2022flashattention}
Dao, T., Fu, D., Ermon, S., Rudra, A., and R\'{e}, C.
\newblock {FlashAttention}: Fast and memory-efficient exact attention with
  {IO}-awareness.
\newblock In \emph{Advances in Neural Information Processing Systems},
  volume~35, pp.\  16344--16359. Curran Associates, Inc., 2022.
\newblock \doi{10.52202/068431-1189}.

\bibitem[Ding et~al.(2023)Ding, Chen, Xu, Qin, Hu, Liu, Sun, and
  Zhou]{ding2023enhancing}
Ding, N., Chen, Y., Xu, B., Qin, Y., Hu, S., Liu, Z., Sun, M., and Zhou, B.
\newblock Enhancing chat language models by scaling high-quality instructional
  conversations.
\newblock In \emph{Proceedings of the 2023 Conference on Empirical Methods in
  Natural Language Processing}, pp.\  3029--3051, 2023.

\bibitem[Dumas(2025)]{dumas2025nnterp}
Dumas, C.
\newblock nnterp: A standardized interface for mechanistic interpretability of
  transformers.
\newblock \emph{arXiv preprint arXiv:2511.14465}, 2025.
\newblock NeurIPS 2025 Mechanistic Interpretability Workshop.

\bibitem[Fang et~al.(2026)Fang, Ko, Swaminathan, Zhang, and Chen]{fang2026mia}
Fang, Y., Ko, C.-Y., Swaminathan, S., Zhang, T., and Chen, P.-Y.
\newblock {MIA}: Runtime-reconfigurable access to model internals in {LLM}
  inference engines.
\newblock Technical report, October 2026.
\newblock URL
  \url{https://github.com/IBM/vLLM-Hook/blob/main/docs/MIA_Arxiv_.pdf}.

\bibitem[Ferrando et~al.(2024)Ferrando, Sarti, Bisazza, and
  Costa-juss{\`a}]{ferrando2024primer}
Ferrando, J., Sarti, G., Bisazza, A., and Costa-juss{\`a}, M.~R.
\newblock A primer on the inner workings of {Transformer}-based language
  models.
\newblock \emph{arXiv preprint arXiv:2405.00208}, 2024.

\bibitem[Fiotto-Kaufman et~al.(2025)Fiotto-Kaufman, Loftus, Todd, Brinkmann,
  Pal, Troitskii, Ripa, Belfki, Rager, Juang, Mueller, Marks, Sen~Sharma,
  Lucchetti, Prakash, Brodley, Guha, Bell, Wallace, and
  Bau]{fiottokaufman2025nnsight}
Fiotto-Kaufman, J., Loftus, A., Todd, E., Brinkmann, J., Pal, K., Troitskii,
  D., Ripa, M., Belfki, A., Rager, C., Juang, C., Mueller, A., Marks, S.,
  Sen~Sharma, A., Lucchetti, F., Prakash, N., Brodley, C., Guha, A., Bell, J.,
  Wallace, B., and Bau, D.
\newblock {NNsight} and {NDIF}: Democratizing access to open-weight foundation
  model internals.
\newblock In \emph{The Thirteenth International Conference on Learning
  Representations}, pp.\  92337--92370, 2025.

\bibitem[Geiger et~al.(2024)Geiger, Wu, Potts, Icard, and
  Goodman]{geiger2024finding}
Geiger, A., Wu, Z., Potts, C., Icard, T., and Goodman, N.
\newblock Finding alignments between interpretable causal variables and
  distributed neural representations.
\newblock In \emph{Proceedings of the Third Conference on Causal Learning and
  Reasoning}, volume 236 of \emph{Proceedings of Machine Learning Research},
  pp.\  160--187. PMLR, 2024.

\bibitem[Geiger et~al.(2025)Geiger, Ibeling, Zur, Chaudhary, Chauhan, Huang,
  Arora, Wu, Goodman, Potts, and Icard]{geiger2025causal}
Geiger, A., Ibeling, D., Zur, A., Chaudhary, M., Chauhan, S., Huang, J., Arora,
  A., Wu, Z., Goodman, N., Potts, C., and Icard, T.
\newblock Causal abstraction: A theoretical foundation for mechanistic
  interpretability.
\newblock \emph{Journal of Machine Learning Research}, 26\penalty0
  (83):\penalty0 1--64, 2025.

\bibitem[{Goodfire}(2026{\natexlab{a}})]{goodfire2026baseten}
{Goodfire}.
\newblock Goodfire and {Baseten} partner to bring frontier safety to open
  models.
\newblock Goodfire blog, October 2026{\natexlab{a}}.
\newblock URL \url{https://www.goodfire.com/blog/goodfire-baseten-partnership}.

\bibitem[{Goodfire}(2026{\natexlab{b}})]{goodfire2026causalab}
{Goodfire}.
\newblock causalab: Causal analysis of neural networks.
\newblock GitHub repository, 2026{\natexlab{b}}.
\newblock URL \url{https://github.com/goodfire-ai/causalab}.
\newblock Accessed 2026-10-26.

\bibitem[Gurnee et~al.(2026)Gurnee, Sofroniew, Pearce, Piotrowski, Kauvar,
  Chen, Soligo, Bogdan, Ong, Wang, Thompson, Abrahams, Kantamneni, Ameisen,
  Batson, and Lindsey]{gurnee2026verbalizable}
Gurnee, W., Sofroniew, N., Pearce, A., Piotrowski, M., Kauvar, I., Chen, R.,
  Soligo, A., Bogdan, P., Ong, E., Wang, R., Thompson, B., Abrahams, D.,
  Kantamneni, S., Ameisen, E., Batson, J., and Lindsey, J.
\newblock Verbalizable representations form a global workspace in language
  models.
\newblock \emph{Transformer Circuits Thread}, 2026.
\newblock URL \url{https://transformer-circuits.pub/2026/workspace/index.html}.
\newblock arXiv:2607.15495. Evaluation prompts at
  \url{https://github.com/anthropics/jacobian-lens}.

\bibitem[Hao et~al.(2023)Hao, Zhao, Bao, Berard, Constable, Aziz, and
  Liu]{hao2023torchbench}
Hao, Y., Zhao, X., Bao, B., Berard, D., Constable, W., Aziz, A., and Liu, X.
\newblock {TorchBench}: Benchmarking {PyTorch} with high {API} surface
  coverage.
\newblock \emph{arXiv preprint arXiv:2304.14226}, 2023.

\bibitem[Huang et~al.(2024)Huang, Wu, Potts, Geva, and Geiger]{huang2024ravel}
Huang, J., Wu, Z., Potts, C., Geva, M., and Geiger, A.
\newblock {RAVEL}: Evaluating interpretability methods on disentangling
  language model representations.
\newblock In \emph{Proceedings of the 62nd Annual Meeting of the {A}ssociation
  for {C}omputational {L}inguistics (Volume 1: Long Papers)}, pp.\  8669--8687.
  Association for Computational Linguistics, 2024.
\newblock \doi{10.18653/v1/2024.acl-long.470}.

\bibitem[Huben et~al.(2024)Huben, Cunningham, Smith, Ewart, and
  Sharkey]{huben2024sparse}
Huben, R., Cunningham, H., Smith, L., Ewart, A., and Sharkey, L.
\newblock Sparse autoencoders find highly interpretable features in language
  models.
\newblock In \emph{The Twelfth International Conference on Learning
  Representations}, pp.\  7827--7845, 2024.

\bibitem[Karvonen et~al.(2025)Karvonen, Rager, Lin, Tigges, Bloom, Chanin, Lau,
  Farrell, Mcdougall, Ayonrinde, Till, Wearden, Conmy, Marks, and
  Nanda]{karvonen2025saebench}
Karvonen, A., Rager, C., Lin, J., Tigges, C., Bloom, J.~I., Chanin, D., Lau,
  Y.-T., Farrell, E., Mcdougall, C.~S., Ayonrinde, K., Till, D., Wearden, M.,
  Conmy, A., Marks, S., and Nanda, N.
\newblock {SAEB}ench: A comprehensive benchmark for sparse autoencoders in
  language model interpretability.
\newblock In \emph{Proceedings of the 42nd International Conference on Machine
  Learning}, volume 267 of \emph{Proceedings of Machine Learning Research},
  pp.\  29223--29264. PMLR, 2025.

\bibitem[Ko \& Chen(2026)Ko and Chen]{ko2026vllm}
Ko, C.-Y. and Chen, P.-Y.
\newblock {vLLM} {Hook} v0: A plug-in for programming model internals on
  {vLLM}.
\newblock \emph{arXiv preprint arXiv:2603.06588}, 2026.

\bibitem[Kram{\'a}r et~al.(2024)Kram{\'a}r, Lieberum, Shah, and
  Nanda]{kramar2024atp}
Kram{\'a}r, J., Lieberum, T., Shah, R., and Nanda, N.
\newblock {AtP*}: An efficient and scalable method for localizing {LLM}
  behaviour to components.
\newblock \emph{arXiv preprint arXiv:2403.00745}, 2024.

\bibitem[Kram{\'a}r et~al.(2026)Kram{\'a}r, Engels, Wang, Chughtai, Shah,
  Nanda, and Conmy]{kramar2026building}
Kram{\'a}r, J., Engels, J., Wang, Z., Chughtai, B., Shah, R., Nanda, N., and
  Conmy, A.
\newblock Building production-ready probes for {Gemini}.
\newblock \emph{arXiv preprint arXiv:2601.11516}, 2026.

\bibitem[Kwon et~al.(2023)Kwon, Li, Zhuang, Sheng, Zheng, Yu, Gonzalez, Zhang,
  and Stoica]{kwon2023efficient}
Kwon, W., Li, Z., Zhuang, S., Sheng, Y., Zheng, L., Yu, C.~H., Gonzalez, J.,
  Zhang, H., and Stoica, I.
\newblock Efficient memory management for large language model serving with
  {PagedAttention}.
\newblock In \emph{Proceedings of the 29th Symposium on Operating Systems
  Principles}, pp.\  611--626. ACM, 2023.
\newblock \doi{10.1145/3600006.3613165}.

\bibitem[Lieberum et~al.(2024)Lieberum, Rajamanoharan, Conmy, Smith, Sonnerat,
  Varma, Kramar, Dragan, Shah, and Nanda]{lieberum2024gemma}
Lieberum, T., Rajamanoharan, S., Conmy, A., Smith, L., Sonnerat, N., Varma, V.,
  Kramar, J., Dragan, A., Shah, R., and Nanda, N.
\newblock {Gemma} {Scope}: Open sparse autoencoders everywhere all at once on
  {Gemma} 2.
\newblock In \emph{Proceedings of the 7th {B}lackbox{NLP} Workshop: Analyzing
  and Interpreting Neural Networks for {NLP}}, pp.\  278--300. Association for
  Computational Linguistics, 2024.
\newblock \doi{10.18653/v1/2024.blackboxnlp-1.19}.

\bibitem[Lin(2026)]{lin2026interpengine}
Lin, J.
\newblock Introducing: interp-engine.
\newblock Neuronpedia blog, August 2026.
\newblock URL \url{https://www.neuronpedia.org/blog/interp-engine}.
\newblock Code at \url{https://github.com/decoderesearch/interp-engine}.

\bibitem[Lu et~al.(2026)Lu, Gallagher, Michala, Fish, and
  Lindsey]{lu2026assistant}
Lu, C., Gallagher, J., Michala, J., Fish, K., and Lindsey, J.
\newblock The {Assistant} {Axis}: Situating and stabilizing the default persona
  of language models.
\newblock In \emph{Proceedings of the 43rd International Conference on Machine
  Learning}, volume 306 of \emph{Proceedings of Machine Learning Research},
  pp.\  80955--81003. PMLR, 2026.

\bibitem[Meng et~al.(2022)Meng, Bau, Andonian, and Belinkov]{meng2022locating}
Meng, K., Bau, D., Andonian, A., and Belinkov, Y.
\newblock Locating and editing factual associations in {GPT}.
\newblock In \emph{Advances in Neural Information Processing Systems},
  volume~35, pp.\  17359--17372. Curran Associates, Inc., 2022.
\newblock \doi{10.52202/068431-1262}.

\bibitem[Merity et~al.(2017)Merity, Xiong, Bradbury, and
  Socher]{merity2017pointer}
Merity, S., Xiong, C., Bradbury, J., and Socher, R.
\newblock Pointer sentinel mixture models.
\newblock In \emph{5th International Conference on Learning Representations},
  2017.

\bibitem[Mueller et~al.(2025)Mueller, Geiger, Wiegreffe, Arad, Arcuschin,
  Belfki, Chan, Fiotto-Kaufman, Haklay, Hanna, Huang, Gupta, Nikankin, Orgad,
  Prakash, Reusch, Sankaranarayanan, Shao, Stolfo, Tutek, Zur, Bau, and
  Belinkov]{mueller2025mib}
Mueller, A., Geiger, A., Wiegreffe, S., Arad, D., Arcuschin, I., Belfki, A.,
  Chan, Y.~S., Fiotto-Kaufman, J.~F., Haklay, T., Hanna, M., Huang, J., Gupta,
  R., Nikankin, Y., Orgad, H., Prakash, N., Reusch, A., Sankaranarayanan, A.,
  Shao, S., Stolfo, A., Tutek, M., Zur, A., Bau, D., and Belinkov, Y.
\newblock {MIB}: A mechanistic interpretability benchmark.
\newblock In \emph{Proceedings of the 42nd International Conference on Machine
  Learning}, volume 267 of \emph{Proceedings of Machine Learning Research},
  pp.\  45069--45108. PMLR, 2025.

\bibitem[Nanda(2023)]{nanda2023attribution}
Nanda, N.
\newblock Attribution patching: Activation patching at industrial scale.
\newblock Blog post, February 2023.
\newblock URL
  \url{https://www.neelnanda.io/mechanistic-interpretability/attribution-patching}.

\bibitem[Nanda \& Bloom(2022)Nanda and Bloom]{nanda2022transformerlens}
Nanda, N. and Bloom, J.
\newblock {TransformerLens}.
\newblock GitHub repository, 2022.
\newblock URL \url{https://github.com/TransformerLensOrg/TransformerLens}.

\bibitem[Narayanan et~al.(2021)Narayanan, Shoeybi, Casper, LeGresley, Patwary,
  Korthikanti, Vainbrand, Kashinkunti, Bernauer, Catanzaro, Phanishayee, and
  Zaharia]{narayanan2021efficient}
Narayanan, D., Shoeybi, M., Casper, J., LeGresley, P., Patwary, M.,
  Korthikanti, V., Vainbrand, D., Kashinkunti, P., Bernauer, J., Catanzaro, B.,
  Phanishayee, A., and Zaharia, M.
\newblock Efficient large-scale language model training on {GPU} clusters using
  {Megatron}-{LM}.
\newblock In \emph{Proceedings of the International Conference for High
  Performance Computing, Networking, Storage and Analysis}, pp.\  1--15. ACM,
  2021.
\newblock \doi{10.1145/3458817.3476209}.

\bibitem[{Neuronpedia}(2026)]{neuronpedia2026jlens}
{Neuronpedia}.
\newblock jacobian-lens.
\newblock Hugging Face model repository, 2026.
\newblock URL \url{https://huggingface.co/neuronpedia/jacobian-lens}.

\bibitem[{nostalgebraist}(2020)]{nostalgebraist2020interpreting}
{nostalgebraist}.
\newblock interpreting {GPT}: the logit lens.
\newblock LessWrong, August 2020.
\newblock URL
  \url{https://www.lesswrong.com/posts/AcKRB8wDpdaN6v6ru/interpreting-gpt-the-logit-lens}.

\bibitem[{NVIDIA}(2025)]{nvidia2025nemotron3nano}
{NVIDIA}.
\newblock {Nemotron} 3 nano: Open, efficient mixture-of-experts hybrid
  {Mamba}-{Transformer} model for agentic reasoning.
\newblock \emph{arXiv preprint arXiv:2512.20848}, 2025.

\bibitem[{NVIDIA}(2026)]{nvidia2026cudagraphs}
{NVIDIA}.
\newblock {CUDA} programming guide: {CUDA} graphs.
\newblock NVIDIA documentation, 2026.
\newblock URL
  \url{https://docs.nvidia.com/cuda/cuda-programming-guide/04-special-topics/cuda-graphs.html}.
\newblock Accessed 2026-10-26.

\bibitem[{OpenAI}(2026)]{openai2026detecting}
{OpenAI}.
\newblock How we detect frontier model misalignment.
\newblock OpenAI blog, October 2026.
\newblock URL
  \url{https://openai.com/index/how-we-detect-frontier-model-misalignment/}.

\bibitem[Poupart(2025)]{poupart2025tdhook}
Poupart, Y.
\newblock {TDHook}: A lightweight framework for interpretability.
\newblock \emph{arXiv preprint arXiv:2509.25475}, 2025.

\bibitem[{Qwen Team}(2026)]{qwen2026qwen35}
{Qwen Team}.
\newblock {Qwen3.5}: Towards native multimodal agents.
\newblock Qwen blog, February 2026.
\newblock URL \url{https://qwen.ai/blog?id=qwen3.5}.

\bibitem[Reddi et~al.(2020)Reddi, Cheng, Kanter, Mattson, Schmuelling, Wu,
  Anderson, Breughe, Charlebois, Chou, et~al.]{reddi2020mlperf}
Reddi, V.~J., Cheng, C., Kanter, D., Mattson, P., Schmuelling, G., Wu, C.-J.,
  Anderson, B., Breughe, M., Charlebois, M., Chou, W., et~al.
\newblock {MLPerf} inference benchmark.
\newblock In \emph{2020 ACM/IEEE 47th Annual International Symposium on
  Computer Architecture (ISCA)}, pp.\  446--459. IEEE, 2020.
\newblock \doi{10.1109/isca45697.2020.00045}.

\bibitem[Rimsky et~al.(2024)Rimsky, Gabrieli, Schulz, Tong, Hubinger, and
  Turner]{rimsky2024steering}
Rimsky, N., Gabrieli, N., Schulz, J., Tong, M., Hubinger, E., and Turner, A.
\newblock Steering {L}lama 2 via contrastive activation addition.
\newblock In \emph{Proceedings of the 62nd Annual Meeting of the {A}ssociation
  for {C}omputational {L}inguistics (Volume 1: Long Papers)}, pp.\
  15504--15522. Association for Computational Linguistics, 2024.
\newblock \doi{10.18653/v1/2024.acl-long.828}.

\bibitem[Schroeder et~al.(2006)Schroeder, Wierman, and
  Harchol-Balter]{schroeder2006open}
Schroeder, B., Wierman, A., and Harchol-Balter, M.
\newblock Open versus closed: A cautionary tale.
\newblock In \emph{3rd Symposium on Networked Systems Design \& Implementation
  (NSDI 06)}. USENIX Association, 2006.

\bibitem[Shoeybi et~al.(2019)Shoeybi, Patwary, Puri, LeGresley, Casper, and
  Catanzaro]{shoeybi2019megatron}
Shoeybi, M., Patwary, M., Puri, R., LeGresley, P., Casper, J., and Catanzaro,
  B.
\newblock {Megatron}-{LM}: Training multi-billion parameter language models
  using model parallelism.
\newblock \emph{arXiv preprint arXiv:1909.08053}, 2019.

\bibitem[Su et~al.(2024)Su, Ahmed, Lu, Pan, Bo, and Liu]{su2024roformer}
Su, J., Ahmed, M., Lu, Y., Pan, S., Bo, W., and Liu, Y.
\newblock {RoFormer}: Enhanced transformer with rotary position embedding.
\newblock \emph{Neurocomputing}, 568:\penalty0 127063, 2024.
\newblock \doi{10.1016/j.neucom.2023.127063}.

\bibitem[Syed et~al.(2024)Syed, Rager, and Conmy]{syed2024attribution}
Syed, A., Rager, C., and Conmy, A.
\newblock Attribution patching outperforms automated circuit discovery.
\newblock In \emph{Proceedings of the 7th {B}lackbox{NLP} Workshop: Analyzing
  and Interpreting Neural Networks for {NLP}}, pp.\  407--416. Association for
  Computational Linguistics, 2024.
\newblock \doi{10.18653/v1/2024.blackboxnlp-1.25}.

\bibitem[Tillet et~al.(2019)Tillet, Kung, and Cox]{tillet2019triton}
Tillet, P., Kung, H.~T., and Cox, D.
\newblock {Triton}: An intermediate language and compiler for tiled neural
  network computations.
\newblock In \emph{Proceedings of the 3rd ACM SIGPLAN International Workshop on
  Machine Learning and Programming Languages}, pp.\  10--19. ACM, 2019.
\newblock \doi{10.1145/3315508.3329973}.

\bibitem[{TransformerLens Contributors}(2026)]{transformerlens2026drivers}
{TransformerLens Contributors}.
\newblock Execution backends (the driver system).
\newblock TransformerLens documentation, 2026.
\newblock URL
  \url{https://github.com/TransformerLensOrg/TransformerLens/blob/main/docs/source/content/drivers.md}.
\newblock Accessed 2026-10-26.

\bibitem[Turner et~al.(2023)Turner, Thiergart, Leech, Udell, Vazquez, Mini, and
  MacDiarmid]{turner2023steering}
Turner, A.~M., Thiergart, L., Leech, G., Udell, D., Vazquez, J.~J., Mini, U.,
  and MacDiarmid, M.
\newblock Steering language models with activation engineering.
\newblock \emph{arXiv preprint arXiv:2308.10248}, 2023.

\bibitem[Vig et~al.(2020)Vig, Gehrmann, Belinkov, Qian, Nevo, Singer, and
  Shieber]{vig2020investigating}
Vig, J., Gehrmann, S., Belinkov, Y., Qian, S., Nevo, D., Singer, Y., and
  Shieber, S.
\newblock Investigating gender bias in language models using causal mediation
  analysis.
\newblock In \emph{Advances in Neural Information Processing Systems},
  volume~33, pp.\  12388--12401. Curran Associates, Inc., 2020.

\bibitem[Wang et~al.(2023)Wang, Variengien, Conmy, Shlegeris, and
  Steinhardt]{wang2023interpretability}
Wang, K., Variengien, A., Conmy, A., Shlegeris, B., and Steinhardt, J.
\newblock Interpretability in the wild: a circuit for indirect object
  identification in {GPT-2} small.
\newblock In \emph{The Eleventh International Conference on Learning
  Representations}, 2023.

\bibitem[Wilhelm et~al.(2026)Wilhelm, Wittkopp, and Kao]{wilhelm2026monitoring}
Wilhelm, P., Wittkopp, T., and Kao, O.
\newblock Monitoring emergent reward hacking during generation via internal
  activations.
\newblock \emph{arXiv preprint arXiv:2603.04069}, 2026.
\newblock ICLR 2026 Workshop on Principled Design for Trustworthy AI:
  Interpretability, Robustness, and Safety Across Modalities.

\bibitem[Wolf et~al.(2020)Wolf, Debut, Sanh, Chaumond, Delangue, Moi, Cistac,
  Rault, Louf, Funtowicz, Davison, Shleifer, von Platen, Ma, Jernite, Plu, Xu,
  Le~Scao, Gugger, Drame, Lhoest, and Rush]{wolf2020transformers}
Wolf, T., Debut, L., Sanh, V., Chaumond, J., Delangue, C., Moi, A., Cistac, P.,
  Rault, T., Louf, R., Funtowicz, M., Davison, J., Shleifer, S., von Platen,
  P., Ma, C., Jernite, Y., Plu, J., Xu, C., Le~Scao, T., Gugger, S., Drame, M.,
  Lhoest, Q., and Rush, A.
\newblock Transformers: State-of-the-art natural language processing.
\newblock In \emph{Proceedings of the 2020 Conference on Empirical Methods in
  Natural Language Processing: System Demonstrations}, pp.\  38--45.
  Association for Computational Linguistics, 2020.
\newblock \doi{10.18653/v1/2020.emnlp-demos.6}.

\bibitem[Wu et~al.(2024)Wu, Geiger, Arora, Huang, Wang, Goodman, Manning, and
  Potts]{wu2024pyvene}
Wu, Z., Geiger, A., Arora, A., Huang, J., Wang, Z., Goodman, N.~D., Manning,
  C.~D., and Potts, C.
\newblock \texttt{pyvene}: A library for understanding and improving
  {P}y{T}orch models via interventions.
\newblock In \emph{Proceedings of the 2024 Conference of the {N}orth {A}merican
  Chapter of the {A}ssociation for {C}omputational {L}inguistics: Human
  Language Technologies (Volume 3: System Demonstrations)}, pp.\  158--165.
  Association for Computational Linguistics, 2024.
\newblock \doi{10.18653/v1/2024.naacl-demo.16}.

\bibitem[Wu et~al.(2025)Wu, Arora, Geiger, Wang, Huang, Jurafsky, Manning, and
  Potts]{wu2025axbench}
Wu, Z., Arora, A., Geiger, A., Wang, Z., Huang, J., Jurafsky, D., Manning,
  C.~D., and Potts, C.
\newblock {A}x{B}ench: Steering {LLM}s? {E}ven simple baselines outperform
  sparse autoencoders.
\newblock In \emph{Proceedings of the 42nd International Conference on Machine
  Learning}, volume 267 of \emph{Proceedings of Machine Learning Research},
  pp.\  67035--67080. PMLR, 2025.

\bibitem[Xu et~al.(2026)Xu, Mei, Yan, Zhou, Zhang, Lu, Zhuang, and
  Shen]{xu2026easysteer}
Xu, H., Mei, X., Yan, Y., Zhou, R., Zhang, W., Lu, W., Zhuang, Y., and Shen, Y.
\newblock {E}asy{S}teer: A unified framework for high-performance and
  extensible {LLM} steering.
\newblock In \emph{Proceedings of the 2026 Conference on Empirical Methods in
  Natural Language Processing: System Demonstrations}, pp.\  24--35.
  Association for Computational Linguistics, 2026.
\newblock \doi{10.18653/2026.emnlp-demos.3}.

\bibitem[Yang et~al.(2025{\natexlab{a}})Yang, Li, Yang, Zhang, Hui, Zheng, Yu,
  Gao, Huang, Lv, et~al.]{yang2025qwen3}
Yang, A., Li, A., Yang, B., Zhang, B., Hui, B., Zheng, B., Yu, B., Gao, C.,
  Huang, C., Lv, C., et~al.
\newblock {Qwen3} technical report.
\newblock \emph{arXiv preprint arXiv:2505.09388}, 2025{\natexlab{a}}.

\bibitem[Yang et~al.(2025{\natexlab{b}})Yang, Kautz, and
  Hatamizadeh]{yang2025gated}
Yang, S., Kautz, J., and Hatamizadeh, A.
\newblock Gated delta networks: Improving {Mamba2} with delta rule.
\newblock In \emph{The Thirteenth International Conference on Learning
  Representations}, pp.\  29687--29707, 2025{\natexlab{b}}.

\bibitem[Yu et~al.(2022)Yu, Jeong, Kim, Kim, and Chun]{yu2022orca}
Yu, G.-I., Jeong, J.~S., Kim, G.-W., Kim, S., and Chun, B.-G.
\newblock {Orca}: A distributed serving system for {Transformer-Based}
  generative models.
\newblock In \emph{16th USENIX Symposium on Operating Systems Design and
  Implementation (OSDI 22)}, pp.\  521--538. USENIX Association, 2022.

\bibitem[Yu et~al.(2026)Yu, Xiong, Zhao, Wang, and Liu]{yu2026enabling}
Yu, N., Xiong, S., Zhao, Y., Wang, W., and Liu, Z.
\newblock Enabling performant and flexible model-internal observability for
  {LLM} inference.
\newblock \emph{arXiv preprint arXiv:2605.11093}, 2026.

\bibitem[Zhang \& Nanda(2024)Zhang and Nanda]{zhang2024towards}
Zhang, F. and Nanda, N.
\newblock Towards best practices of activation patching in language models:
  Metrics and methods.
\newblock In \emph{The Twelfth International Conference on Learning
  Representations}, pp.\  1651--1678, 2024.

\bibitem[Zhang et~al.(2026)Zhang, Zhang, Nie, Wang, Su, Wang, Wang, Yuan, Duan,
  Xue, Yu, Shang, Liang, Xiong, Shen, Tao, Liu, Jin, Xi, Zhang, Ananiadou, Gui,
  Xie, So, Sch{\"u}tze, Huang, Zhang, and Wong]{zhang2026locate}
Zhang, H., Zhang, Z., Nie, E., Wang, M., Su, Z., Wang, Y., Wang, Q., Yuan, S.,
  Duan, X., Xue, Q., Yu, Z., Shang, C., Liang, X., Xiong, J., Shen, H., Tao,
  C., Liu, Z., Jin, S., Xi, Z., Zhang, D., Ananiadou, S., Gui, T., Xie, R., So,
  H. K.-H., Sch{\"u}tze, H., Huang, X., Zhang, Q., and Wong, N.
\newblock Locate, steer, and improve: A practical survey of actionable
  mechanistic interpretability in large language models.
\newblock In \emph{Findings of the Association for Computational Linguistics:
  ACL 2026}, pp.\  10317--10362, 2026.

\bibitem[Zheng et~al.(2024)Zheng, Yin, Xie, Sun, Huang, Yu, Cao, Kozyrakis,
  Stoica, Gonzalez, Barrett, and Sheng]{zheng2024sglang}
Zheng, L., Yin, L., Xie, Z., Sun, C., Huang, J., Yu, C.~H., Cao, S., Kozyrakis,
  C., Stoica, I., Gonzalez, J.~E., Barrett, C., and Sheng, Y.
\newblock {SGLang}: Efficient execution of structured language model programs.
\newblock In \emph{Advances in Neural Information Processing Systems},
  volume~37, pp.\  62557--62583. Curran Associates, Inc., 2024.
\newblock \doi{10.52202/079017-2000}.

\bibitem[Zou et~al.(2023)Zou, Phan, Chen, Campbell, Guo, Ren, Pan, Yin,
  Mazeika, Dombrowski, Goel, Li, Byun, Wang, Mallen, Basart, Koyejo, Song,
  Fredrikson, Kolter, and Hendrycks]{zou2023representation}
Zou, A., Phan, L., Chen, S., Campbell, J., Guo, P., Ren, R., Pan, A., Yin, X.,
  Mazeika, M., Dombrowski, A.-K., Goel, S., Li, N., Byun, M.~J., Wang, Z.,
  Mallen, A., Basart, S., Koyejo, S., Song, D., Fredrikson, M., Kolter, J.~Z.,
  and Hendrycks, D.
\newblock Representation engineering: A top-down approach to {AI} transparency.
\newblock \emph{arXiv preprint arXiv:2310.01405}, 2023.

\end{thebibliography}
\bibliographystyle{mlsys2025}

\section*{AI Usage Disclosure}
\label{sec:ai-disclosure}

We used generative AI and agentic coding tools---specifically Claude (Opus and Fable) with Claude Code, OpenAI Codex/GPT (Astra and Sol) using Codex, and Google Gemini using Google Antigravity---during the development of this work as detailed below. All experimental designs, benchmark implementations, empirical measurements, and scientific claims were verified by the authors, who take full responsibility for the final manuscript.

\begin{itemize}
    \item \textbf{Ideation and experiment design:} The authors formulated the core research questions, the operational taxonomy (readout, edit, gradient, and record across four arrival regimes), workload semantics, model tiers (4B--72B), and evaluation metrics based on their expertise. During initial exploration, Claude (Opus and Fable) assisted in synthesizing prior work and surfacing candidate workloads and systems. Based on the authors' evaluation questions and target deliverables, Claude Opus and Google Gemini generated candidate evaluation plans, which the authors reviewed and finalized.
    \item \textbf{Literature search and survey:} To construct the 156-paper interpretability survey and 12-system catalog, the authors defined the search scope, seed papers, and inclusion criteria, and used an agent workflow orchestrated by GPT-Astra and executed by GPT-Sol to gather candidate works. Every included paper and system was manually audited by the authors against its primary text and source code to verify its primitive operations, execution regime, and workload mappings, followed by a secondary audit pass with Claude Opus to check for omissions or misclassifications.
    \item \textbf{Code generation and verification:} We developed the initial benchmark prototype iteratively with Claude Opus from seed workloads and systems, and subsequently designed a holistic refactor completed with Claude Opus. AI coding assistants were used to scaffold the benchmark harness, Docker container configurations, per-system backend adapters (\nnsight, \transformerlens, \vllm, \vllmlens, \vllmhook, and \interpengine), workload cells, and plotting scripts. All benchmark logic, hook implementations, and reference verification checks were reviewed and validated by the authors alongside auditing agents led by GPT-Astra.
    \item \textbf{Data generation:} No synthetic evaluation data were generated by AI for benchmark measurements; all workloads run on established public datasets (\counterfact, \mibioi, \wikitext, and multi-hop prompts) and released model weights.
    \item \textbf{Writing, figures, and tables:} The authors wrote the structural outlines, logical flow, and argumentation. Claude Opus and Google Gemini were used across multiple passes to expand initial drafts, condense and polish prose, format \LaTeX{} tables, and verify consistency between the text and empirical results. The overview illustration (\Cref{fig:workload-operations}) was designed by the authors and generated with Claude Fable from author sketches through iterative refinement; empirical figures and tables were produced from the evaluation plan specifications and refined by the authors for clarity. The authors completed a final pass over the entire manuscript to verify all claims, citations, and figures.
\end{itemize}

\clearpage
\appendix
\twocolumn[
\mlsystitle{Appendix}
\vskip 0.1in
]
\section{Benchmark Details}
\label{sec:app-benchmark}
\setcounter{table}{0}
\renewcommand{\thetable}{\Alph{section}.\arabic{table}}
\renewcommand{\theHtable}{App.\Alph{section}.\arabic{table}}
\setcounter{figure}{0}
\renewcommand{\thefigure}{\Alph{section}.\arabic{figure}}
\renewcommand{\theHfigure}{App.\Alph{section}.\arabic{figure}}

\subsection{Instantiation, Execution, and Measurement Mechanics}
\label{sec:app-pipeline}

A workload row names its layer as a depth fraction. Instantiation on a model maps it to a layer
index and drops rows whose block component the model lacks (a missing submodule or an unavailable
fitted asset) as \emph{not applicable}, recording the reason. A backend is \texttt{<system>/<config>}:
a container that pins the engine version, the interpretability system version, and the runtime flags.
Every backend exposes the same runner entry, and the host runner carries no engine or system switches.
While the artifact records finer execution states (such as degraded numerical precision against an
\texttt{fp32} reference, or when the automated effect check's single control row on
single-layer ablation produces $\text{TV}=0.018\text{--}0.18 < 0.20$ at $B=1$, which we verify manually from the saved
outputs to agree with the reference within $\text{TV}=0.012\text{--}0.028$ and $87.5\text{--}100\%$ top-1 agreement),
the main body folds cell outcomes into \emph{supported}, \emph{unsupported}, \emph{error}, \emph{hang}, and
\emph{silently wrong} (when the reference passes its effect check, but a candidate system diverges and manual inspection
confirms the intervention was dropped or corrupted).

Single-request interactive and batched cells report the median latency of seven timed trials after
three warmup runs, device-synchronized with prefix caching disabled. Alongside latency and throughput,
every timed cell records driver-process GPU memory above the unperturbed baseline via
\texttt{torch.cuda.max\_memory\_allocated()} (which captures full model and activation memory for in-process \hfshort,
and returned tensors or driver-side readout weights for out-of-process \vllm engines), complemented by worker-process
load-time buffer overhead measured via KV-cache token capacity at fixed \texttt{gpu\_memory\_utilization=0.85} on 1 GPU (\tlvllm uses $0.70$ at $\tp=4$ to reserve driver-GPU headroom, and $0.55\text{--}0.70$ on position-indexed patching).

\subsection{Workload Detail}
\label{sec:app-workloads}

To validate our operational taxonomy (\Cref{sec:workloads}), we survey 156 white-box language-model
interpretability works published between 2017 and 2026 across peer-reviewed machine learning and NLP
venues and frontier lab technical reports (\Cref{tab:app-survey-coverage}; the complete per-work
catalog appears in \Cref{sec:app-survey-catalog}). Every included work is
independently audited against its primary text and mapped to the four primitive operation classes,
our 14 benchmark workload families, their underlying primitive mechanisms, and four execution regimes.
Of the 156 works, 8 update model weights through fine-tuning or persistent parameter editing (such
as ROME, MEMIT, MEND, and SelfIE), which we exclude because our scope is in-flight inference on a
frozen model (likewise setting aside the offline training loop of external probes, lenses, or sparse
autoencoders after activations are exported). Across the remaining 148 frozen-model works, all 148
($100\%$) decompose into single primitives ($51/148$, $34.5\%$) or multi-pass compositions
($97/148$, $65.5\%$) of \emph{readout}, \emph{edit}, \emph{gradient}, and \emph{record}.

\begin{table}[t]
\caption{Literature coverage across our 156-work white-box interpretability survey (2017--2026). Shares are over the 148 frozen-model works; counts overlap across categories because $65.5\%$ of them compose multiple operations across passes.}
\label{tab:app-survey-coverage}
\centering
\footnotesize
\setlength{\tabcolsep}{4.5pt}
\begin{tabular}{@{}lrr@{}}
\toprule
Category & Works & Share \\
\midrule
Readout & 50 & $33.8\%$ \\
Edit & 103 & $69.6\%$ \\
Gradient & 37 & $25.0\%$ \\
Record & 93 & $62.8\%$ \\
\midrule
Covered by the 4 frozen-model operations & 148 & $100.0\%$ \\
\quad Single-operation workflow & 51 & $34.5\%$ \\
\quad Multi-operation composition & 97 & $65.5\%$ \\
\midrule
R1: Interactive ($B=1$) & 10 & $6.8\%$ \\
R2: Offline batch sweep & 148 & $100.0\%$ \\
R3: Multi-step generation & 31 & $20.9\%$ \\
R4: Concurrent online traffic & 12 & $8.1\%$ \\
\midrule
Frozen-model works & 148 & $100.0\%$ \\
Excluded: weight updates / parameter training & 8 & \\
Total audited works (2017--2026) & 156 & \\
\bottomrule
\end{tabular}
\end{table}

\begin{table*}[t]
\caption{Benchmark workload datasets, unit counts, target rows, and load patterns. Serving-scale throughput and latency suites evaluate realistic variable-length \ultrachat (256 prompts, $10\text{--}1{,}293$ tokens; $T_{\text{out}}=64$ on decode) and \wikitextraw (256 passages, $87\text{--}490$ tokens) feeds, plus four $K$-layer scaling workloads (\texttt{logit\_lens\_layers}, \texttt{gen\_steering\_layers}, \texttt{gen\_readout\_layers}, \texttt{activation\_harvest\_layers}) over $K \in \{1, 4, 16, L\}$.}
\label{tab:workload-detail}
\centering
\footnotesize
\setlength{\tabcolsep}{3.8pt}
\resizebox{\textwidth}{!}{%
\begin{tabular}{@{}lllp{4.8cm}l@{}}
\toprule
Workload & Dataset & Units & Rows & Load patterns \\
\midrule
Logit lens & \counterfact / \ultrachat & 100 / 256 prompts & every layer (or $K \in \{1..L\}$), last token & offline, concurrent, open \\
Jacobian lens & Multi-hop & 93 prompts & identity, seeded orthogonal, fitted & offline ($B=1$) \\
\midrule
Representation steering & \counterfact / \ultrachat & 100 / 256 prompts & quarter and half depth; $\alpha \in \{6, 0.5, 0.1\}$ & offline, concurrent, open \\
Decode steering & \counterfact / \ultrachat & 32 / 256 prompts, 8 / 64 steps & half depth (or $K \in \{1..L-1\}$); mean \& token norm & offline, concurrent, open \\
Component ablation & \mibioi & 100 prompts; batch of 16 & zero attention block or MLP at layer 1 and half depth & offline \\
Activation patching & \mibioi & 40 pairs & all positions; last token & offline ($B=1$) \\
Decode patching & \mibioi & 12 pairs, 5 steps & three-quarter depth & offline ($B=1$) \\
\midrule
Attribution patching & \mibioi & 20 pairs & every layer & offline ($B=1$) \\
Alignment search (\das) & \mibioi & 24 pairs & apply (seeded rotation); train (24 steps) & single stream \\
Jacobian export & \wikitext & 4 prompts & per-layer Jacobians & offline ($B=1$) \\
\midrule
Attention pattern & Held prompt & 1 prompt & every layer & single stream \\
Activation export & \wikitext / \wikitextraw & 16 / 256 passages & 1 or 4 mid layers (or $K \in \{1..L\}$), all valid tokens & offline, batched \\
Decode capture & \counterfact / \ultrachat & 32 / 256 prompts, 8 / 64 steps & half-depth (or $K \in \{1..L\}$) residual per step & offline, concurrent, open \\
Conditional gen.\ monitor & \ultrachat & 256 prompts, 64 steps & probe at $0.35$ depth; steer flagged ($p \in \{0, 0.5, 1\}$) at $0.65$ & offline, concurrent, open \\
\bottomrule
\end{tabular}%
}
\end{table*}

\Cref{tab:workload-detail} lists the default corpus slice sizes, target rows, and load patterns for each
workload (regime and scaling suites override prompt counts to $16\text{--}256$
to match specific batch and concurrency sweeps).
Prompts are drawn from pinned slices of six standard datasets to match both capability correctness and serving-scale
input distributions: (1)~\ultrachat~\citep{ding2023enhancing} (256 variable-length multi-turn prompts, $10\text{--}1{,}293$ tokens) provides realistic serving-scale inputs for offline, concurrent, open-loop, $K$-layer scaling, and conditional monitoring runs with $T_{\text{out}}=64$ decode steps; (2)~\wikitextraw~\citep{merity2017pointer} (256 uncropped passages, $87\text{--}490$ tokens) provides variable-length bulk prefill inputs for multi-layer activation export; (3)~\counterfact~\citep{meng2022locating} provides short factual-recall prompts for capability verification and single-request phase profiling; (4)~the multi-hop evaluation set of the
Jacobian lens~\citep{gurnee2026verbalizable} provides 93 multi-hop reasoning prompts paired with pre-fitted lens weights~\citep{neuronpedia2026jlens};
(5)~\mibioi~\citep{wang2023interpretability,mueller2025mib} (the indirect-object-identification task from the Mechanistic Interpretability
Benchmark) provides paired clean and counterfactual prompts with ground-truth target tokens for causal
patching, component ablation, attribution patching, and \das; and (6)~\wikitext~\citep{merity2017pointer} provides
continuous text passages for Jacobian derivative export and fixed-batch controls.

\subsection{Load Patterns}
\label{sec:app-load}

Offline sweeps issue prompts in chunks of batch size $B$ using length-stratified sampling
(\texttt{Offline(max\_calls=16)}, capping low-$B$ calls while preserving the full token-length distribution) and report
units per second, input/output/total tokens per second, and wall-clock latency over timed passes after bounded warmups
($\le 2$ chunks). Concurrent serving runs $C$ closed-loop clients, each issuing its next request when the previous one
returns, with a concurrency-scaled length-stratified request budget (\texttt{Concurrent(min\_units=16, per\_client=4)},
giving $16$ requests at $C \in \{1, 4\}$, $64$ at $C=16$, and $256$ at $C=64$); throughput against p99 at increasing
$C$ locates the saturation point. A closed loop throttles new arrivals whenever the server stalls, so external arrival
backlog is omitted from its latencies (coordinated omission). Open-loop arrival draws inter-arrival times from an exponential
distribution with mean $1/R$, dispatches each request at its due time regardless of outstanding
requests, and times latency as $t_{\text{completion}} - t_{\text{due}}$, with steady-state windowing (trimming initial
ramp-up and final drain), bounded warmups ($\min(8, N)$ requests), and saturation early-stop when backlog exceeds a
hard queue threshold. Across all decode workloads, the harness records first-class per-request \textbf{TTFT} (time to
first token), \textbf{TPOT} (time per output token), output tok/s, and SLO goodput. Multi-GPU and concurrent runs pin
worker containers to GPU-local NUMA \texttt{cpuset} cores, record cold-start engine load time (\texttt{load\_s}), and
cache matched stock-\vllm floor measurements across workloads sharing identical engine and prompt settings.

\subsection{Adapter Cells and Workload Case Studies}
\label{sec:app-cells}
\label{sec:app-case-studies}

Each system realizes a workload row in an adapter cell registered for a methodology, model family,
and system. Options that are framework-specific rather than semantic, such as an in-place write
against a replacement write, or the submodule path a site is read from, are declared on the cell
registration as realizations, never in the workload; a workload specification that supplies one is
rejected. Each system registers its documented form as the default realization and may register a
fastest public form; a form that reaches into private engine internals is registered as headroom
and excluded from the score.

\begin{figure*}[p]
\centering
\includegraphics[width=\textwidth]{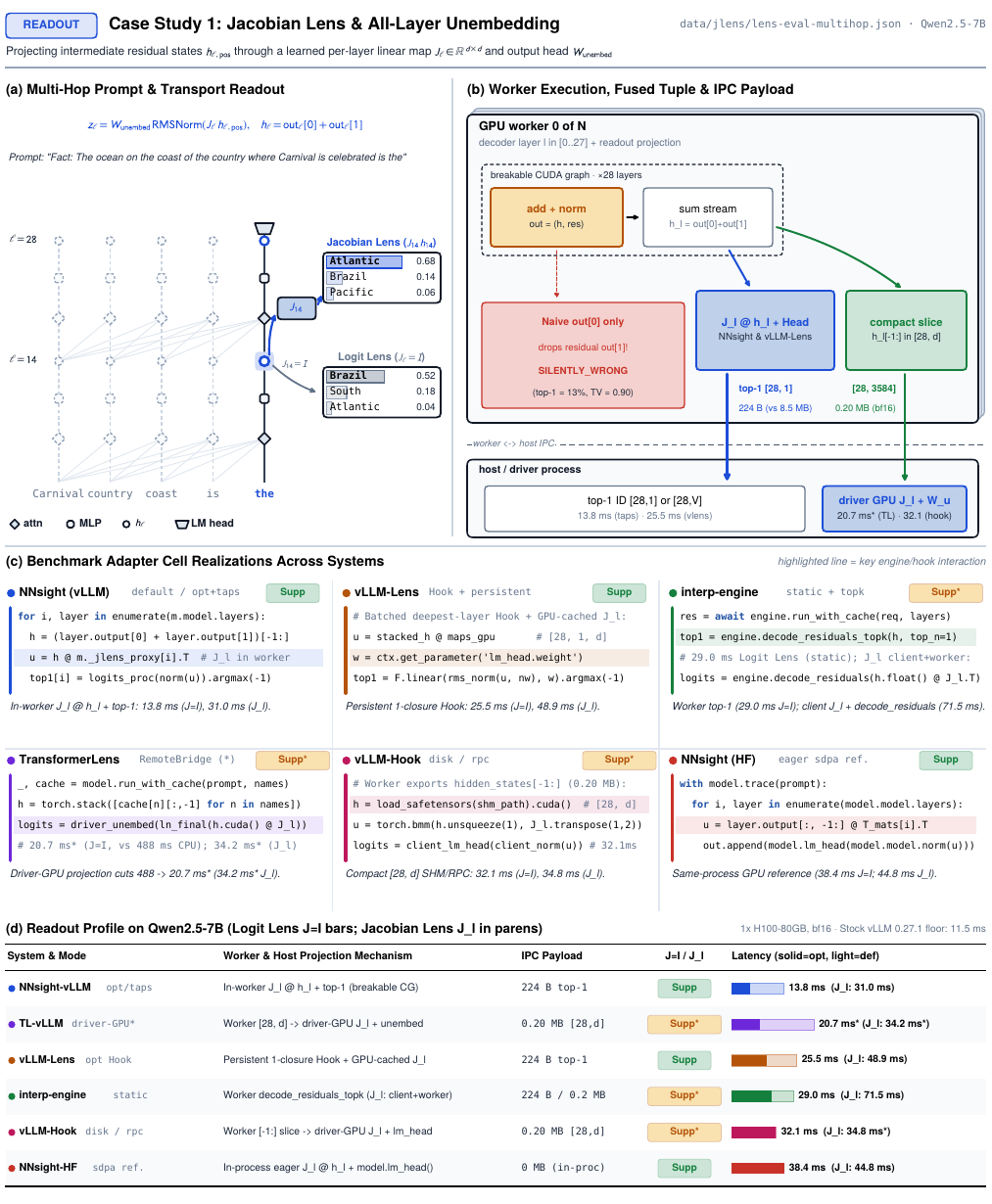}
\vspace{-8pt}
\caption{Workload Case Study 1 (\emph{Readout}): \textbf{Jacobian Lens and All-Layer Unembedding} on \qwenseven, showing (a)~multi-hop transport readout $J_\ell h_{\ell,\text{pos}}$ vs.\ identity logit lens, (b)~in-worker fused tuple reconstruction, $J_\ell$ projection, and $[28, V]$ vs.\ $[28, d]$ IPC transfer, (c)~benchmark adapter realizations, and (d)~cross-system latency profile.}
\label{fig:app-case-jlens}
\end{figure*}

\begin{figure*}[p]
\centering
\includegraphics[width=\textwidth]{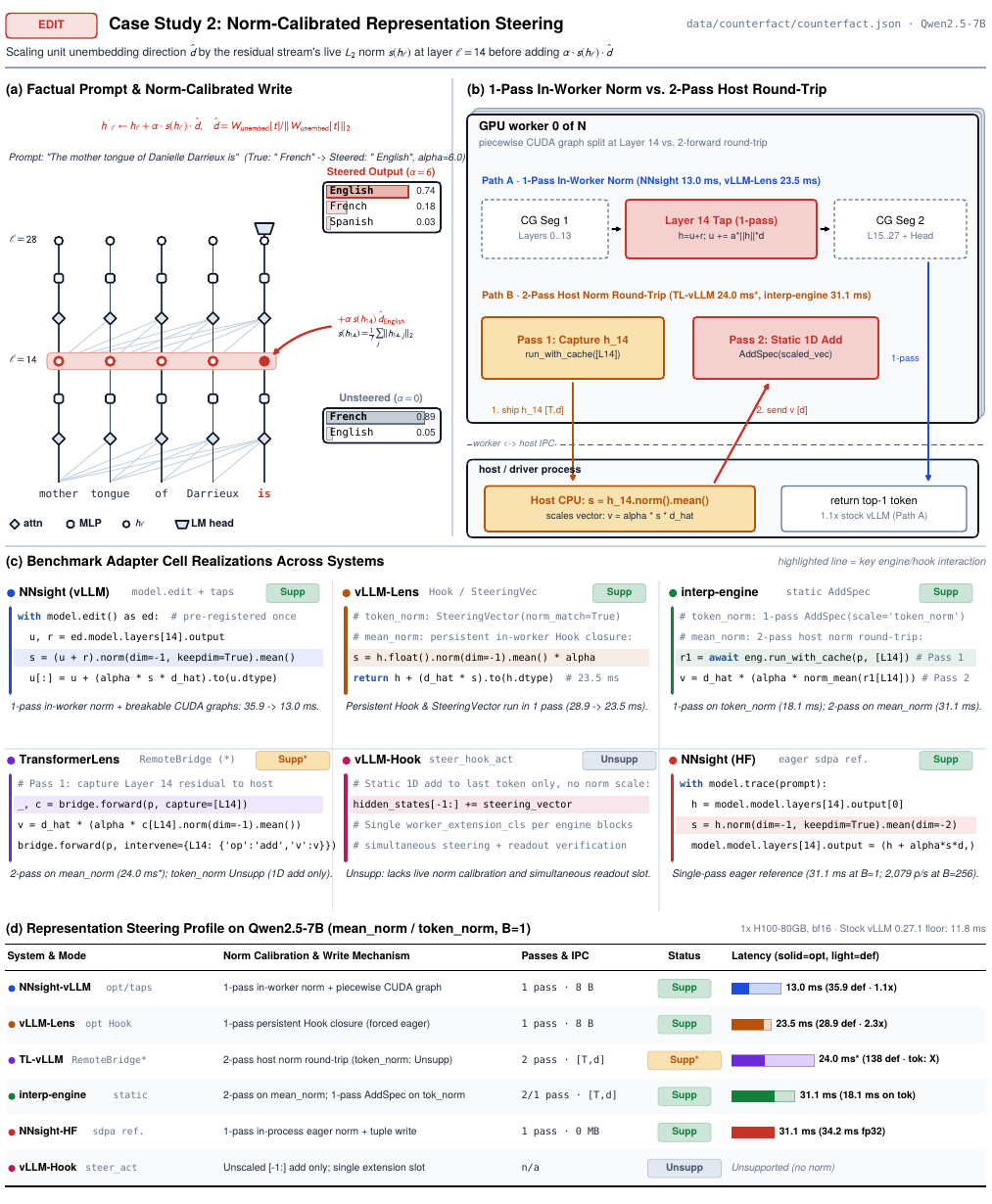}
\vspace{-8pt}
\caption{Workload Case Study 2 (\emph{Edit}): \textbf{Norm-Calibrated Representation Steering} on \qwenseven, showing (a)~live $L_2$ norm scaling at layer $\ell=14$ on \counterfact, (b)~1-pass in-worker norm calibration with piecewise CUDA graphs vs.\ 2-pass host capture-then-steer round-trips, (c)~adapter realizations, and (d)~cross-system latency profile.}
\label{fig:app-case-steering}
\end{figure*}

\begin{figure*}[p]
\centering
\includegraphics[width=\textwidth]{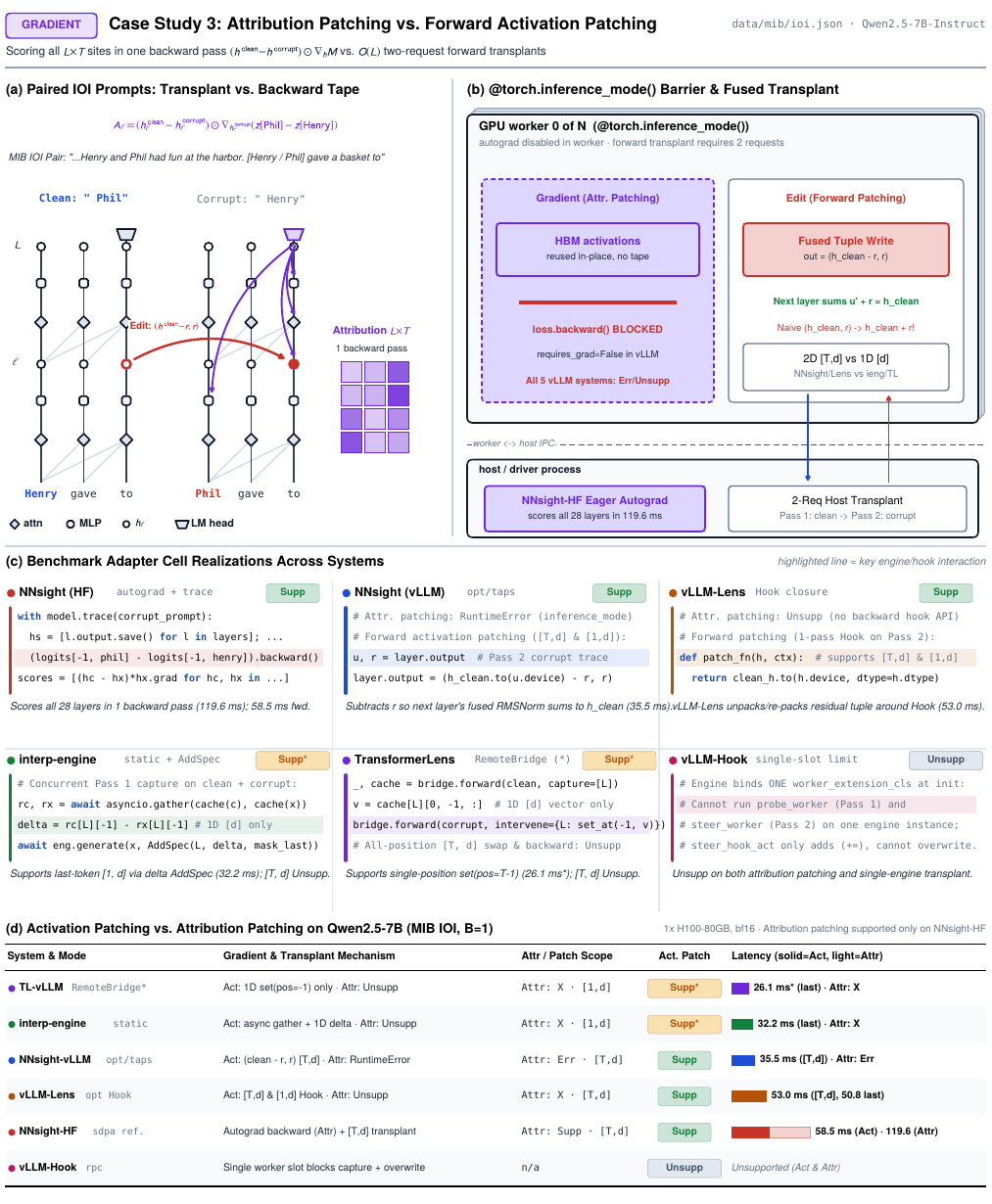}
\vspace{-8pt}
\caption{Workload Case Study 3 (\emph{Gradient} vs.\ \emph{Edit}): \textbf{Attribution Patching vs.\ Forward Activation Patching} on \qwenseven (\mibioi), showing (a)~single-backward attribution across $L \times T$ vs.\ two-request forward state transplant, (b)~the \texttt{@torch.inference\_mode()} autograd barrier and fused-residual subtraction $(h^{\text{clean}} - r,\, r)$, (c)~adapter realizations, and (d)~cross-system latency profile.}
\label{fig:app-case-patching}
\end{figure*}

\begin{figure*}[p]
\centering
\includegraphics[width=\textwidth]{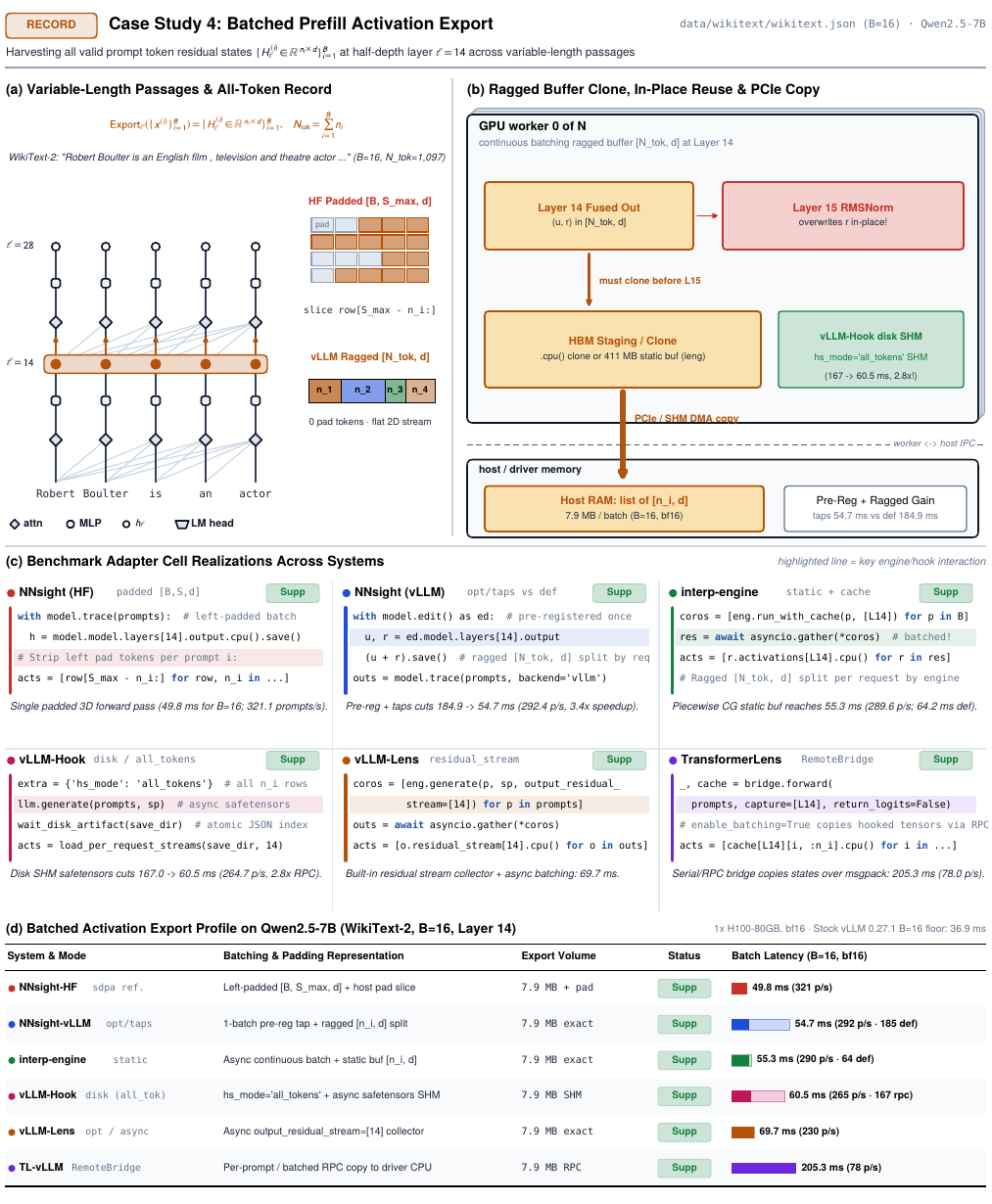}
\vspace{-8pt}
\caption{Workload Case Study 4 (\emph{Record}): \textbf{Batched Prefill Activation Export} on \qwenseven (\wikitext, $B=16$), showing (a)~left-padded 3D $[B, S_{\max}, d]$ vs.\ ragged 2D $[N_{\text{tok}}, d]$ batch representations, (b)~in-place RMSNorm buffer overwrite and PCIe/SHM export, (c)~adapter realizations, and (d)~cross-system batch latency profile.}
\label{fig:app-case-harvest}
\end{figure*}

\begin{figure*}[p]
\centering
\includegraphics[width=\textwidth]{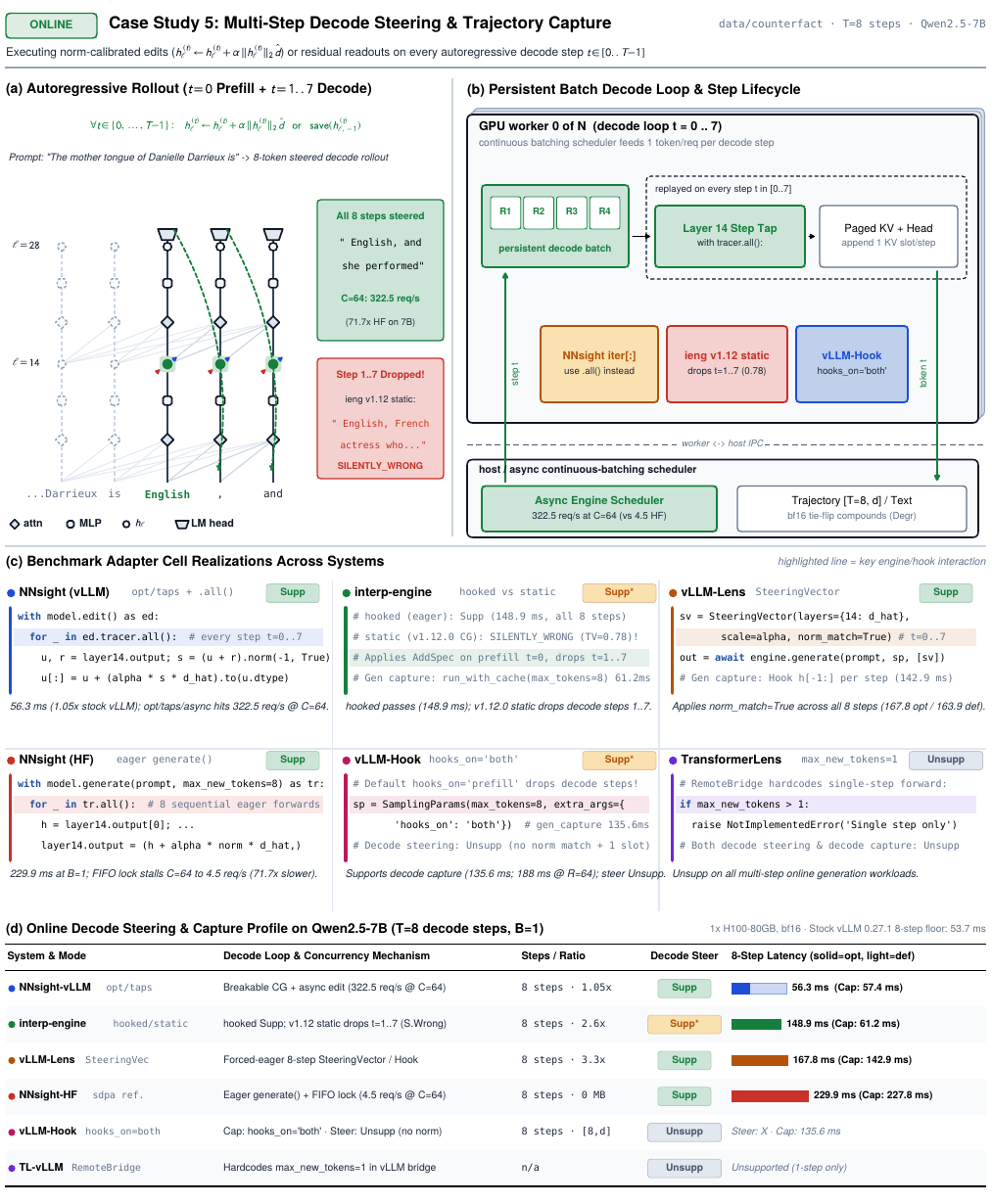}
\vspace{-8pt}
\caption{Workload Case Study 5 (\emph{Online}): \textbf{Multi-Step Decode Steering and Trajectory Capture} on \qwenseven ($T=8$ decode steps), showing (a)~autoregressive per-step intervention and readout, (b)~persistent-batch decode loop with breakable CUDA graphs and step-drop pitfalls, (c)~adapter realizations, and (d)~cross-system decode latency profile.}
\label{fig:app-case-online}
\end{figure*}

\Cref{fig:app-case-jlens,fig:app-case-steering,fig:app-case-patching,fig:app-case-harvest,fig:app-case-online}
trace five representative workloads---one per operation class (\emph{Readout}, \emph{Edit}, \emph{Gradient},
\emph{Record}, and \emph{Online})---from their prompt and transformer dataflow (\Cref{sec:workloads}) through
their execution inside a \vllm worker and their adapter cell realizations across all six evaluated systems:

\begin{itemize}
\item \textbf{Jacobian lens and all-layer unembedding (\Cref{fig:app-case-jlens}, Readout):}
  On multi-hop reasoning prompts~\citep{gurnee2026verbalizable}, the cell reads the post-layer residual stream at
  the final prompt token across all $L=28$ decoder layers and applies an external per-layer linear map
  $J_\ell \in \mathbb{R}^{d \times d}$ (either a pre-fitted transport~\citep{neuronpedia2026jlens}, a seeded
  orthogonal matrix, or the identity $J_\ell = I$ for the logit lens) followed by the final RMSNorm and
  unembedding matrix $W_{\text{unembed}} \in \mathbb{R}^{V \times d}$. On \vllm, each decoder layer returns a
  fused 2-tuple \texttt{(hidden, residual)} whose sum is the residual stream; reading \texttt{output[0]} alone
  drops the accumulated stream and completes without error while producing corrupted distributions
  ($\text{top-1}=13\%$, $\text{TV}=0.897$, caught as \emph{silently wrong}). Programmable serving systems execute
  $J_\ell h_\ell$ and top-1 projection directly inside the worker via registered buffers (\nnsight \texttt{opt/taps}:
  $13.8$\,ms on $J_\ell = I$ and $31.0$\,ms on $J_\ell \neq I$, down from $38.2$\,ms and $96.8$\,ms in default mode)
  or a persistent deepest-layer \texttt{Hook} closure caching $J_\ell$ on the worker GPU (\vllmlens \texttt{opt}:
  $25.5$\,ms on $J_\ell = I$ and $48.9$\,ms on $J_\ell \neq I$, down from $47.6$\,ms and $168.5$\,ms). The three
  fixed-catalog serving systems lack an in-worker $d \times d$ transport operation, instead exporting compact
  $[28, d]$ states ($0.20$\,MB in \texttt{bf16} vs.\ $8.5$\,MB for $[28, V]$ logits) for driver-GPU $J_\ell$
  projection ($71.5$\,ms in \interpengine, $34.2$\,ms$^*$ in \tlvllm vs.\ $414.3$\,ms on CPU, and $34.8$\,ms in
  \vllmhook, vs.\ $44.8$\,ms on eager \nnsight-\hfshort). For $J_\ell = I$ (logit lens), worker-side top-1 readout
  (\texttt{decode\_residuals\_topk} in \interpengine \texttt{static}: $29.1$\,ms) and driver-GPU $[28, d]$ unembedding
  (\tlvllm$^*$: $20.7$\,ms vs.\ $488.1$\,ms on CPU; \vllmhook: $32.1$\,ms) all outperform eager \nnsight-\hfshort
  ($38.4$\,ms).
\item \textbf{Norm-calibrated representation steering (\Cref{fig:app-case-steering}, Edit):}
  On \counterfact factual recall prompts, the cell normalizes the target token's unembedding row $\hat{d}$, scales
  it by $\alpha = 6.0$ times the residual stream's live $L_2$ norm at half-depth layer $\ell = 14$ (averaged across prompt
  positions as \texttt{mean\_norm} or per position as \texttt{token\_norm}), and adds the scaled vector into the
  stream. Programmable systems (\nnsight, \vllmlens) compute the norm of the summed stream \texttt{out[0] + out[1]}
  and apply the write in a single forward pass ($13.0$\,ms in \nnsight \texttt{opt/taps} with breakable CUDA graphs,
  $1.1\times$ stock \vllm, and $23.5$\,ms in \vllmlens \texttt{opt} with persistent hooks), whereas declarative APIs
  whose static 1D \texttt{AddSpec} or \texttt{add} operation lacks whole-sequence \texttt{mean\_norm} reduction
  (\interpengine on \texttt{mean\_norm}, \tlvllm) execute a two-pass host round-trip: Pass~1 captures $h_{14}$ to compute
  its norm on the host, and Pass~2 applies the scaled vector ($31.1$\,ms in \interpengine \texttt{static}, vs.\
  $18.1$\,ms on 1-pass \texttt{token\_norm}; $24.0$\,ms$^*$ in \tlvllm vs.\ $137.8$\,ms default, vs.\ $31.1$\,ms on
  \nnsight-\hfshort). \vllmhook v0.2.0 adds an unscaled vector only to \texttt{hidden\_states[-1:]} and allows a
  single worker-extension slot per engine (\emph{unsupported}).
\item \textbf{Attribution patching vs.\ forward activation patching (\Cref{fig:app-case-patching}, Gradient vs.\ Edit):}
  Given a length-matched minimal pair $(x_{\text{clean}}, x_{\text{corrupt}})$ from \mibioi, attribution patching
  scores all $L \times T$ sites in one backward pass via $(h_\ell^{\text{clean}} - h_\ell^{\text{corrupt}}) \odot
  \nabla_{h_\ell^{\text{corrupt}}} M(z^{\text{corrupt}})$ ($119.6$\,ms on \nnsight-\hfshort), but fails across all
  five \vllm systems because worker execution under \texttt{@torch.inference\_mode()} disables autograd and reuses
  forward activation buffers without a backward tape. Forward activation patching replaces this with a two-request
  causal transplant: Pass~1 captures $h_\ell^{\text{clean}}$, and Pass~2 overwrites layer $\ell$ on the corrupt
  prompt. On fused-residual layers returning $(u, r)$, setting the stream to $h^{\text{clean}}$ requires writing
  $(h^{\text{clean}} - r,\, r)$ so the next layer's fused norm sums to $h^{\text{clean}}$. Programmable hooks
  (\nnsight, \vllmlens) support full $[T, d]$ replacement ($35.5$\,ms in \nnsight \texttt{opt/taps} and $53.0$\,ms in
  \vllmlens \texttt{opt}, vs.\ $58.5$\,ms on \nnsight-\hfshort), whereas 1D catalog APIs (\interpengine, \tlvllm)
  support only single-position patching ($32.2$\,ms and $26.1$\,ms$^*$).
\item \textbf{Batched prefill activation export (\Cref{fig:app-case-harvest}, Record):}
  Across $B = 16$ variable-length \wikitext passages ($N_{\text{tok}} = 1{,}097$ valid tokens), the cell harvests
  all valid prompt token states $\{H_{14}^{(i)} \in \mathbb{R}^{n_i \times d}\}_{i=1}^B$ at half-depth layer
  $\ell = 14$ ($7.9$\,MB in \texttt{bf16}). While \nnsight-\hfshort left-pads the batch into a dense 3D tensor
  $[B, S_{\max}, d]$ and slices \texttt{row[S\_max - n\_i:]} per passage ($49.8$\,ms, $321.1$\,prompts/s), \vllm
  concatenates valid tokens into an unpadded ragged 2D stream $[N_{\text{tok}}, d]$. Because layer~15's fused RMSNorm
  overwrites the residual buffer in-place, worker hooks must clone or stage activations before returning. Pre-registered
  breakable CUDA graphs in \nnsight \texttt{opt/taps} ($54.7$\,ms, $292.4$\,p/s vs.\ $184.9$\,ms for 16 per-invoke
  traces), static buffers with \texttt{asyncio.gather} in \interpengine ($55.3$\,ms, $289.6$\,p/s; $64.2$\,ms
  \texttt{hooked}), full-sequence shared-memory safetensors in \vllmhook (\texttt{hs\_mode="all\_tokens"}, $60.5$\,ms,
  $264.7$\,p/s vs.\ $167.0$\,ms over RPC), and async \vllmlens ($69.7$\,ms, $229.6$\,p/s) approach eager \hfshort
  throughput without padding waste, whereas \tlvllm's RPC bridge takes $205.3$\,ms ($78.0$\,p/s).
\item \textbf{Multi-step decode steering and trajectory capture (\Cref{fig:app-case-online}, Online):}
  Across $T = 8$ autoregressive decode steps on \counterfact, the cell applies a norm-calibrated edit at layer~14 or
  records the generated token's residual state at every step $t \in \{0,\dots,7\}$. Pre-registering the step loop
  with \texttt{ed.tracer.all()} and breakable CUDA graphs in \nnsight reaches $56.3$\,ms ($1.05\times$ stock \vllm;
  $57.4$\,ms on decode capture), and pre-registered CUDA-graphed async \nnsight scales to $322.5$\,req/s on decode
  steering and $309.8$\,req/s on decode capture at $C = 64$ ($73.0\times$ and $70.6\times$ \nnsight-\hfshort on 7B,
  widening to $154\times$ on 72B at $\tp=4$; default per-request eager async reaches $66.8$ and $85.8$\,req/s), whereas an unbounded
  \texttt{tracer.iter[:]} loop is cancelled when \vllm finishes the eighth token. In \interpengine v1.12.0,
  \texttt{hooked} mode steers all eight steps ($148.9$\,ms), but \texttt{static} mode applies the edit on prefill
  step~0 and drops decode steps $1\text{--}7$ (\emph{silently wrong}, $\text{TV}=0.78$; \texttt{static} decode capture
  reaches $61.2$\,ms). \vllmhook requires \texttt{hooks\_on="both"} per request to capture decode steps ($135.6$\,ms;
  $188.1$\,ms P50 at $R=64$), and \tlvllm restricts execution to \texttt{max\_new\_tokens=1} (\emph{unsupported}).
\end{itemize}

\subsection{Roster Versions}
\label{sec:app-roster}

\Cref{tab:roster-detail} lists the architectural class, pinned package version, backing \vllm release, worker execution
mode, and evaluated realizations for each system in our roster. Because each interpretability system targets a specific
\vllm release, every system is packaged in an isolated container alongside a version- and mode-matched stock \vllm
baseline (both compiled and forced-eager) so that engine-version differences do not confound cross-system overhead
comparisons.

\begin{table*}[t]
\caption{Interpretability systems across architectural classes, pinned versions, engine modes, and realizations. Each system pins its own \vllm release; stock \vllm runs at every pinned release, eager and compiled.}
\label{tab:roster-detail}
\centering
\footnotesize
\setlength{\tabcolsep}{4.0pt}
\begin{tabular}{@{}llp{2.0cm}p{2.1cm}p{2.1cm}p{4.6cm}@{}}
\toprule
Class & System & Version & \vllm & Mode & Realizations \\
\midrule
\multirow{2}{*}{Programmable}
  & \nnsight & 0.8.2$^*$ & 0.27.1 & eager, breakable CG & sync, async; installed edits (\texttt{model.edit}), breakable CUDA-graph \texttt{opt/taps} \& \texttt{opt/taps/async} \\
  & \vllmlens & 1.3.0$^*$ & 0.30.0 & eager (forced) & declarative \texttt{SteeringVector}; composed \texttt{Hook}, \texttt{output\_qk} \\
\midrule
\multirow{5}{*}{Fixed / Decl.}
  & \transformerlens & 4.0.0 & 0.20.2 & compiled / eager & declarative \texttt{RemoteBridge} (eager batched); driver-GPU readout as headroom \\
  & \interpengine & 1.14.3$^*$ & 0.28.0 & eager, piecewise CG & \texttt{hooked} (eager); \texttt{static} (piecewise CUDA graphs; \texttt{max\_num\_batched\_tokens=16384}) \\
  & \vllmhook (\mia) & 1.0.1$^*$ & 0.32.0 & eager / CG & \texttt{rpc}, \texttt{disk}, and \texttt{qk} worker extensions \\
  & \easysteer & v0.29.0 & 0.29.0 (fork) & compiled & per-request steering in engine fork (surveyed) \\
  & \dmilib & v1.1.0 & 0.27.1 (fork) & compiled & asynchronous memory export in engine fork (surveyed) \\
\midrule
\multirow{2}{*}{Controls}
  & \nnsight (HF) & 0.8.2$^*$ & \hfshort & eager, gradients & eager-stack reference (\texttt{sdpa}, \texttt{logits\_to\_keep=1}, \texttt{device\_map}, \texttt{torchrun} \tp) \\
  & Stock \vllm & matched & 0.27.1--0.32.0 & eager, compiled & version-matched baseline denominator \\
\bottomrule
\end{tabular}
\par\vspace{2pt}\raggedright
\scriptsize{$^*$Primary serving-scale, $K$-layer scaling, and capability-support evaluations run the latest public releases (\nnsight \texttt{0.8.2} on \vllm \texttt{0.27.1}; \vllmlens \texttt{1.3.0} on \vllm \texttt{0.30.0}; \interpengine \texttt{1.14.3} on \vllm \texttt{0.28.0}; \vllmhook/\mia \texttt{1.0.1} on \vllm \texttt{0.32.0}; \tlvllm \texttt{4.0.0} on \vllm \texttt{0.20.2}). Single-request phase-breakdown (\Cref{fig:eval-breakdown}) and \texttt{fp32} precision controls (\Cref{tab:app-memory-fp32}) retain the earlier pinned releases (\nnsight \texttt{0.8.0rc1}/\texttt{0.8.1}, \vllmlens \texttt{1.2.1}, \interpengine \texttt{1.12.0}, \vllmhook \texttt{0.2.0}).}
\end{table*}

\subsection{Full Primitive and Workload Support Matrices}
\label{sec:app-eval-support}

\Cref{tab:app-eval-primitives} presents the capability support matrix across the 11 underlying primitive mechanisms of
\Cref{tab:workloads}, and \Cref{tab:app-eval-support} expands the workload support summary of
\Cref*{tab:eval-support} (\Cref*{sec:eval-support}) across all 14 benchmark workloads, listing the required primitive
footprint and the resulting status on each evaluated system. Specifically, fixed-interface and declarative APIs fail when a workload exceeds their
built-in catalog: \vllmlens's declarative \texttt{SteeringVector} (which supports \texttt{norm\_match=True}, per-position
vectors, and decode steps) and \vllmhook attach edits only to decoder-layer residual outputs (requiring \vllmlens's
\texttt{Hook} API for intra-layer \texttt{self\_attn}/\texttt{mlp} ablation or whole-sequence mean-norm computation);
\interpengine's \texttt{AblateSpec} performs 1D directional projection ($x - \langle x,\hat{v}\rangle\hat{v}$) rather
than submodule zeroing; \interpengine and \transformerlens restrict edits to 1D $[d]$ vectors (blocking all-position
$[T,d]$ swaps and \transformerlens token-norm scaling); \vllmhook v0.2.0 slices only the final token
(\texttt{hidden\_states[-1:]}) without norm matching and allows only one active worker extension slot per engine
(blocking simultaneous write + readout or single-engine patching); and \transformerlens's vLLM
bridge hardcodes \texttt{max\_new\_tokens=1} (blocking decode workloads). Across non-Llama architectures,
\qwenthreefive nests its \vllm decoder under \texttt{language\_model.model.layers} with alternating Gated DeltaNet
\texttt{linear\_attn} and \texttt{self\_attn} blocks, while \nemotronthirty replaces separate attention and
MLP modules with a unified \texttt{block.mixer} op (Mamba-2, attention, or 128-expert MoE) and \texttt{model.norm\_f}.
With per-family module profiles, \nnsight, \vllmlens, \interpengine, and \vllmhook run layer-boundary workloads on both
models, whereas \transformerlens's static \texttt{DecoderOnlyOverlay} crashes on missing flat \texttt{hidden\_size} and
fixed \texttt{\{self\_attn, mlp, model.norm\}} paths, and \vllmlens's positional pre-hook fails on \qwenthreefive's
keyword-only forward during MLP ablation.

\begin{table*}[t]
\caption{Full capability support matrix across the 11 underlying primitive mechanisms (\Cref{tab:workloads}) on \qweneight at latest public releases (\Cref{tab:roster-detail}).
\textbf{Supp}: supported and numerically verified; \textbf{Degr}: precision divergence against \texttt{fp32} reference;
\textbf{Unsupp}: unsupported by system API or engine; \textbf{Err}: uncaught runtime exception;
\textbf{S.Wrong}: exits cleanly but drops intervention or corrupts output.}
\label{tab:app-eval-primitives}
\centering
\footnotesize
\setlength{\tabcolsep}{3.5pt}
\resizebox{\textwidth}{!}{%
\begin{tabular}{@{}lllcccccc@{}}
\toprule
Operation & Primitive Capability & Governed Workloads & \nnsight (\vllm) & \vllmlens & \interpengine & TL-\vllm & \vllmhook & \nnsight (\hfshort) \\
\midrule
\multirow{2}{*}{Readout}
  & Output-head projection & Logit lens & Supp & Supp & Supp & Supp$^\dagger$ & Supp$^\dagger$ & Supp \\
  & External linear map $J_\ell$ & Jacobian lens, \das apply & Supp & Supp$^\ddagger$ & Supp$^\dagger$ & Supp$^\dagger$ & Supp$^\dagger$ & Supp \\
\midrule
\multirow{4}{*}{Edit}
  & Static 1D vector add $[d]$ & Steering (mean), Patch (last) & Supp & Supp & Supp & Supp & Part$^\P$ & Supp \\
  & Dynamic norm-scaled edit & Steering (token norm) & Supp & Supp & Supp & Unsupp & Unsupp$^\P$ & Supp \\
  & Submodule zero (\texttt{attn}/\texttt{mlp}) & Component ablation & Supp & Part$^\ddagger$ & Unsupp & Supp & Unsupp & Supp \\
  & Pos-varying swap $[T, d]$ & Patching (all pos) & Supp & Supp & Unsupp & Unsupp & Unsupp & Supp \\
\midrule
Gradient
  & Autograd backward pass & Attr.\ patch, \das train, Jac.\ exp & Err$^*$ & Unsupp$^*$ & Unsupp$^*$ & Unsupp$^*$ & Unsupp$^*$ & Supp \\
\midrule
\multirow{2}{*}{Record}
  & Block residual export & Act.\ export, readouts & Supp & Supp & Supp & Supp & Supp$^\S$ & Supp \\
  & Attention matrix export & Attention pattern & Supp$^{*\diamond}$ & Supp$^{*\diamond}$ & Supp$^{*\diamond}$ & Unsupp$^*$ & Supp$^{*\diamond}$ & Supp \\
\midrule
\multirow{2}{*}{Online}
  & Multi-step decode loop & Decode steer/patch/capture & Supp & Supp & Supp$^\parallel$ & Unsupp & Supp$^\S$ & Supp \\
  & Conditional per-req.\ branch & Conditional gen.\ monitor & Supp & Unsupp & Unsupp & Unsupp & Unsupp & Supp \\
\bottomrule
\end{tabular}%
}
\par\vspace{2pt}\raggedright
\scriptsize{$^*$Engine-level barrier (FlashAttention SRAM tiling blocks direct $T\times T$ weight readout; \texttt{inference\_mode} disables autograd). $^\diamond$Exposes pre-kernel Q/K capture for off-kernel $QK^\top$ reconstruction (\nnsight \texttt{self\_attn.attn.inputs}, \vllmlens v1.3.0 \texttt{output\_qk}, \interpengine \texttt{capture\_attention}, and \vllmhook/\mia v1.0.1 \texttt{qk}). $^\dagger$Off-engine projection (\das apply remains unsupported). $^\ddagger$Via composed \texttt{Hook} API on Jacobian lens, \das apply, and component ablation (unsupported in declarative \texttt{SteeringVector}). $^\S$All-token export sets \texttt{hs\_mode="all\_tokens"} and decode capture sets \texttt{hooks\_on="both"} per request (default \texttt{"prefill"} captures prompt tokens only; decode steering remains unsupported). $^\P$\vllmhook/\mia adds a static 1D vector only without norm matching, and blocks simultaneous write + readout or single-engine patching. $^\parallel$\texttt{static} mode drops decode steps $1\text{--}7$ on steering in v1.12.0 (\textbf{S.Wrong}, $\text{TV}=0.78$), fixed upstream in v1.13.1/1.14.3 (\textbf{Supp} on token-norm decode steering).}
\end{table*}

\begin{table*}[t]
\caption{Full 14-workload support matrix and required primitive footprints (\Cref{tab:app-eval-primitives}) across systems on \qweneight at latest public releases.}
\label{tab:app-eval-support}
\centering
\footnotesize
\setlength{\tabcolsep}{4pt}
\resizebox{\textwidth}{!}{%
\begin{tabular}{@{}lllcccccc@{}}
\toprule
Operation & Workload & Required Primitives & \nnsight (\vllm) & \vllmlens & \interpengine & TL-\vllm & \vllmhook & \nnsight (\hfshort) \\
\midrule
\multirow{2}{*}{Readout}
  & Logit lens & Residual export + Head projection & Supp & Supp & Supp & Supp$^\dagger$ & Supp$^\dagger$ & Supp \\
  & Jacobian lens & Residual export + External map $J_\ell$ & Supp & Supp$^\ddagger$ & Supp$^\dagger$ & Supp$^\dagger$ & Supp$^\dagger$ & Supp \\
\midrule
\multirow{5}{*}{Edit}
  & Rep.\ steering (mean / tok) & Residual + 1D add (+ Norm scale) & Supp / Supp & Supp / Supp & Supp / Supp & Supp / Unsupp & Unsupp$^\P$ / Unsupp$^\P$ & Supp / Supp \\
  & Decode steering & Residual + 1D add + Decode loop & Supp & Supp & Supp$^\parallel$ & Unsupp & Unsupp$^\P$ & Supp \\
  & Component ablation & Submodule zero (\texttt{attn}/\texttt{mlp}) & Supp & Part$^\ddagger$ & Unsupp & Supp & Unsupp & Supp \\
  & Act.\ patching (last / all) & Residual + 1D add / $[T,d]$ swap & Supp / Supp & Supp / Supp & Supp / Unsupp & Supp / Unsupp & Unsupp$^\P$ / Unsupp & Supp / Supp \\
  & Decode patching & Residual + 1D add + Decode loop & Supp & Supp & Unsupp & Unsupp & Unsupp & Supp \\
\midrule
\multirow{3}{*}{Gradient}
  & Attribution patching & Residual export + Autograd backward & Err$^*$ & Unsupp$^*$ & Unsupp$^*$ & Unsupp$^*$ & Unsupp$^*$ & Supp \\
  & Alignment search (\das) & External map + $[T,d]$ swap (+ Autograd) & Supp / Err$^*$ & Supp$^\ddagger$ / Unsupp$^*$ & Unsupp / Unsupp$^*$ & Unsupp / Unsupp$^*$ & Unsupp / Unsupp$^*$ & Supp \\
  & Jacobian export & Residual export + Autograd backward & Err$^*$ & Unsupp$^*$ & Unsupp$^*$ & Unsupp$^*$ & Unsupp$^*$ & Supp \\
\midrule
\multirow{4}{*}{Record / Online}
  & Attention pattern & Attention matrix export & Supp$^{*\diamond}$ & Supp$^{*\diamond}$ & Supp$^{*\diamond}$ & Unsupp$^*$ & Supp$^{*\diamond}$ & Supp \\
  & Activation export & Block residual export & Supp & Supp & Supp & Supp & Supp$^\S$ & Supp \\
  & Decode capture & Residual export + Decode loop & Degr & Degr & Degr & Unsupp & Degr & Supp \\
  & Conditional gen.\ monitor & Probe + Conditional branch + Decode & Supp & Unsupp & Unsupp & Unsupp & Unsupp & Supp \\
\bottomrule
\end{tabular}%
}
\par\vspace{2pt}\raggedright
\scriptsize{$^*$Engine-level barrier (FlashAttention SRAM tiling or disabled autograd). $^\diamond$Pre-kernel Q/K capture available for off-kernel $QK^\top$ reconstruction (including \vllmlens v1.3.0 \texttt{output\_qk}). $^\dagger$Off-engine projection; in-worker $J_\ell$ projection supported in \nnsight and \vllmlens. $^\ddagger$Via composed \texttt{Hook} API. $^\S$All-token export uses \texttt{hs\_mode="all\_tokens"}. $^\P$\vllmhook/\mia adds an unscaled vector without norm matching on steering and blocks simultaneous write + readout on patching. $^\parallel$\texttt{static} mode passes token-norm decode steering in v1.14.3 (\textbf{Supp}; mean-norm decode steering is \textbf{Unsupp}). Multi-step decode capture exhibits benign \texttt{bf16} greedy trajectory divergence (\textbf{Degr}) across serving engines. On 80\,GB GPUs, \hfshort Jacobian export requires chunking \texttt{dim\_batch}$=8 < 96$. For \das, \emph{apply / train} statuses are shown.}
\end{table*}

\subsection{Serving-Scale Summary, Precision Controls, and Engine Footprints}
\label{sec:app-memory-fp32}

\begin{table*}[t]
\caption{Serving-scale evaluation summary on NVIDIA H100-80GB GPUs at latest public releases (\ultrachat 256 prompts, $T_{\text{out}}=64$; \wikitextraw 256 passages). Speedups compare the leading serving realization against \nnsight (\hfshort) at the largest non-OOM batch ($B=64$ on \ultrachat, $B=16$ on logit lens 8B). All 8B online rows use \qweneight.}
\label{tab:app-v2-serving}
\centering
\footnotesize
\setlength{\tabcolsep}{3.5pt}
\resizebox{\textwidth}{!}{%
\begin{tabular}{@{}llllccc@{}}
\toprule
Suite & Model \& Scale & Workload & Regime & Top Serving Realizations & \nnsight (\hfshort) & Stock \vllm \\
\midrule
\multirow{4}{*}{1G Offline}
  & \qweneight (1G) & Steering (half depth) & $B=64 / 256$ & \nnsight \texttt{opt/taps}: $230.7 / 243.3$\,u/s; \vllmlens: $188.3 / 200.2$\,u/s & $23.1$\,u/s / OOM & $245.5 / 256.2$\,u/s \\
  & \qweneight (1G) & Logit lens (36L) & $B=64 / 256$ & \nnsight \texttt{opt/taps}: $196.6 / 203.5$\,u/s; \vllmlens: $159.6 / 170.3$\,u/s & $23.0$\,u/s / OOM & $245.5 / 256.2$\,u/s \\
  & \qweneight (1G) & Decode steer (64 steps) & $B=64 / 256$ & \interpengine \texttt{static}: $4{,}347 / 5{,}100$\,tok/s; \nnsight \texttt{taps}: $3{,}046 / 4{,}070$\,tok/s & $485.9$\,tok/s / OOM & $5{,}407 / 9{,}296$\,tok/s \\
  & \qweneight (1G) & Act.\ harvest (4L, \wikitextraw) & $B=64 / 256$ & \interpengine \texttt{static}: $77.2 / 83.5$\,u/s; \vllmlens: $48.2 / 52.2$\,u/s & $51.2 / 45.9$\,u/s & $220.3 / 230.8$\,u/s \\
\midrule
\multirow{4}{*}{1G Online}
  & \qweneight (1G) & Logit lens (36L) & $C=64$ & \nnsight \texttt{taps/async}: $197.4$\,u/s ($309$\,ms); \vllmlens: $117.6$\,u/s & $17.9$\,u/s ($1{,}831$\,ms) & $260.4$\,u/s ($238$\,ms) \\
  & \qweneight (1G) & Decode steer (64 steps) & $C=64$ & \interpengine: $4{,}561$\,tok/s ($9.9$\,ms TPOT); \nnsight \texttt{taps}: $3{,}028$\,tok/s ($16.8$\,ms) & --- & $5{,}526$\,tok/s ($9.2$\,ms) \\
  & \qweneight (1G) & Decode steer (64 steps) & $R=64$ (open) & \interpengine: $2{,}236$\,tok/s ($64$\,ms TTFT, $14.4$\,ms TPOT); \nnsight \texttt{taps}: $2{,}068$\,tok/s & --- & $2{,}544$\,tok/s ($23$\,ms, $7.8$\,ms) \\
  & \qweneight (1G) & Cond.\ gen.\ monitor ($p=0.5$) & $C=64$ / $R=64$ & \nnsight \texttt{async}: $850.5$\,tok/s ($47.8$\,ms TPOT) / $816.9$\,tok/s ($49.4$\,ms) & --- & $5{,}526 / 2{,}544$\,tok/s \\
\midrule
\multirow{4}{*}{Multi-GPU}
  & \qwenfourteen ($\tp=2$) & Steering / Decode (8 steps) & $B=64$ & \nnsight \texttt{taps}: $218.0$\,u/s ($14.6\times$ HF) / $1{,}223$\,tok/s ($12.5\times$ HF) & $14.9$\,u/s / $98.1$\,tok/s & --- \\
  & \qwenthirtytwo ($\tp=2$) & Steering / Decode (8 steps) & $B=64$ & \nnsight \texttt{taps}: $108.2$\,u/s ($16.7\times$ HF) / $657.7$\,tok/s ($15.1\times$ HF) & $6.5$\,u/s / $43.5$\,tok/s & --- \\
  & \qwenseventytwo ($\tp=4$) & Steering (half depth) & $B=64 / 256$ & \nnsight \texttt{taps}: $81.9$\,u/s ($26.4\times$ HF) / $85.7$\,u/s & $3.1$\,u/s / OOM & --- \\
  & \qwenseventytwo ($\tp=4$) & Decode steer (64 steps) & $B=64 / 256$ & \nnsight \texttt{taps}: $1{,}599$\,tok/s ($17.2\times$ HF) / $2{,}330$\,tok/s & $92.7$\,tok/s / OOM & --- \\
\midrule
\multirow{3}{*}{$K$-Layer}
  & \qweneight (1G) & Logit lens ($K=1 \rightarrow 36$) & $B=256$ & \nnsight \texttt{taps}: $205.8 \rightarrow 201.6$\,u/s; \vllmlens: $174.9 \rightarrow 168.2$\,u/s & OOM & $256.2$\,u/s \\
  & \qweneight (1G) & Decode steer ($K=1 \rightarrow 35$) & $B=256$ & \interpengine: $4{,}954 \rightarrow 1{,}501$\,tok/s ($3.3\times\downarrow$); \nnsight \texttt{taps}: $4{,}064 \rightarrow 311$\,tok/s ($13.1\times\downarrow$) & OOM & $9{,}296$\,tok/s \\
  & \qweneight (1G) & Harvest ($K=1 \rightarrow 36$, $23 \rightarrow 826$\,MB) & $B=16$ & \interpengine: $112 \rightarrow 1{,}376$\,ms ($15.7\times$); \nnsight \texttt{taps}: $155 \rightarrow 3{,}970$\,ms ($50.3\times$) & $172 \rightarrow 657$\,ms ($4.3\times$) & $76.1$\,ms \\
\bottomrule
\end{tabular}%
}
\end{table*}

\begin{table*}[t]
\caption{Matched \texttt{bf16} vs.\ \texttt{fp32} precision controls and cross-system latencies across models,
workloads, and parallel scales on NVIDIA H100-80GB GPUs. Multi-system rows list unprofiled median latencies (ms) in the
order shown in the System column (\texttt{*}: driver-GPU readout headroom on \tlvllm).}
\label{tab:app-memory-fp32}
\centering
\footnotesize
\setlength{\tabcolsep}{4.5pt}
\resizebox{\textwidth}{!}{%
\begin{tabular}{@{}llllcc@{}}
\toprule
Model \& Hardware & Workload \& Regime & System / Realization & Precision & Latency (ms) & Validation Status \\
\midrule
\multirow{10}{*}{\qwenseven (1$\times$H100)}
  & Steering ($B=1$) & \nnsight (HF) & \texttt{bf16} / \texttt{fp32} & 31.11 / 34.20 & Ref.\ baseline \\
  & Steering ($B=1$) & \nnsight (\vllm \texttt{opt/taps}) & \texttt{bf16} / \texttt{fp32} & 12.97 / 34.54 & Supp ($1.1\times$ stock) \\
  & Steering ($B=1$) & \nnsight (HF/\vllm), \vllmlens, \interpengine, TL$^*$ & \texttt{bf16} & 31.11 / 12.97 / 23.48 / 31.08 / 23.97 & Supp (all 5)$^\P$ \\
  & Ablation ($B=1$) & \nnsight (HF/\vllm), \vllmlens, TL$^*$ & \texttt{bf16} & 31.08 / 12.46 / 24.67 / 12.16 & Supp (all 4)$^\P$ \\
  & Logit lens ($B=1$) & \nnsight (HF) & \texttt{bf16} / \texttt{fp32} & 38.35 / 46.10 & Ref.\ baseline \\
  & Logit lens ($B=1$) & \nnsight (\vllm \texttt{opt/taps}) & \texttt{bf16} / \texttt{fp32} & 13.78 / 53.74 & Supp ($1.2\times$ stock) \\
  & Logit lens ($B=1$) & \nnsight (HF/\vllm), \vllmlens, \interpengine, TL$^*$, Hook & \texttt{bf16} & 38.35 / 13.78 / 25.48 / 29.05 / 20.70 / 32.11 & Supp (all 6) \\
  & Logit lens ($B=256$ offline) & \nnsight (HF / \vllm \texttt{opt/taps}) & \texttt{bf16} & 140.69 / 495.46 & Supp (1,820 / 517 p/s) \\
  & Act.\ patching ($B=1$) & \nnsight (HF / \vllm); \vllmlens, \interpengine, TL$^*$ & \texttt{bf16} (\texttt{fp32}) & 58.51 (72.69) / 35.47 (72.61); 52.97 / 32.16 / 26.09 & Supp (all 5)$^\P$ \\
  & Decode steering (8 steps) & \nnsight (HF/\vllm), \vllmlens, \interpengine & \texttt{bf16} & 229.92 / 56.28 / 167.84 / 148.87 & Supp (all 4)$^\P$ \\
\midrule
\multirow{3}{*}{\qweneight (1$\times$H100)}
  & Steering ($B=1$) & \nnsight (HF/\vllm), \vllmlens, \interpengine, TL$^*$ & \texttt{bf16} & 45.57 / 13.13 / 30.08 / 37.83 / 26.52 & Supp (all 5)$^\P$ \\
  & Logit lens ($B=1$) & \nnsight (HF/\vllm), \vllmlens, \interpengine, TL$^*$, Hook & \texttt{bf16} & 54.32 / 15.46 / 32.26 / 35.81 / 25.76 / 37.33 & Supp (all 6) \\
  & Decode steering (8 steps) & \nnsight (HF/\vllm), \vllmlens, \interpengine & \texttt{bf16} & 345.43 / 61.96 / 216.40 / 210.76 & Supp (all 4)$^\P$ \\
\midrule
\multirow{4}{*}{\qwenthreefive (1$\times$H100)}
  & Jacobian lens (fitted 31L) & \nnsight (HF/\vllm), \vllmlens, \interpengine, Hook & \texttt{bf16} & 218.75 / 126.65 / 106.61 / 153.80 / 80.49 & Supp (5/6; TL Err$^\dagger$) \\
  & Logit lens ($B=1$, 32L) & \nnsight (HF/\vllm), \vllmlens, \interpengine, Hook & \texttt{bf16} & 205.56 / 79.86 / 60.96 / 87.97 / 65.61 & Supp (5/6; TL Err$^\dagger$) \\
  & Steering ($B=1$, half) & \nnsight (HF/\vllm), \vllmlens, \interpengine & \texttt{bf16} & 196.54 / 74.24 / 61.96 / 154.15 & Supp (4/6; Hook Unsupp, TL Err$^\dagger$) \\
  & Ablation ($B=1$, mlp) & \nnsight (HF/\vllm) & \texttt{bf16} & 198.03 / 77.04 & Supp (2/6)$^{\P\S}$ (Lens Unsupp, TL Err$^\dagger$) \\
\midrule
\multirow{3}{*}{\nemotronthirty (2$\times$H100, $\tp=2$)}
  & Steering ($B=1$, $\alpha=6$) & \nnsight (HF/\vllm), \vllmlens, \interpengine & \texttt{bf16} & 85.48 / 69.56 / 72.05 / 138.78 & Supp (4/6; Hook Unsupp, TL Err$^\dagger$) \\
  & Logit lens ($B=1$, 52L) & \nnsight (HF/\vllm), \vllmlens, \interpengine, Hook & \texttt{bf16} & 101.48 / 76.11 / 77.83 / 99.20 / 72.02 & Degr vs.\ HF$^\dagger$ (TL Err) \\
  & Ablation ($B=1$, mixer) & \nnsight (HF/\vllm), \vllmlens & \texttt{bf16} & 81.93 / 69.09 / 73.80 & Degr vs.\ HF$^{\P\S}$ (TL Err$^\dagger$) \\
\midrule
\multirow{5}{*}{\qwenfourteen (2$\times$H100, $\tp=2$)}
  & Logit lens ($B=1$) & \nnsight (HF/\vllm), \vllmlens, \interpengine, TL$^*$, Hook & \texttt{bf16} & 76.78 / 19.50 / 43.67 / 58.42 / 74.02 / 53.51 & Supp ($3.9\times$ HF; all 6) \\
  & Steering ($B=1$) & \nnsight (HF/\vllm), \vllmlens, \interpengine, TL$^*$ & \texttt{bf16} & 62.02 / 15.94 / 38.10 / 40.73 / 43.22 & Supp ($3.9\times$ HF; all 5)$^\P$ \\
  & Ablation ($B=1$) & \nnsight (HF/\vllm), \vllmlens, TL$^*$ & \texttt{bf16} & 63.43 / 15.29 / 40.55 / 16.94 & Supp ($4.1\times$ HF; all 4)$^\P$ \\
  & Act.\ patching ($B=1$) & \nnsight (HF/\vllm); \vllmlens, \interpengine, TL$^*$ & \texttt{bf16} & 122.29 / 44.59; 82.18 / 44.58 / 44.71 & Supp ($2.7\times$ HF; all 5)$^\P$ \\
  & Decode steering (8 steps) & \nnsight (HF/\vllm), \vllmlens, \interpengine & \texttt{bf16} & 471.55 / 65.82 / 305.07 / 286.05 & Supp ($7.2\times$ HF; all 4)$^\P$ \\
\midrule
\multirow{5}{*}{\qwenthirtytwo (2$\times$H100, $\tp=2$)}
  & Logit lens ($B=1$) & \nnsight (HF/\vllm), \vllmlens, \interpengine, TL$^*$, Hook & \texttt{bf16} & 123.07 / 27.07 / 59.17 / 60.20 / 175.67 / 81.21 & Supp ($4.5\times$ HF; all 6) \\
  & Steering ($B=1$) & \nnsight (HF/\vllm), \vllmlens, \interpengine, TL$^*$ & \texttt{bf16} & 104.31 / 22.24 / 53.56 / 50.74 / 75.15 & Supp ($4.7\times$ HF; all 5)$^\P$ \\
  & Ablation ($B=1$) & \nnsight (HF/\vllm), \vllmlens, TL$^*$ & \texttt{bf16} & 103.98 / 21.98 / 55.87 / 29.00 & Supp ($4.7\times$ HF; all 4)$^{\P\S}$ \\
  & Act.\ patching ($B=1$) & \nnsight (HF/\vllm); \vllmlens, \interpengine, TL$^*$ & \texttt{bf16} & 200.61 / 65.67; 110.54 / 51.53 / 60.88 & Supp ($3.1\times$ HF; all 5)$^\P$ \\
  & Decode steering (8 steps) & \nnsight (HF/\vllm), \vllmlens, \interpengine & \texttt{bf16} & 776.05 / 139.33 / 408.08 / 420.20 & Supp ($5.6\times$ HF; all 4)$^\P$ \\
\midrule
\multirow{5}{*}{\llamaseventy (4$\times$H100, $\tp=4$)}
  & Logit lens ($B=1$) & \nnsight (HF/\vllm), \vllmlens, \interpengine, TL$^*$, Hook & \texttt{bf16} & 143.98 / 27.66 / 65.46 / 142.10 / 322.22 / 83.50 & Supp ($5.2\times$ HF; all 6) \\
  & Steering ($B=1$) & \nnsight (HF/\vllm), \vllmlens, \interpengine, TL$^*$ & \texttt{bf16} & 108.77 / 25.46 / 63.47 / 58.30 / 70.05 & Supp ($4.3\times$ HF; all 5)$^\P$ \\
  & Ablation ($B=1$) & \nnsight (HF/\vllm), \vllmlens, TL$^*$ & \texttt{bf16} & 109.73 / 25.09 / 66.92 / 31.04 & Supp ($4.4\times$ HF; all 4)$^{\P\S}$ \\
  & Act.\ patching ($B=1$) & \nnsight (HF/\vllm); \vllmlens, \interpengine, TL$^*$ & \texttt{bf16} & 214.65 / 70.17; 132.76 / 62.00 / 78.51 & Supp ($3.1\times$ HF; all 5)$^\P$ \\
  & Decode steering (8 steps) & \nnsight (HF/\vllm), \vllmlens, \interpengine & \texttt{bf16} & 831.21 / 139.30 / 490.24 / 458.72 & Supp ($6.0\times$ HF; all 4)$^\P$ \\
\bottomrule
\end{tabular}%
}
\par\vspace{2pt}\raggedright
\scriptsize{$^\P$Remaining systems in our 6-system roster are \textbf{Unsupp} on that workload (\Cref{tab:app-eval-support}): \vllmhook lacks norm-matched steering, submodule ablation, patching, and decode steering; \interpengine lacks submodule zeroing, patches last-token $[1,d]$ only, and drops decode steps $1\text{--}7$ in \texttt{static} mode on v1.12.0 (\texttt{hooked} mode shown for decode steering); \tlvllm patches last-token $[1,d]$ only and lacks multi-step decode. $^\S$Single-layer knockout on 32-layer (\qwenthreefive), 52-layer (\nemotronthirty), 64-layer, and 80-layer models moves final softmax TV $< 0.20$ (\texttt{INVALID\_REFERENCE} under automated effect threshold; manually verified at $96\text{--}100\%$ top-1 and $\text{TV}\le 0.021$ on \qwenthreefive/32B/72B, and $88\text{--}92\%$ top-1 vs.\ HF / $95\%$ vLLM-to-vLLM on \nemotronthirty). $^\dagger$On \qwenthreefive and \nemotronthirty, \tlvllm crashes in \texttt{DecoderOnlyOverlay} (\texttt{hidden\_size} / missing \texttt{attn}/\texttt{mlp}/\texttt{model.norm}); on \nemotronthirty logit lens (and quarter-depth \texttt{token\_norm} / low-$\alpha$ steering), all four working \vllm wrappers agree ($98\text{--}100\%$ top-1 on logit lens within engine version) while drifting from naive-PyTorch \hfshort ($76\text{--}93\%$ top-1, $\text{TV}\!\approx\!0.06\text{--}0.15$) due to CUDA Mamba-2+MoE kernels.}
\end{table*}

\textbf{Phase-profiled latency breakdown definitions.}
In \Cref{fig:eval-breakdown} (\Cref{sec:eval-breakdown}), each bar decomposes profiled single-request latency into four
segments using a CUDA kernel trace paired with host-side phase boundaries: (1)~\emph{base compiled engine}
($T_{\text{base}}$), the model-execution time of the version-matched compiled stock-\vllm floor (scaled by the number of
engine forwards per call when a system issues two requests per call, as \interpengine and \tlvllm do on mean-norm 1-site
steering to read the stream norm before steering); (2)~\emph{forced-eager graph-break tax} ($\Delta T_{\text{eager}}$),
the signed difference between engine execution time outside interpretability hooks and $T_{\text{base}}$ (where a
negative value shortens the base segment rather than stacking, and where multi-step eager decode includes profiler trace
overhead across kernel launches); (3)~\emph{hook dispatch and edit execution}, covering per-step hook invocation, trace
deserialization, and in-worker tensor edits; and (4)~\emph{readout projection and host IPC}, covering unembedding or
probe projection, tensor serialization, and worker-to-driver transfer. Across unprofiled runs against version-matched
compiled stock \vllm on \qwenseven, default vs.\ optimized realizations run at $3.2\times \rightarrow 1.1\times$
(\nnsight), $2.9\times \rightarrow 2.3\times$ (\vllmlens), $3.9\times \rightarrow 2.6\times$ (2-pass \interpengine; $1.5\times$ on 1-pass
token-norm steering), and $13.2\times \rightarrow 2.3\times$ (2-pass \tlvllm; $1.11\times$ on 1-pass ablation) on 1-site
steering; $3.3\times \rightarrow 1.2\times$ (\nnsight), $4.6\times \rightarrow 2.5\times$ (\vllmlens),
$3.7\times \rightarrow 2.4\times$ (\interpengine), $46.6\times \rightarrow 2.0\times$ (\tlvllm), and
$3.1\times \rightarrow 3.1\times$ (\vllmhook) on 28-layer logit lens; and $3.1\times \rightarrow 1.05\times$ (\nnsight),
$3.2\times \rightarrow 3.3\times$ (\vllmlens), and $2.7\times$ (\interpengine \texttt{hooked}) on 8-step decode steering.

\textbf{Precision controls and static engine footprints.}
\Cref{tab:app-memory-fp32} summarizes the matched \texttt{float32} vs.\ \texttt{bfloat16} precision controls on
\qwenseven and reference latencies across model scales. Systems that project readouts outside the worker materialize a
separate \texttt{fp32} copy of \texttt{lm\_head} ($2.18$\,GB, $2{,}079$\,MiB on \qwenseven; $4.64$\,GiB on \llamaseventy): \vllmhook allocates this
copy on the driver GPU, and \tlvllm's \texttt{RemoteBridge} caches it in driver CPU RAM (or on the driver GPU in our
\texttt{*} headroom cell, where \tlvllm's post-KV-sizing 80-layer capture buffers of ${\sim}9.9$\,GiB/rank require lowering \texttt{gpu\_memory\_utilization} to $0.70$ at $\tp=4$). In the worker process at load time (\texttt{gpu\_memory\_utilization=0.85} on 80\,GB HBM3,
$57{,}344$\,B/token on \qwenseven), \vllm sizes its KV cache after a dummy profiling pass of \texttt{max\_num\_batched\_tokens}
tokens ($2048$ in \interpengine and \tlvllm vs.\ $16384$ in stock \vllm, \vllmlens, and \vllmhook; \nnsight disables
chunked prefill so \vllm raises the profiling pass to \texttt{max\_model\_len}). At matched
token budgets, \interpengine (\texttt{static}) reserves $411$\,MB for its 28-layer static capture buffers ($973{,}984$
vs.\ $981{,}152$ KV tokens in default \texttt{hooked} mode), whereas \vllmhook and \vllmlens allocate $0$\,MB at load
time ($946{,}928$ KV tokens, identical to stock \vllm \texttt{0.19.1} eager; \nnsight allocates $899{,}504$ KV tokens in
\texttt{bf16} and $279{,}840$ in \texttt{fp32}).
Across matched \texttt{fp32} controls on \qwenseven, single-forward \texttt{bf16} readouts and edits agree closely with
\texttt{fp32} references, whereas multi-step generation patching and capture can compound a single near-tie
\texttt{bf16} token flip into a diverged trajectory (\textbf{Degr}). The \texttt{fp32} control runs on \vllm's V1 model
runner (\texttt{0.19.1}/\texttt{0.20.2} with \nnsight \texttt{0.8.0rc1}) also expose a downstream in-place mutation bug:
when \texttt{min\_tokens > 0}, \vllm's sampler calls \texttt{logits.to(torch.float32)} (which copies the tensor in
\texttt{bf16} mode, shielding saved hook references, but is a no-op in \texttt{fp32}) before
\texttt{MinTokensLogitsProcessor} overwrites EOS token IDs with $-\infty$ in-place, corrupting uncloned
\texttt{model.logits.save()} tensors (fixed in V2/\nnsight \texttt{0.8.1}).
\subsection{Distributed Parallelism Support Across Systems}
\label{sec:app-parallelism}

\begin{table*}[t]
\caption{Distributed inference parallelisms across interpretability operation classes and evaluated serving systems.}
\label{tab:eval-parallel}
\centering
\footnotesize
\setlength{\tabcolsep}{4.0pt}
\resizebox{\textwidth}{!}{%
\begin{tabular}{@{}>{\raggedright\arraybackslash}p{1.6cm}>{\raggedright\arraybackslash}p{2.3cm}>{\raggedright\arraybackslash}p{3.0cm}>{\raggedright\arraybackslash}p{3.8cm}>{\raggedright\arraybackslash}p{5.5cm}@{}}
\toprule
Parallelism & Partitioned Axis & Boundary / Local Ops & Sharded / Cross-Axis Ops & Per-System Support \& Mechanism \\
\midrule
\textbf{\tp} (Tensor) & Width ($d_{\text{head}}, d_{\text{ff}}, V$) & Block residual capture \& steering (\textbf{invariant} via block-end all-reduce) & \texttt{ParallelLMHead} projection; intra-block \texttt{attn}/\texttt{mlp} heads & \textbf{Supp (all 5)} on residuals. Sharded ops: in-worker auto-gather (\nnsight; \interpengine \texttt{compute\_logits} \& \texttt{\_tp.py} on \texttt{HEADS}/\texttt{NEURONS}); hook \texttt{all\_gather} (\vllmlens); host RPC gather (\tlvllm \texttt{batch=False}); rank~0 only in \vllmhook v0.2.0 (\texttt{tp\_rank\_<r>/} shards in \mia v1.0.1). \\
\addlinespace[3pt]
\textbf{\pp} (Pipeline) & Depth ($\ell \in [1..L]$) & Per-layer residual capture, fixed steering, 2-pass client patching & All-layer logit lens (\texttt{lm\_head} on last stage); 1-pass cross-stage act.\ patch & \textbf{Supp (\vllmlens, \tlvllm \texttt{batch=False})} via \texttt{PPMissingLayer} skip + stage RPC merge (\vllmlens \texttt{prefetch\_params} broadcasts \texttt{lm\_head}). \textbf{Unsupp (\nnsight, \interpengine, \vllmhook)} for cross-stage collection. \\
\addlinespace[3pt]
\textbf{EP} (Expert) & Experts ($e \in [1..E]$) & Block residual \& router gate (\texttt{mlp.gate}) capture/edit & Individual expert MLP readout or ablation inside \texttt{FusedMoE} & \textbf{Supp at block/router boundary} (\nnsight, \vllmlens, \interpengine). \textbf{Unsupp inside \texttt{FusedMoE}} across all systems (experts fused into Triton kernel; EP reduction order shifts near-tie routing). \\
\addlinespace[3pt]
\textbf{CP} (Context) & Sequence ($p \in [1..T]$) & Global sequence-invariant or token-wise norms/adds & Position-indexed slicing \texttt{h[:, pos]} \& full $T \times T$ attention & \textbf{Unsupp across all 5 systems} for position-indexed ops (ranks hold decode KV shards or DualChunkSwap prefill chunks without global-to-local position remapping). \\
\addlinespace[3pt]
\textbf{DP / PD} & Request ($r$) / Phase ($s$) & Stateless single-pass readouts, steering, and exports & Stateful 2-pass worker caches (DP); multi-step decode hooks (PD) & \textbf{Stateless DP Supp} across all systems; \textbf{PD Unsupp} across all 5 systems (decode hooks/buffers are not migrated with KV caches from prefill to decode workers). \\
\bottomrule
\end{tabular}%
}
\end{table*}

\Cref{tab:eval-parallel} details how each evaluated serving system handles the five distributed parallelism strategies
(\tp, \pp, EP, CP, DP/PD) across boundary vs.\ sharded/cross-coordinate operations, based on
source-level inspection and \tp multi-GPU verification:

\begin{itemize}
\item \emph{\textbf{\nnsight}:} In versions \texttt{0.8.0rc1} and \texttt{0.8.1} under \tp, \texttt{VLLMBatcher} automatically
  intercepts sharded module inputs and outputs (such as column/row-parallel \texttt{o\_proj.\allowbreak input}, \texttt{mlp}, and
  \texttt{Parallel\allowbreak LMHead}), all-gathers full tensors before user trace code runs, and re-splits any modified tensors
  back to rank shards. Under \pp, \texttt{VLLM\allowbreak Fragments} skips \texttt{PPMissing\allowbreak Layer} stubs on non-owning stages so
  single-stage traces execute, but cross-stage variable references fail during deserialization
  (\texttt{Unknown\allowbreak Persistent\allowbreak IdError}) and result collection reads only rank~0 (\texttt{collect\_\allowbreak nnsight}). Under EP
  (\texttt{FusedMoE}), block residuals and router gate outputs (\texttt{mlp.gate}) remain hookable, whereas individual
  routed experts are fused inside Triton kernels.
\item \emph{\textbf{\vllmlens}:} Across versions \texttt{1.2.1} and \texttt{1.3.0} under \tp, residual hooks execute on all TP ranks for
  steering while gating \texttt{output\_\allowbreak residual\_\allowbreak stream} capture to TP rank~0 (\texttt{rank \% tp\_size == 0}); sharded
  weights accessed via \texttt{ctx.get\_\allowbreak parameter} (such as \texttt{lm\_head.\allowbreak weight}) trigger a TP-group
  \texttt{all\_gather} (note that custom \texttt{Hook} functions appending to \texttt{ctx.saved} lists must guard on TP
  rank~0 to avoid $\tp\times$ list duplication during \texttt{\_merge\_\allowbreak hook\_\allowbreak results}). Under \pp, \texttt{install\_\allowbreak hooks}
  explicitly skips \texttt{PPMissing\allowbreak Layer} instances and the driver merges \texttt{captured\_\allowbreak states} and
  \texttt{hook\_\allowbreak results} across pipeline stages via \texttt{collective\_\allowbreak rpc}. Cross-stage parameters (e.g.,
  \texttt{lm\_head.\allowbreak weight} on the final stage needed by an early-layer logit lens) are supported by passing
  \texttt{prefetch\_\allowbreak params} at hook registration time, which broadcasts the parameter across stages into
  \texttt{ctx.\allowbreak \_prefetched}; only single-pass in-flight cross-stage activation dependencies remain unsupported.
\item \emph{\textbf{\interpengine}:} In v1.12.0 under \tp, layer-boundary residual capture, fixed/norm-scaled
  steering, \texttt{decode\_\allowbreak residuals} (which delegates vocabulary gathering to \vllm's native \texttt{compute\_\allowbreak logits}),
  and sharded intra-block attention and MLP captures (\texttt{vllm\_capture/\_tp.py}, which automatically \texttt{all\_gather}s
  \texttt{Width.HEADS} and \texttt{Width.NEURONS} tensors across TP ranks) all support $\tp > 1$. Cross-stage \pp merging is
  not implemented.
\item \emph{\textbf{\tlvllm}:} In v4.0.0 on its compiled single-prompt path (\texttt{enable\_\allowbreak batching=\allowbreak False}),
  the worker extension supports both \tp and \pp: it skips \texttt{is\_pp\_\allowbreak missing\_\allowbreak layer(module)} during hook
  attachment, deduplicates TP ranks while merging PP stage captures in \texttt{\_merge\_\allowbreak rank\_\allowbreak captures}, and gathers
  vocab-sharded or remote-stage parameters on the host via \texttt{\_gather\_\allowbreak param}. However, its batched request-scoped
  path (\texttt{enable\_\allowbreak batching=\allowbreak True}) explicitly raises an error whenever $\tp > 1$ or $\pp > 1$.
\item \emph{\textbf{\vllmhook} and \textbf{\mia}:} Layer-boundary residual capture
  (\texttt{probe\_\allowbreak hidden\_\allowbreak states}) and last-token steering (\texttt{steer\_\allowbreak hook\_act}) work under \tp because residual
  streams are replicated post-all-reduce; for sharded tensors, \vllmhook v0.2.0 collects only rank~0 (\texttt{outputs[0]}),
  whereas \mia v1.0.1 exports rank-local safetensor shards under \texttt{tp\_rank\_<r>/} for offline merge. Cross-stage
  \pp, CP, and disaggregated PD migration are not supported.
\end{itemize}

\clearpage
\onecolumn
\section{Literature Survey Catalog}
\label{sec:app-survey-catalog}
\setcounter{table}{0}

The following table lists the 156 surveyed papers and reports, their core methods, and their
classification by operation, workload, and atomic primitive. The fit column indicates whether the
classified workflow fits the survey's ten atomic capabilities. Paper titles link to their primary
sources. The machine-readable catalog additionally records evidence locations and audit notes.

\begingroup
\scriptsize
\setlength{\tabcolsep}{3pt}
\renewcommand{\arraystretch}{1.13}
\begin{longtable}{@{}>{\raggedright\arraybackslash}p{.24\textwidth}>{\raggedright\arraybackslash}p{.43\textwidth}>{\raggedright\arraybackslash}p{.27\textwidth}@{}}
\caption{Surveyed works, their core methods, and taxonomy classifications. The fit column reports coverage by the ten atomic capabilities. Paper titles link to their sources.}\label{tab:app-survey-catalog}\\
\toprule Paper & Core method & Classification \\ \midrule
\endfirsthead
\multicolumn{3}{@{}l}{\tablename~\thetable\ (continued)}\\
\toprule Paper & Core method & Classification \\ \midrule
\endhead
\midrule\multicolumn{3}{r@{}}{Continued on next page}\\
\endfoot
\bottomrule
\endlastfoot
\href{https://aclanthology.org/P17-1080/}{What do Neural Machine Translation Models Learn about Morphology?}\newline ACL 2017 & The authors run trained neural machine translation models to extract word representations from encoder and decoder layers, then train classifiers to predict part-of-speech and morphological tags from those representations. & \textbf{Operations:} Record\newline \textbf{Workloads:} W\_UNMAPPED\newline \textbf{Primitives:} P\_OTHER\newline \textbf{Fit:} PARTIAL \\ \midrule
\href{https://aclanthology.org/D18-1179.pdf}{Dissecting Contextual Word Embeddings: Architecture and Representation}\newline EMNLP 2018 & Frozen bidirectional language model representations from different layers and architectures are evaluated on word and span linguistic tasks. & \textbf{Operations:} Record\newline \textbf{Workloads:} W12, W\_UNMAPPED\newline \textbf{Primitives:} P8, P\_OTHER\newline \textbf{Fit:} PARTIAL \\ \midrule
\href{https://aclanthology.org/W19-4828.pdf}{What Does BERT Look at? An Analysis of BERT's Attention}\newline BlackboxNLP 2019 & BERT per-head attention weights are analyzed over inputs; a separate classifier combines attention weights to predict syntactic relations. & \textbf{Operations:} Record\newline \textbf{Workloads:} W11\newline \textbf{Primitives:} P9\newline \textbf{Fit:} YES \\ \midrule
\href{https://aclanthology.org/D19-1006.pdf}{How Contextual are Contextualized Word Representations? Comparing the Geometry of BERT, ELMo, and GPT-2 Embeddings}\newline EMNLP-IJCNLP 2019 & Layerwise ELMo, BERT and GPT-2 vectors across contexts are compared using cosine similarity and variance analyses. & \textbf{Operations:} Record\newline \textbf{Workloads:} W12, W\_UNMAPPED\newline \textbf{Primitives:} P8, P\_OTHER\newline \textbf{Fit:} PARTIAL \\ \midrule
\href{https://aclanthology.org/D19-1275.pdf}{Designing and Interpreting Probes with Control Tasks}\newline EMNLP-IJCNLP 2019 & ELMo representations feed classifiers for linguistic and random-label control tasks. & \textbf{Operations:} Record\newline \textbf{Workloads:} W12\newline \textbf{Primitives:} P8\newline \textbf{Fit:} YES \\ \midrule
\href{https://aclanthology.org/N19-1419.pdf}{A Structural Probe for Finding Syntax in Word Representations}\newline NAACL 2019 & ELMo and BERT token representations feed a learned linear transformation whose distances predict dependency structure. & \textbf{Operations:} Record\newline \textbf{Workloads:} W12\newline \textbf{Primitives:} P8\newline \textbf{Fit:} YES \\ \midrule
\href{https://aclanthology.org/P19-1356.pdf}{What Does BERT Learn about the Structure of Language?}\newline ACL 2019 & BERT layer representations are evaluated on diagnostic linguistic tasks. & \textbf{Operations:} Record\newline \textbf{Workloads:} W12\newline \textbf{Primitives:} P8\newline \textbf{Fit:} YES \\ \midrule
\href{https://aclanthology.org/W19-4825.pdf}{Open Sesame: Getting inside BERT's Linguistic Knowledge}\newline BlackboxNLP 2019 & BERT token representations are evaluated with diagnostic classifiers and attention patterns examined for linguistic dependencies. & \textbf{Operations:} Record\newline \textbf{Workloads:} W11, W12\newline \textbf{Primitives:} P8, P9\newline \textbf{Fit:} YES \\ \midrule
\href{https://aclanthology.org/N19-1112.pdf}{Linguistic Knowledge and Transferability of Contextual Representations}\newline NAACL 2019 & Frozen contextual states from ELMo, OpenAI transformer, and BERT are evaluated using linear probes on sixteen linguistic tasks. & \textbf{Operations:} Record\newline \textbf{Workloads:} W12, W\_UNMAPPED\newline \textbf{Primitives:} P8, P\_OTHER\newline \textbf{Fit:} PARTIAL \\ \midrule
\href{https://aclanthology.org/P19-1452.pdf}{BERT Rediscovers the Classical NLP Pipeline}\newline ACL 2019 & Layerwise BERT representations feed edge probing classifiers for linguistic tasks. & \textbf{Operations:} Record\newline \textbf{Workloads:} W12\newline \textbf{Primitives:} P8\newline \textbf{Fit:} YES \\ \midrule
\href{https://aclanthology.org/W19-4808.pdf}{Analyzing the Structure of Attention in a Transformer Language Model}\newline BlackboxNLP 2019 & GPT-2 per-head attention weights are compared with syntactic relations and positions. & \textbf{Operations:} Record\newline \textbf{Workloads:} W11\newline \textbf{Primitives:} P9, P\_OTHER\newline \textbf{Fit:} PARTIAL \\ \midrule
\href{https://aclanthology.org/2020.coling-main.450.pdf}{Classifier Probes May Just Learn from Linear Context Features}\newline COLING 2020 & Contextual token vectors from BERT and ELMo train classifiers predicting neighboring words. & \textbf{Operations:} Record\newline \textbf{Workloads:} W12\newline \textbf{Primitives:} P8\newline \textbf{Fit:} YES \\ \midrule
\href{https://aclanthology.org/2020.coling-main.65.pdf}{Linguistic Profiling of a Neural Language Model}\newline COLING 2020 & BERT sentence representations before and after fine-tuning are analyzed with linguistic feature classifiers. & \textbf{Operations:} Record\newline \textbf{Workloads:} W12\newline \textbf{Primitives:} P8\newline \textbf{Fit:} YES \\ \midrule
\href{https://aclanthology.org/2020.acl-main.420.pdf}{Information-Theoretic Probing for Linguistic Structure}\newline ACL 2020 & Extract multilingual BERT representations for POS and dependency-label probing; fit auxiliary probes to compare information estimates against static fastText and one-hot controls. & \textbf{Operations:} Record\newline \textbf{Workloads:} W12\newline \textbf{Primitives:} P8\newline \textbf{Fit:} YES \\ \midrule
\href{https://aclanthology.org/2020.emnlp-main.15.pdf}{Intrinsic Probing through Dimension Selection}\newline EMNLP 2020 & BERT representations are examined with a decomposable Gaussian probe and selected representation dimensions. & \textbf{Operations:} Record\newline \textbf{Workloads:} W12\newline \textbf{Primitives:} P8\newline \textbf{Fit:} YES \\ \midrule
\href{https://aclanthology.org/2020.emnlp-main.14.pdf}{Information-Theoretic Probing with Minimum Description Length}\newline EMNLP 2020 & Probes predict linguistic labels from pretrained representations and variational and online coding estimate the description length of the labels. & \textbf{Operations:} Record\newline \textbf{Workloads:} W12\newline \textbf{Primitives:} P8\newline \textbf{Fit:} YES \\ \midrule
\href{https://aclanthology.org/2020.findings-emnlp.109.pdf}{Quantifying the Contextualization of Word Representations with Semantic Class Probing}\newline EMNLP Findings 2020 & BERT contextual token representations train semantic class probes. & \textbf{Operations:} Record\newline \textbf{Workloads:} W12\newline \textbf{Primitives:} P8\newline \textbf{Fit:} YES \\ \midrule
\href{https://aclanthology.org/2021.eacl-main.264.pdf}{Attention Can Reflect Syntactic Structure (If You Let It)}\newline EACL 2021 & Multilingual BERT attention weights are used to decode dependency trees across languages. & \textbf{Operations:} Record\newline \textbf{Workloads:} W11\newline \textbf{Primitives:} P9\newline \textbf{Fit:} YES \\ \midrule
\href{https://aclanthology.org/2022.acl-long.129.pdf}{Probing as Quantifying Inductive Bias}\newline ACL 2022 & Contextual representations including BERT are input to supervised probes for linguistic properties. & \textbf{Operations:} Record\newline \textbf{Workloads:} W12\newline \textbf{Primitives:} P8\newline \textbf{Fit:} YES \\ \midrule
\href{https://aclanthology.org/2023.findings-emnlp.68.pdf}{The Internal State of an LLM Knows When It's Lying}\newline EMNLP Findings 2023 & A classifier is trained on LLM hidden states while reading or generating statements to predict truthfulness. & \textbf{Operations:} Record\newline \textbf{Workloads:} W12\newline \textbf{Primitives:} P8\newline \textbf{Fit:} YES \\ \midrule
\href{https://arxiv.org/html/2303.08112}{Eliciting Latent Predictions from Transformers with the Tuned Lens}\newline Influential academic preprint, 2023 & Affine translators map intermediate hidden states into the final basis and unembedding converts them to logits. Causal fidelity experiments intervene on residual directions. & \textbf{Operations:} Record, Readout, Edit\newline \textbf{Workloads:} W12, W1, W2, W5\newline \textbf{Primitives:} P8, P1, P2, P6\newline \textbf{Fit:} YES \\ \midrule
\href{https://arxiv.org/pdf/2212.03827}{Discovering Latent Knowledge in Language Models Without Supervision}\newline ICLR 2023 & Contrast-consistent search trains a probe on paired language model activations for statements and their negations without truth labels. & \textbf{Operations:} Record\newline \textbf{Workloads:} W12\newline \textbf{Primitives:} P8\newline \textbf{Fit:} YES \\ \midrule
\href{https://jmlr.org/papers/volume24/23-0074/23-0074.pdf}{Discovering Salient Neurons in Deep NLP Models}\newline Journal of Machine Learning Research 24(362), 2023 & Extract pretrained language-model activations as static features, fit diagnostic classifiers, rank neurons by classifier weights and validate the ranking by masking the held-out feature vectors. & \textbf{Operations:} Record\newline \textbf{Workloads:} W12\newline \textbf{Primitives:} P8\newline \textbf{Fit:} YES \\ \midrule
\href{https://openreview.net/pdf/cd8787a5ecedf8e47f8b2c6d02aec0cebc489589.pdf}{Finding Neurons in a Haystack: Case Studies with Sparse Probing}\newline Transactions on Machine Learning Research 2023 & Sparse linear probes select MLP neurons associated with human-interpretable features; case studies compare probe sparsity across language models. & \textbf{Operations:} Record, Edit\newline \textbf{Workloads:} W\_UNMAPPED, W5\newline \textbf{Primitives:} P\_OTHER, P5\newline \textbf{Fit:} PARTIAL \\ \midrule
\href{https://aclanthology.org/2023.conll-1.37.pdf}{Future Lens: Anticipating Subsequent Tokens from a Single Hidden State}\newline CoNLL 2023 & Linear predictors decode future-token information; the main method transplants a source hidden state into a fixed or learned target prompt and uses downstream model computation to predict future tokens. & \textbf{Operations:} Readout, Edit\newline \textbf{Workloads:} W1, W2, W6\newline \textbf{Primitives:} P1, P2, P3\newline \textbf{Fit:} YES \\ \midrule
\href{https://arxiv.org/html/2310.16270}{Attention Lens: A Tool for Mechanistically Interpreting the Attention Head Information Retrieval Mechanism}\newline University of Chicago / Argonne National Laboratory, arXiv preprint (2023) & Learned attention-head-specific linear transformations map head outputs to vocabulary predictions, then are evaluated and used to inspect information retrieval. & \textbf{Operations:} Readout\newline \textbf{Workloads:} W2\newline \textbf{Primitives:} P2\newline \textbf{Fit:} YES \\ \midrule
\href{https://aclanthology.org/2024.acl-long.263.pdf}{Spectral Filters, Dark Signals, and Attention Sinks}\newline ACL 2024 & Spectral filters project residual signals onto singular-vector bands; spectroscopy examines layerwise vocabulary signals and filter interventions test effects on loss and attention. & \textbf{Operations:} Readout, Edit\newline \textbf{Workloads:} W1, W6, W4\newline \textbf{Primitives:} P1, P2, P6, P10\newline \textbf{Fit:} YES \\ \midrule
\href{https://arxiv.org/html/2403.10949}{SelfIE: Self-Interpretation of Large Language Model Embeddings}\newline ICML 2024 & A modified forward pass inserts an internal embedding into an interpretation prompt and generates a natural-language interpretation. & \textbf{Operations:} Edit, Gradient\newline \textbf{Workloads:} W6, W7, W\_UNMAPPED\newline \textbf{Primitives:} P3, P10, P7, P\_OTHER\newline \textbf{Fit:} PARTIAL \\ \midrule
\href{https://arxiv.org/html/2401.06102}{Patchscopes: A Unifying Framework for Inspecting Hidden Representations of Language Models}\newline ICML 2024 & A source hidden state is inserted into a target prompt in the same or another model; the target can generate text describing that state. & \textbf{Operations:} Edit\newline \textbf{Workloads:} W6, W7\newline \textbf{Primitives:} P3, P10\newline \textbf{Fit:} YES \\ \midrule
\href{https://proceedings.iclr.cc/paper_files/paper/2024/file/0a6059857ae5c82ea9726ee9282a7145-Paper-Conference.pdf}{Language Models Represent Space and Time}\newline ICLR 2024 & The method saves layer residual states for entity-name tokens and fits spatial/temporal probes offline. Appendix B then pins individual MLP neurons to swept values or zero during fresh model runs and measures next-token prediction changes. & \textbf{Operations:} Record, Edit\newline \textbf{Workloads:} W12, W5\newline \textbf{Primitives:} P5, P8\newline \textbf{Fit:} YES \\ \midrule
\href{https://proceedings.iclr.cc/paper_files/paper/2024/file/2b6d7285306fe896fca9b2e9a02ff6ec-Paper-Conference.pdf}{Linearity of Relation Decoding in Transformer Language Models}\newline ICLR 2024 & The authors use subject and output representations and their Jacobian to construct first-order relation decoders, evaluating decoded relational predictions. & \textbf{Operations:} Gradient, Record, Readout, Edit\newline \textbf{Workloads:} W10, W2, W6\newline \textbf{Primitives:} P7, P\_OTHER, P2, P1, P6\newline \textbf{Fit:} PARTIAL \\ \midrule
\href{https://aclanthology.org/2024.findings-naacl.296.pdf}{DecoderLens: Layerwise Interpretation of Encoder-Decoder Transformers}\newline NAACL Findings 2024 & A decoder cross-attends intermediate encoder states and produces interpretable sequences for several tasks. & \textbf{Operations:} Edit\newline \textbf{Workloads:} W7, W\_UNMAPPED\newline \textbf{Primitives:} P3, P10, P\_OTHER\newline \textbf{Fit:} PARTIAL \\ \midrule
\href{https://openreview.net/pdf?id=nGCMLATBit}{Eliciting Latent Knowledge from ``Quirky'' Language Models}\newline COLM 2024 & Language model hidden activations on labeled questions are used to train and evaluate linear probes and an anomaly detection method. & \textbf{Operations:} Record\newline \textbf{Workloads:} W12\newline \textbf{Primitives:} P8\newline \textbf{Fit:} YES \\ \midrule
\href{https://arxiv.org/pdf/2310.06824}{The Geometry of Truth: Emergent Linear Structure in Large Language Model Representations of True/False Datasets}\newline COLM 2024 & The authors visualize and probe hidden states for truth and intervene on learned truth directions to test effects on outputs. & \textbf{Operations:} Record, Readout, Edit\newline \textbf{Workloads:} W12, W3\newline \textbf{Primitives:} P8, P2, P6\newline \textbf{Fit:} YES \\ \midrule
\href{https://aclanthology.org/2024.lrec-main.840.pdf}{Jump to Conclusions: Short-Cutting Transformers with Linear Transformations}\newline LREC-COLING 2024 & Learned linear shortcuts map intermediate GPT-2 and BERT hidden states to final-layer representations for early predictions and module approximations. & \textbf{Operations:} Readout\newline \textbf{Workloads:} W2, W1, W\_UNMAPPED\newline \textbf{Primitives:} P2, P1, P\_OTHER\newline \textbf{Fit:} PARTIAL \\ \midrule
\href{https://arxiv.org/html/2607.15495}{Verbalizable Representations Form a Global Workspace in Language Models}\newline Anthropic research preprint (2026) & Jacobians from residual states to output vocabulary are averaged into a linear lens. Lens directions are inspected and intervened on across positions, including during generation. & \textbf{Operations:} Gradient, Record, Readout, Edit\newline \textbf{Workloads:} W10, W1, W2, W6, W5, W4\newline \textbf{Primitives:} P1, P2, P6, P7, P10, P\_OTHER\newline \textbf{Fit:} PARTIAL \\ \midrule
\href{https://proceedings.neurips.cc/paper_files/paper/2019/file/2c601ad9d2ff9bc8b282670cdd54f69f-Paper.pdf}{Are Sixteen Heads Really Better than One?}\newline NeurIPS 2019 & Ablate attention heads in BERT and translation models, evaluate performance and use gradient-derived importance to iteratively prune heads. & \textbf{Operations:} Edit, Gradient\newline \textbf{Workloads:} W5\newline \textbf{Primitives:} P5, P7\newline \textbf{Fit:} YES \\ \midrule
\href{https://aclanthology.org/P19-1580.pdf}{Analyzing Multi-Head Self-Attention: Specialized Heads Do the Heavy Lifting, the Rest Can Be Pruned}\newline ACL 2019 & Analyze encoder head attention patterns and layer-wise relevance in Transformer machine translation, then train differentiable stochastic head gates and prune heads to test their importance. & \textbf{Operations:} Record, Edit, Gradient\newline \textbf{Workloads:} W11, W5, W\_UNMAPPED\newline \textbf{Primitives:} P9, P5, P7, P\_OTHER\newline \textbf{Fit:} PARTIAL \\ \midrule
\href{https://aclanthology.org/2020.acl-main.385.pdf}{Quantifying Attention Flow in Transformers}\newline ACL 2020 & Extract transformer attention matrices and compute rollout and max-flow over them, then compare with input-ablation and gradient importance. & \textbf{Operations:} Record, Gradient\newline \textbf{Workloads:} W11, W\_UNMAPPED\newline \textbf{Primitives:} P9, P7\newline \textbf{Fit:} YES \\ \midrule
\href{https://proceedings.neurips.cc/paper/2021/file/4f5c422f4d49a5a807eda27434231040-Paper.pdf}{Causal Abstractions of Neural Networks}\newline NeurIPS 2021 & Align BERT representations to variables in a symbolic causal model and swap source-example representations into base examples to test interchange intervention agreement. & \textbf{Operations:} Edit\newline \textbf{Workloads:} W6\newline \textbf{Primitives:} P6\newline \textbf{Fit:} YES \\ \midrule
\href{https://aclanthology.org/2021.emnlp-main.446.pdf}{Transformer Feed-Forward Layers Are Key-Value Memories}\newline EMNLP 2021 & Run a transformer language model on text and analyze high-activation FFN memory coefficients and value distributions in vocabulary space. & \textbf{Operations:} Record\newline \textbf{Workloads:} W\_UNMAPPED\newline \textbf{Primitives:} P\_OTHER\newline \textbf{Fit:} PARTIAL \\ \midrule
\href{https://aclanthology.org/2022.emnlp-main.3.pdf}{Transformer Feed-Forward Layers Build Predictions by Promoting Concepts in the Vocabulary Space}\newline EMNLP 2022 & Project layer representations and FFN updates into vocabulary space; scale selected FFN sub-updates to steer GPT-2 and use sub-update signals for early exit. & \textbf{Operations:} Readout, Edit\newline \textbf{Workloads:} W1, W5, W4\newline \textbf{Primitives:} P1, P5, P10, P\_OTHER\newline \textbf{Fit:} PARTIAL \\ \midrule
\href{https://transformer-circuits.pub/2023/monosemantic-features/index.html}{Towards Monosemanticity: Decomposing Language Models With Dictionary Learning}\newline Anthropic Transformer Circuits Thread (2023) & The authors train a sparse dictionary on one-layer language-model MLP activations and intervene on selected feature coefficients while sampling text. The intervention changes the MLP activation consumed by the rest of the model. & \textbf{Operations:} Record, Readout, Edit\newline \textbf{Workloads:} W12, W2, W4\newline \textbf{Primitives:} P\_OTHER, P2, P5, P10, P6\newline \textbf{Fit:} PARTIAL \\ \midrule
\href{https://proceedings.neurips.cc/paper_files/paper/2024/file/20fdaf67581e6d7157376d1ed584040a-Paper-Conference.pdf}{Finding Transformer Circuits with Edge Pruning}\newline NeurIPS 2024 & Optimize differentiable edge masks in a disentangled residual stream, substituting corrupted-run activations for removed edges to find sparse circuits in GPT-2 and CodeLlama. & \textbf{Operations:} Readout, Edit, Gradient\newline \textbf{Workloads:} W6, W9\newline \textbf{Primitives:} P2, P6, P7, P\_OTHER\newline \textbf{Fit:} PARTIAL \\ \midrule
\href{https://arxiv.org/html/2412.06410}{BatchTopK Sparse Autoencoders}\newline Established interpretability group preprint (2024) & BatchTopK dictionaries are trained on GPT-2 and Gemma residual activations, then reconstruction quality and downstream cross-entropy degradation are measured. & \textbf{Operations:} Record, Readout, Edit\newline \textbf{Workloads:} W12, W2, W6\newline \textbf{Primitives:} P8, P2, P6\newline \textbf{Fit:} YES \\ \midrule
\href{https://proceedings.neurips.cc/paper_files/paper/2024/hash/2b8f4db0464cc5b6e9d5e6bea4b9f308-Abstract-Conference.html}{Transcoders Find Interpretable LLM Feature Circuits}\newline NeurIPS 2024 & Transcoders train on MLP inputs and outputs; circuit scores use cached activations, learned feature vectors, and attention OV weights. Fidelity is measured by replacing the MLP with the transcoder and measuring language-model loss. & \textbf{Operations:} Record, Readout, Edit\newline \textbf{Workloads:} W12, W2, W5\newline \textbf{Primitives:} P\_OTHER, P2, P5\newline \textbf{Fit:} PARTIAL \\ \midrule
\href{https://arxiv.org/html/2410.20526}{Llama Scope: Extracting Millions of Features from Llama-3.1-8B with Sparse Autoencoders}\newline Fudan NLP research preprint (2024) & Activations are generated online into GPU buffers to train SAEs, and the SAE is inserted at the corresponding model site to measure delta LM loss. & \textbf{Operations:} Readout, Edit\newline \textbf{Workloads:} W2, W6\newline \textbf{Primitives:} P2, P\_OTHER, P6\newline \textbf{Fit:} PARTIAL \\ \midrule
\href{https://arxiv.org/html/2309.08600}{Sparse Autoencoders Find Highly Interpretable Features in Language Models}\newline ICLR 2024 & The authors fit sparse dictionaries to language-model activations and patch selected dictionary feature values between clean and corrupted inputs to localize causal effects on indirect object identification. & \textbf{Operations:} Record, Readout, Edit\newline \textbf{Workloads:} W12, W2, W6\newline \textbf{Primitives:} P8, P2, P6, P\_OTHER\newline \textbf{Fit:} PARTIAL \\ \midrule
\href{https://arxiv.org/html/2408.05147}{Gemma Scope: Open Sparse Autoencoders Everywhere All At Once on Gemma 2}\newline BlackboxNLP 2024 & The authors train JumpReLU SAEs on Gemma 2 residual, attention and MLP output activations and evaluate reconstruction in the model. & \textbf{Operations:} Record, Readout, Edit\newline \textbf{Workloads:} W12, W2, W6\newline \textbf{Primitives:} P8, P\_OTHER, P2, P5, P6\newline \textbf{Fit:} PARTIAL \\ \midrule
\href{https://transformer-circuits.pub/2024/crosscoders/}{Sparse Crosscoders for Cross-Layer Features and Model Diffing}\newline Anthropic Transformer Circuits Thread (2024) & A crosscoder jointly decomposes activations from multiple layers or models; the authors train it on residual streams from Claude Sonnet and its base model to compare features. & \textbf{Operations:} Record\newline \textbf{Workloads:} W12\newline \textbf{Primitives:} P8, P\_OTHER\newline \textbf{Fit:} PARTIAL \\ \midrule
\href{https://papers.nips.cc/paper_files/paper/2024/hash/01772a8b0420baec00c4d59fe2fbace6-Abstract-Conference.html}{Improving Sparse Decomposition of Language Model Activations with Gated Sparse Autoencoders}\newline NeurIPS 2024 & The authors train gated sparse autoencoders on language-model activations and evaluate reconstruction by replacing a model activation with the autoencoder reconstruction in a forward pass. & \textbf{Operations:} Record, Readout, Edit\newline \textbf{Workloads:} W12, W2, W6\newline \textbf{Primitives:} P8, P2, P6, P\_OTHER\newline \textbf{Fit:} PARTIAL \\ \midrule
\href{https://arxiv.org/html/2407.14435}{Jumping Ahead: Improving Reconstruction Fidelity with JumpReLU Sparse Autoencoders}\newline Google DeepMind research preprint (2024) & JumpReLU SAEs are trained on Gemma 2 activations and their reconstruction fidelity is evaluated using language-model loss after substituting the reconstructed activation. & \textbf{Operations:} Record, Readout, Edit\newline \textbf{Workloads:} W12, W2, W6\newline \textbf{Primitives:} P8, P2, P6, P\_OTHER\newline \textbf{Fit:} PARTIAL \\ \midrule
\href{https://arxiv.org/html/2605.29358}{Scaling Monosemanticity: Extracting Interpretable Features from Claude 3 Sonnet}\newline Anthropic Transformer Circuits Thread (2024) & The authors train a sparse autoencoder on Claude 3 Sonnet residual-stream activations, then modify SAE features and reconstruct the residual to measure effects on generated behavior. & \textbf{Operations:} Record, Readout, Edit\newline \textbf{Workloads:} W12, W2, W4\newline \textbf{Primitives:} P8, P2, P6, P10\newline \textbf{Fit:} YES \\ \midrule
\href{https://proceedings.mlr.press/v267/bussmann25a.html}{Learning Multi-Level Features with Matryoshka Sparse Autoencoders}\newline ICML 2025 & Nested SAEs are trained on Gemma 2 residual activations; reconstruction is substituted back into the model and downstream loss is measured. & \textbf{Operations:} Record, Readout, Edit\newline \textbf{Workloads:} W12, W2, W6\newline \textbf{Primitives:} P8, P2, P6\newline \textbf{Fit:} YES \\ \midrule
\href{https://proceedings.neurips.cc/paper_files/paper/2025/file/764ff7477b8e24dbe01531f6791e8bdf-Paper-Conference.pdf}{A is for Absorption: Studying Feature Splitting and Absorption in Sparse Autoencoders}\newline NeurIPS 2025 & The authors analyze pretrained Gemma sparse-autoencoder features against first-letter labels, including feature ablations and sparse probes to diagnose absorption. & \textbf{Operations:} Readout, Edit\newline \textbf{Workloads:} W2, W5\newline \textbf{Primitives:} P2, P6\newline \textbf{Fit:} YES \\ \midrule
\href{https://papers.neurips.cc/paper_files/paper/2025/file/4569a868e7aa891248832ec08445d071-Paper-Conference.pdf}{Transferring Linear Features Across Language Models With Model Stitching}\newline NeurIPS 2025 & Fit affine maps between language-model residual streams, transfer SAE features and probes, and evaluate transferred steering vectors in language models. & \textbf{Operations:} Record, Readout, Edit\newline \textbf{Workloads:} W12, W2, W3\newline \textbf{Primitives:} P8, P2, P3\newline \textbf{Fit:} YES \\ \midrule
\href{https://aclanthology.org/2025.acl-long.229.pdf}{Unveiling Language-Specific Features in Large Language Models via Sparse Autoencoders}\newline ACL 2025 & The authors identify language-associated SAE directions, remove their projection from residual states in a forward pass, and use selected directions to improve language steering during generation. & \textbf{Operations:} Readout, Edit\newline \textbf{Workloads:} W2, W3, W4\newline \textbf{Primitives:} P2, P3, P6, P10\newline \textbf{Fit:} YES \\ \midrule
\href{https://aclanthology.org/2025.emnlp-main.1521/}{Sparse Autoencoder Features for Classifications and Transferability}\newline EMNLP 2025 & The paper extracts Gemma hidden states and pretrained SAE feature activations, pools those features over tokens, and trains classifiers on the resulting representations. & \textbf{Operations:} Readout\newline \textbf{Workloads:} W2\newline \textbf{Primitives:} P2\newline \textbf{Fit:} YES \\ \midrule
\href{https://arxiv.org/html/2406.04093}{Scaling and evaluating sparse autoencoders}\newline ICLR 2025 & The authors train TopK autoencoders on transformer activations and evaluate downstream loss when the reconstructed activation replaces the original model activation. & \textbf{Operations:} Record, Readout, Edit\newline \textbf{Workloads:} W12, W2, W6\newline \textbf{Primitives:} P8, P2, P6\newline \textbf{Fit:} YES \\ \midrule
\href{https://proceedings.mlr.press/v267/laptev25a.html}{Analyze Feature Flow to Enhance Interpretation and Steering in Language Models}\newline ICML 2025 & The authors match pretrained SAE decoder directions across layers and intervene on selected features to suppress or amplify themes in generated text. & \textbf{Operations:} Readout, Edit\newline \textbf{Workloads:} W2, W4\newline \textbf{Primitives:} P2, P10, P6\newline \textbf{Fit:} YES \\ \midrule
\href{https://transformer-circuits.pub/2025/attribution-graphs/biology.html}{On the Biology of a Large Language Model}\newline Anthropic Transformer Circuits Thread (2025) & The authors analyze Claude using a cross-layer-transcoder replacement model and attribution graphs, then inhibit selected features to test the predicted causal paths. & \textbf{Operations:} Record, Readout, Edit, Gradient\newline \textbf{Workloads:} W12, W2, W8, W5\newline \textbf{Primitives:} P\_OTHER, P2, P7, P6\newline \textbf{Fit:} PARTIAL \\ \midrule
\href{https://arxiv.org/html/2403.19647}{Sparse Feature Circuits: Discovering and Editing Interpretable Causal Graphs in Language Models}\newline ICLR 2025 & The authors insert sparse dictionaries in a language model, use gradient-based attribution to score feature edges, and ablate selected features to test and modify behavior. & \textbf{Operations:} Record, Readout, Edit, Gradient\newline \textbf{Workloads:} W12, W2, W8, W5\newline \textbf{Primitives:} P8, P\_OTHER, P2, P7, P5, P6\newline \textbf{Fit:} PARTIAL \\ \midrule
\href{https://transformer-circuits.pub/2025/crosscoder-diffing-update/}{Insights on Crosscoder Model Diffing}\newline Anthropic Transformer Circuits Thread (2025) & A crosscoder jointly encodes activations from a base and fine-tuned Claude-like language model to study shared and model-exclusive features; the authors change the feature-training objective to improve the decomposition. & \textbf{Operations:} Record\newline \textbf{Workloads:} W12\newline \textbf{Primitives:} P8\newline \textbf{Fit:} YES \\ \midrule
\href{https://arxiv.org/abs/2411.11296}{Steering Language Model Refusal with Sparse Autoencoders}\newline ICML 2025 Actionable Interpretability Workshop & The authors identify refusal-related SAE features in Phi-3 Mini, then clamp feature activations during inference to influence generated responses. & \textbf{Operations:} Record, Readout, Edit\newline \textbf{Workloads:} W12, W2, W4\newline \textbf{Primitives:} P8, P2, P10, P6\newline \textbf{Fit:} YES \\ \midrule
\href{https://proceedings.mlr.press/v267/paulo25a.html}{Automatically Interpreting Millions of Features in Large Language Models}\newline ICML 2025 & The pipeline collects SAE feature activations on language-model text, generates candidate explanations, and compares outputs from interventions on selected features to score those explanations. & \textbf{Operations:} Readout, Edit\newline \textbf{Workloads:} W2, W4\newline \textbf{Primitives:} P2, P10, P6\newline \textbf{Fit:} YES \\ \midrule
\href{https://doi.org/10.1007/978-3-032-37676-3_11}{SAIF: A Sparse Autoencoder Framework for Interpreting and Steering Instruction Following of Language Models}\newline ECML PKDD 2026 & The authors identify instruction-related SAE features from language model activations and use their decoder directions to form a steering vector added to hidden states during generation. & \textbf{Operations:} Readout, Edit\newline \textbf{Workloads:} W2, W4\newline \textbf{Primitives:} P2, P3, P10\newline \textbf{Fit:} YES \\ \midrule
\href{https://papers.nips.cc/paper_files/paper/2020/file/92650b2e92217715fe312e6fa7b90d82-Paper.pdf}{Investigating Gender Bias in Language Models Using Causal Mediation Analysis}\newline NeurIPS 2020 & Runs original and counterfactual inputs and substitutes neuron or attention-head mediator values to measure indirect effects on predictions. & \textbf{Operations:} Edit\newline \textbf{Workloads:} W6\newline \textbf{Primitives:} P5\newline \textbf{Fit:} YES \\ \midrule
\href{https://transformer-circuits.pub/2021/framework/index.html}{A Mathematical Framework for Transformer Circuits}\newline Anthropic Transformer Circuits Thread (2021) & Studies trained one- and two-layer attention-only language models, inspecting attention patterns on repeated-token inputs and analyzing how attention heads compose. & \textbf{Operations:} Record\newline \textbf{Workloads:} W11\newline \textbf{Primitives:} P9\newline \textbf{Fit:} YES \\ \midrule
\href{https://www.alignmentforum.org/s/h95ayYYwMebGEYN5y/p/JvZhhzycHu2Yd57RN}{Causal Scrubbing: a method for rigorously testing interpretability hypotheses}\newline Redwood Research report (2022) & A proposed mechanism specifies conditional resampling of activations from matched examples; model components are replaced with these activations and behavioral preservation tests the hypothesis. & \textbf{Operations:} Edit\newline \textbf{Workloads:} W6\newline \textbf{Primitives:} P5, P6\newline \textbf{Fit:} YES \\ \midrule
\href{https://transformer-circuits.pub/2022/in-context-learning-and-induction-heads}{In-context Learning and Induction Heads}\newline Anthropic Transformer Circuits Thread (2022) & Ablates head outputs and, for pattern-preserving ablation, runs a first pass to save attention patterns and forces them in a second pass with a head zeroed. & \textbf{Operations:} Edit\newline \textbf{Workloads:} W5, W\_UNMAPPED\newline \textbf{Primitives:} P5, P\_OTHER\newline \textbf{Fit:} PARTIAL \\ \midrule
\href{https://openaipublic.blob.core.windows.net/neuron-explainer/paper/index.html}{Language models can explain neurons in language models}\newline OpenAI research report (2023) & Collects GPT-2 neuron activations on text; GPT-4 generates natural-language explanations from examples, simulates activations on held-out text, and scores agreement. & \textbf{Operations:} Record\newline \textbf{Workloads:} W\_UNMAPPED\newline \textbf{Primitives:} P\_OTHER\newline \textbf{Fit:} PARTIAL \\ \midrule
\href{https://arxiv.org/html/2304.14997}{Towards Automated Circuit Discovery for Mechanistic Interpretability}\newline NeurIPS 2023 & ACDC iteratively replaces connections with counterfactual activations or zero values and evaluates the resulting degradation, pruning edges to find a task circuit. & \textbf{Operations:} Edit\newline \textbf{Workloads:} W5, W6\newline \textbf{Primitives:} P5, P6\newline \textbf{Fit:} YES \\ \midrule
\href{https://aclanthology.org/2023.emnlp-main.751/}{Dissecting Recall of Factual Associations in Auto-Regressive Language Models}\newline EMNLP 2023 & Knocks out selected attention links between token positions at selected layers and measures the changes to factual predictions; it also decodes internal representations into vocabulary space. & \textbf{Operations:} Readout, Edit\newline \textbf{Workloads:} W1, W\_UNMAPPED\newline \textbf{Primitives:} P1, P\_OTHER\newline \textbf{Fit:} PARTIAL \\ \midrule
\href{https://arxiv.org/html/2304.05969}{Localizing Model Behavior with Path Patching}\newline arXiv preprint, Redwood Research (2023) & Runs alternative inputs and patches node or path activations while controlling other paths, then measures output effects to test localization hypotheses. & \textbf{Operations:} Edit\newline \textbf{Workloads:} W6\newline \textbf{Primitives:} P5, P6\newline \textbf{Fit:} YES \\ \midrule
\href{https://arxiv.org/pdf/2305.00586}{How does GPT-2 compute greater-than?: Interpreting mathematical abilities in a pre-trained language model}\newline NeurIPS 2023 & Iterative path patching replaces component inputs from counterfactual examples and measures changes in answer probabilities to identify head and MLP paths. & \textbf{Operations:} Edit\newline \textbf{Workloads:} W6\newline \textbf{Primitives:} P5, P6\newline \textbf{Fit:} YES \\ \midrule
\href{https://arxiv.org/pdf/2307.09458}{Does Circuit Analysis Interpretability Scale? Evidence from Multiple Choice Capabilities in Chinchilla}\newline Google DeepMind research preprint (2023) & Uses activation patching of heads and MLPs to localize multiple-choice behavior and visualizes value-weighted attention patterns of identified heads. & \textbf{Operations:} Edit, Record\newline \textbf{Workloads:} W6, W11\newline \textbf{Primitives:} P5, P9\newline \textbf{Fit:} YES \\ \midrule
\href{https://arxiv.org/html/2307.15771}{The Hydra Effect: Emergent Self-repair in Language Model Computations}\newline Google DeepMind research preprint (2023) & Compares output-head unembedding of layer contributions to interventions that zero or resample attention and MLP outputs, measuring compensation by later layers. & \textbf{Operations:} Readout, Edit\newline \textbf{Workloads:} W1, W5\newline \textbf{Primitives:} P1, P5\newline \textbf{Fit:} YES \\ \midrule
\href{https://arxiv.org/pdf/2211.00593}{Interpretability in the Wild: a Circuit for Indirect Object Identification in GPT-2 Small}\newline ICLR 2023 & Uses path patching and ablations of attention-head contributions across counterfactual runs to isolate components and interactions; visualizes attention patterns for name-mover heads. & \textbf{Operations:} Edit, Record\newline \textbf{Workloads:} W5, W6, W11\newline \textbf{Primitives:} P5, P6, P9\newline \textbf{Fit:} YES \\ \midrule
\href{https://aclanthology.org/2024.findings-emnlp.591/}{On the Similarity of Circuits across Languages: a Case Study on the Subject-verb Agreement Task}\newline Findings of EMNLP 2024 & Patches clean residual and attention-head activations into corrupted examples and intervenes using a subject-number direction; visualizes value-weighted attention heatmaps. & \textbf{Operations:} Edit, Record\newline \textbf{Workloads:} W3, W6, W11, W\_UNMAPPED\newline \textbf{Primitives:} P3, P5, P9, P\_OTHER\newline \textbf{Fit:} PARTIAL \\ \midrule
\href{https://proceedings.iclr.cc/paper_files/paper/2024/hash/2722a0ccf6acfe3d144fdbb0dedd80b5-Abstract-Conference.html}{Successor Heads: Recurring, Interpretable Attention Heads in the Wild}\newline ICLR 2024 & Trains an SAE on MLP0 activation representations to isolate numerical features, evaluates feature vector arithmetic through the head circuit, and mean- or resample-ablates head outputs on natural text. & \textbf{Operations:} Edit, Record\newline \textbf{Workloads:} W5, W\_UNMAPPED\newline \textbf{Primitives:} P5, P\_OTHER\newline \textbf{Fit:} PARTIAL \\ \midrule
\href{https://aclanthology.org/2024.findings-acl.576/}{Understanding and Patching Compositional Reasoning in LLMs}\newline Findings of ACL 2024 & Applies the vocabulary head to middle-layer states and computes an input-dependent replacement that suppresses intermediate answer logits, then investigates and edits attention modules to correct multi-hop reasoning. & \textbf{Operations:} Readout, Edit\newline \textbf{Workloads:} W1, W6, W\_UNMAPPED\newline \textbf{Primitives:} P1, P6, P\_OTHER\newline \textbf{Fit:} PARTIAL \\ \midrule
\href{https://aclanthology.org/2024.blackboxnlp-1.22/}{Copy Suppression: Comprehensively Understanding a Motif in Language Model Attention Heads}\newline BlackboxNLP 2024 & Projects intermediate representations to logits and tests a copy-suppression hypothesis with mean ablation and selective projection of source-token contributions to a head. & \textbf{Operations:} Readout, Edit\newline \textbf{Workloads:} W1, W5, W\_UNMAPPED\newline \textbf{Primitives:} P1, P5, P\_OTHER\newline \textbf{Fit:} PARTIAL \\ \midrule
\href{https://arxiv.org/html/2311.03658}{The Linear Representation Hypothesis and the Geometry of Large Language Models}\newline ICML 2024 & Constructs concept directions using counterfactual word pairs and tests concept measurement and steering in LLaMA-2 representations. & \textbf{Operations:} Record, Edit\newline \textbf{Workloads:} W12, W3\newline \textbf{Primitives:} P8, P3\newline \textbf{Fit:} YES \\ \midrule
\href{https://papers.nips.cc/paper_files/paper/2024/file/fb3ad59a84799bfb8d700e56d19c231b-Paper-Conference.pdf}{Analysing the Generalisation and Reliability of Steering Vectors}\newline NeurIPS 2024 & Builds steering vectors from contrastive activation differences and adds them to residual activations to test per-input reliability and generalization across prompt distributions. & \textbf{Operations:} Record, Edit\newline \textbf{Workloads:} W12, W3\newline \textbf{Primitives:} P8, P3\newline \textbf{Fit:} YES \\ \midrule
\href{https://proceedings.iclr.cc/paper_files/paper/2024/hash/06a52a54c8ee03cd86771136bc91eb1f-Abstract-Conference.html}{Towards Best Practices of Activation Patching in Language Models: Metrics and Methods}\newline ICLR 2024 & Compares clean and corrupted runs using either token replacement or Gaussian noise added to token embeddings, then restores selected MLP activations or attention-head outputs from the clean run across layers and positions. It also visualizes attention patterns under different corruption and patching settings. & \textbf{Operations:} Edit, Record\newline \textbf{Workloads:} W6, W11\newline \textbf{Primitives:} P5, P6, P9\newline \textbf{Fit:} YES \\ \midrule
\href{https://aclanthology.org/2025.acl-long.1536/}{Separating Tongue from Thought: Activation Patching Reveals Language-Agnostic Concept Representations in Transformers}\newline ACL 2025 & Replaces target-prompt hidden states with source translation-prompt states or their multilingual average, then evaluates translation and generates a multi-token definition after the intervention. & \textbf{Operations:} Edit\newline \textbf{Workloads:} W6, W7\newline \textbf{Primitives:} P6, P10\newline \textbf{Fit:} YES \\ \midrule
\href{https://aclanthology.org/2025.findings-acl.525/}{Reasoning Circuits in Language Models: A Mechanistic Interpretation of Syllogistic Inference}\newline Findings of ACL 2025 & Runs clean, corrupted, and intervened examples, patching residual and attention activations; tests discovered circuits by mean-ablating attention heads. & \textbf{Operations:} Edit\newline \textbf{Workloads:} W5, W6\newline \textbf{Primitives:} P5, P6\newline \textbf{Fit:} YES \\ \midrule
\href{https://aclanthology.org/2025.emnlp-main.1657/}{Discursive Circuits: How Do Language Models Understand Discourse Relations?}\newline EMNLP 2025 & Discovers discourse circuits using edge attribution patching: clean and counterfactual activations and backward gradients estimate the effect of substituting edges. & \textbf{Operations:} Edit, Gradient\newline \textbf{Workloads:} W6, W8\newline \textbf{Primitives:} P5, P6, P7\newline \textbf{Fit:} YES \\ \midrule
\href{https://aclanthology.org/2025.acl-long.727/}{Circuit Compositions: Exploring Modular Structures in Transformer-Based Language Models}\newline ACL 2025 & Learns a continuous sparse mask over frozen model activations with a differentiable objective, then applies the resulting component mask to test task circuits. & \textbf{Operations:} Edit, Gradient\newline \textbf{Workloads:} W5, W9\newline \textbf{Primitives:} P5, P7\newline \textbf{Fit:} YES \\ \midrule
\href{https://aclanthology.org/2025.emnlp-main.92/}{Interpretability Analysis of Arithmetic In-Context Learning in Large Language Models}\newline EMNLP 2025 & Patches MLP and attention outputs from counterfactual arithmetic demonstrations, uses logit-lens analysis and edge attribution gradients, and injects a derived function vector. & \textbf{Operations:} Readout, Edit, Gradient\newline \textbf{Workloads:} W1, W3, W6, W8\newline \textbf{Primitives:} P1, P3, P5, P7\newline \textbf{Fit:} YES \\ \midrule
\href{https://aclanthology.org/2025.acl-long.442/}{Circuit Stability Characterizes Language Model Generalization}\newline ACL 2025 & Computes edge attribution scores using interpolated activation interventions and backward gradients to compare circuits across inputs, including a multi-token task extension. & \textbf{Operations:} Edit, Gradient\newline \textbf{Workloads:} W\_UNMAPPED\newline \textbf{Primitives:} P5, P7\newline \textbf{Fit:} YES \\ \midrule
\href{https://proceedings.mlr.press/v306/karvonen26a.html}{Activation Oracles: Training and Evaluating LLMs as General-Purpose Activation Explainers}\newline ICML 2026 & Runs a target LM and injects its selected activations into a trained oracle LM at placeholder positions; the oracle generates natural-language answers to questions about the target activations. & \textbf{Operations:} Edit\newline \textbf{Workloads:} W6, W7\newline \textbf{Primitives:} P6, P10\newline \textbf{Fit:} YES \\ \midrule
\href{https://aclanthology.org/2026.acl-long.2078/}{Fine-Grained Analysis of Shared Syntactic Mechanisms in Language Models}\newline ACL 2026 & Patches attention and MLP activations between contrasted syntactic examples and compares those localizations with trained distributed alignment search subspaces. & \textbf{Operations:} Edit, Gradient\newline \textbf{Workloads:} W6, W9\newline \textbf{Primitives:} P5, P6, P7\newline \textbf{Fit:} YES \\ \midrule
\href{https://aclanthology.org/2026.conll-main.38/}{Mechanistic Interpretability of Animacy Effects on Structure Choice in GPT-2}\newline CoNLL 2026 & Fits a linear classifier to extracted noun-position hidden states and swaps residual activations between sentence pairs with different animacy to test changes in syntactic preference. & \textbf{Operations:} Edit, Record\newline \textbf{Workloads:} W6, W12\newline \textbf{Primitives:} P6, P8\newline \textbf{Fit:} YES \\ \midrule
\href{https://aclanthology.org/2020.acl-main.647.pdf}{Null It Out: Guarding Protected Attributes by Iterative Nullspace Projection}\newline ACL 2020 & BERT CLS representations are extracted and iteratively projected into classifier nullspaces before separate occupation classification. & \textbf{Operations:} Record\newline \textbf{Workloads:} W12\newline \textbf{Primitives:} P8\newline \textbf{Fit:} YES \\ \midrule
\href{https://aclanthology.org/2021.tacl-1.10.pdf}{Amnesic Probing: Behavioral Explanation with Amnesic Counterfactuals}\newline TACL 2021 & A labeled activation dataset fits an INLP projection; at inference the projection removes targeted information from an internal representation and subsequent layers continue. & \textbf{Operations:} Record, Edit\newline \textbf{Workloads:} W12, W6\newline \textbf{Primitives:} P8, P6\newline \textbf{Fit:} YES \\ \midrule
\href{https://aclanthology.org/2021.conll-1.15.pdf}{Counterfactual Interventions Reveal the Causal Effect of Relative Clause Representations on Agreement Prediction}\newline CoNLL 2021 & A classifier-derived subspace is used to construct counterfactual hidden representations, inserted back into a language model to measure agreement predictions. & \textbf{Operations:} Record, Edit\newline \textbf{Workloads:} W12, W6\newline \textbf{Primitives:} P8, P6\newline \textbf{Fit:} YES \\ \midrule
\href{https://aclanthology.org/2022.findings-acl.48.pdf}{Extracting Latent Steering Vectors from Pretrained Language Models}\newline ACL Findings 2022 & With the LM frozen, a steering vector added to hidden states is optimized by gradient descent against target sentence likelihood and reused during decoding. & \textbf{Operations:} Edit, Gradient\newline \textbf{Workloads:} W4, W\_UNMAPPED\newline \textbf{Primitives:} P3, P7, P10\newline \textbf{Fit:} YES \\ \midrule
\href{https://papers.nips.cc/paper_files/paper/2023/file/d066d21c619d0a78c5b557fa3291a8f4-Paper-Conference.pdf}{LEACE: Perfect linear concept erasure in closed form}\newline NeurIPS 2023 & LEACE fits affine concept-erasing projections to activations; concept scrubbing applies erasers sequentially across transformer layers and evaluates language-model behavior. & \textbf{Operations:} Record, Edit\newline \textbf{Workloads:} W12, W6\newline \textbf{Primitives:} P8, P6\newline \textbf{Fit:} YES \\ \midrule
\href{https://aclanthology.org/2023.findings-emnlp.624.pdf}{In-Context Learning Creates Task Vectors}\newline EMNLP Findings 2023 & An in-context demonstration run yields a final-position hidden vector, which is substituted at an intermediate layer into a separate query run. & \textbf{Operations:} Edit\newline \textbf{Workloads:} W6\newline \textbf{Primitives:} P3\newline \textbf{Fit:} YES \\ \midrule
\href{https://arxiv.org/html/2306.03341}{Inference-Time Intervention: Eliciting Truthful Answers from a Language Model}\newline NeurIPS 2023 & Attention-head output activations train truth probes to identify heads and directions. At every generated token selected heads are shifted by fixed vectors scaled using training-set standard deviations. & \textbf{Operations:} Record, Edit\newline \textbf{Workloads:} W12, W4\newline \textbf{Primitives:} P3, P5, P10, P\_OTHER\newline \textbf{Fit:} PARTIAL \\ \midrule
\href{https://arxiv.org/html/2308.10248}{Steering Language Models With Activation Engineering}\newline Influential academic preprint (2023) & ActAdd subtracts intermediate activations from paired prompts, then adds the resulting vectors to target prompt activations to steer continuation. & \textbf{Operations:} Edit\newline \textbf{Workloads:} W3\newline \textbf{Primitives:} P3, P6\newline \textbf{Fit:} YES \\ \midrule
\href{https://arxiv.org/html/2310.01405}{Representation Engineering: A Top-Down Approach to AI Transparency}\newline Influential academic preprint (Center for AI Safety) (2023) & Neural activity from contrastive stimuli is analyzed to obtain linear reading directions; reading and control use those directions to score and modify hidden states. & \textbf{Operations:} Record, Readout, Edit\newline \textbf{Workloads:} W12, W2, W3, W4\newline \textbf{Primitives:} P8, P2, P3, P10\newline \textbf{Fit:} YES \\ \midrule
\href{https://arxiv.org/html/2406.11717}{Refusal in Language Models Is Mediated by a Single Direction}\newline NeurIPS 2024 & Contrastive harmful and harmless prompt activations yield a refusal direction; directional ablation projects it out throughout the model, and addition tests sufficiency. & \textbf{Operations:} Record, Edit\newline \textbf{Workloads:} W12, W3, W4, W6\newline \textbf{Primitives:} P8, P3, P6, P10\newline \textbf{Fit:} YES \\ \midrule
\href{https://openreview.net/pdf/4abf59db0d3945d52d628ac696b8bde6c8e9c59d.pdf}{Steering Large Language Models using Conceptors: Improving Addition-Based Activation Engineering}\newline NeurIPS 2024 Foundation Model Interventions Workshop & A covariance-derived conceptor matrix is fitted from hidden activations, then multiplies new intermediate activations as a soft projection. & \textbf{Operations:} Record, Edit\newline \textbf{Workloads:} W12, W6\newline \textbf{Primitives:} P8, P6\newline \textbf{Fit:} YES \\ \midrule
\href{https://aclanthology.org/2024.acl-long.828.pdf}{Steering Llama 2 via Contrastive Activation Addition}\newline ACL 2024 & Average residual activation differences across contrastive examples form a steering vector added to answer-token states during generation. & \textbf{Operations:} Record, Edit\newline \textbf{Workloads:} W12, W4\newline \textbf{Primitives:} P8, P3, P10\newline \textbf{Fit:} YES \\ \midrule
\href{https://aclanthology.org/2024.findings-emnlp.479/}{Activation Scaling for Steering and Interpreting Language Models}\newline EMNLP Findings 2024 & Gradient optimization learns multipliers on selected model activations, which are then scaled in forward interventions. & \textbf{Operations:} Readout, Edit, Gradient\newline \textbf{Workloads:} W\_UNMAPPED\newline \textbf{Primitives:} P2, P5, P6, P7\newline \textbf{Fit:} YES \\ \midrule
\href{https://arxiv.org/html/2310.15213}{Function Vectors in Large Language Models}\newline ICLR 2024 & Average attention-head outputs across in-context examples are selected by causal mediation and summed into a function vector, which is added to a target residual state to induce task behavior. & \textbf{Operations:} Record, Edit\newline \textbf{Workloads:} W12, W6, W3\newline \textbf{Primitives:} P3, P5, P\_OTHER\newline \textbf{Fit:} PARTIAL \\ \midrule
\href{https://aclanthology.org/2025.findings-acl.674.pdf}{Improving Causal Interventions in Amnesic Probing with Mean Projection or LEACE}\newline ACL Findings 2025 & Mean projection and LEACE are fitted from labeled representations and applied to representations to assess causal probing changes. & \textbf{Operations:} Record, Edit\newline \textbf{Workloads:} W12, W6\newline \textbf{Primitives:} P8, P6\newline \textbf{Fit:} YES \\ \midrule
\href{https://proceedings.iclr.cc/paper_files/paper/2025/file/e2dd53601de57c773343a7cdf09fae1c-Paper-Conference.pdf}{Programming Refusal with Conditional Activation Steering}\newline ICLR 2025 & A condition vector is compared to the current hidden activation; when a similarity threshold is met, a behavior vector is added in subsequent generation passes. & \textbf{Operations:} Record, Readout, Edit\newline \textbf{Workloads:} W12, W2, W4\newline \textbf{Primitives:} P8, P2, P3, P6, P10\newline \textbf{Fit:} YES \\ \midrule
\href{https://arxiv.org/html/2410.12877}{Improving Instruction-Following in Language Models through Activation Steering}\newline ICLR 2025 & Average activation differences between prompts with and without instructions define a vector added to the residual stream during generation. & \textbf{Operations:} Record, Edit\newline \textbf{Workloads:} W12, W4\newline \textbf{Primitives:} P8, P3, P10\newline \textbf{Fit:} YES \\ \midrule
\href{https://proceedings.iclr.cc/paper_files/paper/2025/file/c4d26a95fd83f8e590f81c54ae670b5d-Paper-Conference.pdf}{Semantics-Adaptive Activation Intervention for LLMs via Dynamic Steering Vectors}\newline ICLR 2025 & Contrastive activation differences select a mask over heads, hidden states or neurons; inference scales selected elements of the current activation to generate a context-dependent intervention. & \textbf{Operations:} Record, Edit\newline \textbf{Workloads:} W12, W3\newline \textbf{Primitives:} P8, P5, P\_OTHER\newline \textbf{Fit:} PARTIAL \\ \midrule
\href{https://neurips.cc/virtual/2026/poster/152713}{Persona Vectors: Monitoring and Controlling Character Traits in Language Models}\newline NeurIPS 2026 & Contrastive trait rollouts provide residual activation differences for persona vectors; projections monitor traits and adding vectors during generation changes behavior. & \textbf{Operations:} Record, Readout, Edit\newline \textbf{Workloads:} W12, W2, W4\newline \textbf{Primitives:} P8, P2, P3, P10\newline \textbf{Fit:} YES \\ \midrule
\href{https://proceedings.iclr.cc/paper_files/paper/2026/hash/f66ce276436c4cd151535b03841ac713-Abstract-Conference.html}{PERSONA: Dynamic and Compositional Inference-Time Personality Control via Activation Vector Algebra}\newline ICLR 2026 & Contrastive activations yield personality vectors; context-dependent trait weights compose a steering vector added during generation. & \textbf{Operations:} Record, Edit\newline \textbf{Workloads:} W12, W4\newline \textbf{Primitives:} P8, P3, P10\newline \textbf{Fit:} YES \\ \midrule
\href{https://proceedings.mlr.press/v306/lu26g.html}{The Assistant Axis: Situating and Stabilizing the Default Persona of Language Models}\newline ICML 2026 & Role-vector activation differences define an Assistant Axis; a per-token projection measures drift and activation capping adjusts hidden states to keep their projection above a threshold. & \textbf{Operations:} Record, Readout, Edit\newline \textbf{Workloads:} W12, W2, W4\newline \textbf{Primitives:} P8, P2, P6, P10\newline \textbf{Fit:} YES \\ \midrule
\href{https://aclanthology.org/P17-1106.pdf}{Visualizing and Understanding Neural Machine Translation}\newline ACL 2017 & Run attention-based Chinese--English encoder-decoder translation and calculate relevance from hidden neurons to source and target context using layer-wise redistribution, visualizing model behavior and translation errors. & \textbf{Operations:} Record\newline \textbf{Workloads:} W\_UNMAPPED\newline \textbf{Primitives:} P\_OTHER\newline \textbf{Fit:} PARTIAL \\ \midrule
\href{https://aclanthology.org/2021.naacl-main.399.pdf}{Evaluating Saliency Methods for Neural Language Models}\newline NAACL 2021 & Evaluate vanilla gradient saliency, SmoothGrad and integrated gradients on LSTM, convolutional and transformer language models, comparing explanations to annotated plausibility and faithfulness benchmarks. & \textbf{Operations:} Edit, Gradient\newline \textbf{Workloads:} W\_UNMAPPED\newline \textbf{Primitives:} P6, P7\newline \textbf{Fit:} YES \\ \midrule
\href{https://aclanthology.org/2022.acl-long.581.pdf}{Knowledge Neurons in Pretrained Transformers}\newline ACL 2022 & For BERT factual predictions, integrated gradients are computed along a scaled internal feed-forward activation path, and selected neurons are suppressed or enhanced during forward passes. & \textbf{Operations:} Edit, Gradient\newline \textbf{Workloads:} W\_UNMAPPED, W5\newline \textbf{Primitives:} P5, P7\newline \textbf{Fit:} YES \\ \midrule
\href{https://arxiv.org/html/2202.05262}{Locating and Editing Factual Associations in GPT}\newline NeurIPS 2022 & Causal tracing restores clean states in a corrupted GPT run to localize fact recall; ROME optimizes a target activation and applies a rank-one update to MLP weights. & \textbf{Operations:} Edit, Gradient\newline \textbf{Workloads:} W6, W\_UNMAPPED\newline \textbf{Primitives:} P5, P6, P7, P\_OTHER\newline \textbf{Fit:} PARTIAL \\ \midrule
\href{https://arxiv.org/html/2110.11309}{Fast Model Editing at Scale}\newline ICLR 2022 & MEND computes a parameter gradient for a desired correction, transforms its low-rank factors using learned editor networks, and applies the resulting update to model weights. & \textbf{Operations:} Gradient\newline \textbf{Workloads:} W\_UNMAPPED\newline \textbf{Primitives:} P7, P\_OTHER\newline \textbf{Fit:} PARTIAL \\ \midrule
\href{https://arxiv.org/html/2307.03637}{Discovering Variable Binding Circuitry with Desiderata}\newline Bau Lab research preprint (2023) & The authors optimize a differentiable sparse mask controlling which LLaMA attention heads and MLP components are patched between examples to satisfy intervention desiderata. & \textbf{Operations:} Edit, Gradient\newline \textbf{Workloads:} W9, W6\newline \textbf{Primitives:} P5, P7\newline \textbf{Fit:} YES \\ \midrule
\href{https://aclanthology.org/2023.findings-acl.477.pdf}{Sequential Integrated Gradients: a simple but effective method for explaining language models}\newline Findings of ACL 2023 & The method interpolates each input word embedding from its baseline while holding other words fixed, then integrates gradients of the model prediction along each path. & \textbf{Operations:} Edit, Gradient\newline \textbf{Workloads:} W\_UNMAPPED\newline \textbf{Primitives:} P3, P7\newline \textbf{Fit:} YES \\ \midrule
\href{https://arxiv.org/pdf/2308.03296}{Studying Large Language Model Generalization with Influence Functions}\newline Anthropic research report (2023) & The authors compute query and training-example parameter gradients and apply approximate inverse curvature using EK-FAC to estimate which training examples influence model behavior. & \textbf{Operations:} Gradient, Record\newline \textbf{Workloads:} W\_UNMAPPED\newline \textbf{Primitives:} P7, P\_OTHER\newline \textbf{Fit:} PARTIAL \\ \midrule
\href{https://arxiv.org/html/2210.07229}{Mass-Editing Memory in a Transformer}\newline ICLR 2023 & MEMIT localizes a critical MLP layer range, computes desired activation targets for many facts, and updates multiple MLP weight matrices to install those associations. & \textbf{Operations:} Edit, Gradient\newline \textbf{Workloads:} W6, W\_UNMAPPED\newline \textbf{Primitives:} P5, P6, P7, P\_OTHER\newline \textbf{Fit:} PARTIAL \\ \midrule
\href{https://arxiv.org/html/2305.08809}{Interpretability at Scale: Identifying Causal Mechanisms in Alpaca}\newline NeurIPS 2023 & Boundless DAS trains both a rotation and subspace boundary while performing cross-example interventions on Alpaca activations, then evaluates causal alignment. & \textbf{Operations:} Edit, Gradient\newline \textbf{Workloads:} W9, W6\newline \textbf{Primitives:} P6, P7\newline \textbf{Fit:} YES \\ \midrule
\href{https://proceedings.mlr.press/v236/geiger24a/geiger24a.pdf}{Finding Alignments Between Interpretable Causal Variables and Distributed Neural Representations}\newline CLeaR 2024 & DAS learns a rotation of BERT hidden representations by differentiating through interchange interventions between paired examples; it evaluates the learned subspace swaps against a causal model. & \textbf{Operations:} Edit, Gradient\newline \textbf{Workloads:} W9, W6\newline \textbf{Primitives:} P6, P7\newline \textbf{Fit:} YES \\ \midrule
\href{https://arxiv.org/html/2403.14236}{A Unified Framework for Model Editing}\newline Findings of EMNLP 2024 & EMMET derives batched weight updates for factual associations and evaluates edited language models; the update targets actual weight matrices. & \textbf{Operations:} Gradient\newline \textbf{Workloads:} W\_UNMAPPED\newline \textbf{Primitives:} P7, P\_OTHER\newline \textbf{Fit:} PARTIAL \\ \midrule
\href{https://openreview.net/forum?id=TZ0CCGDcuT}{Have Faith in Faithfulness: Going Beyond Circuit Overlap When Finding Model Mechanisms}\newline COLM 2024 & EAP-IG integrates gradients along a clean-to-corrupted activation path to score edges, and tests discovered circuits by ablating outside edges. & \textbf{Operations:} Edit, Gradient\newline \textbf{Workloads:} W8, W6\newline \textbf{Primitives:} P7, P\_OTHER\newline \textbf{Fit:} PARTIAL \\ \midrule
\href{https://arxiv.org/html/2403.00745}{AtP*: An efficient and scalable method for localizing LLM behaviour to components}\newline Google DeepMind research report (2024) & AtP* uses clean and corrupted activations and backward derivatives to approximate node patch effects, then performs exact patches to verify selected candidates. & \textbf{Operations:} Edit, Gradient\newline \textbf{Workloads:} W8, W6\newline \textbf{Primitives:} P7, P5, P6\newline \textbf{Fit:} YES \\ \midrule
\href{https://arxiv.org/html/2310.10348}{Attribution Patching Outperforms Automated Circuit Discovery}\newline BlackboxNLP 2024 & Two prompt forward passes capture clean and corrupt component activations; a backward pass supplies gradients used to score graph edges, followed by circuit evaluation using edge replacement. & \textbf{Operations:} Edit, Gradient\newline \textbf{Workloads:} W8, W6\newline \textbf{Primitives:} P7, P5, P\_OTHER\newline \textbf{Fit:} PARTIAL \\ \midrule
\href{https://aclanthology.org/2024.emnlp-main.420.pdf}{Unveiling Factual Recall Behaviors of Large Language Models through Knowledge Neurons}\newline EMNLP 2024 & The authors identify knowledge neurons for facts using gradient attribution and modify their activations to test effects on multi-hop factual reasoning. & \textbf{Operations:} Edit, Gradient\newline \textbf{Workloads:} W\_UNMAPPED, W5\newline \textbf{Primitives:} P7, P5\newline \textbf{Fit:} YES \\ \midrule
\href{https://arxiv.org/html/2404.03592}{ReFT: Representation Finetuning for Language Models}\newline NeurIPS 2024 & LoReFT trains low-rank interventions on frozen-model hidden representations by backpropagating through the altered model; the learned intervention is then applied during task evaluation. & \textbf{Operations:} Edit, Gradient\newline \textbf{Workloads:} W9, W3\newline \textbf{Primitives:} P6, P7\newline \textbf{Fit:} YES \\ \midrule
\href{https://transformer-circuits.pub/2025/attribution-graphs/methods.html}{Circuit Tracing: Revealing Computational Graphs in Language Models}\newline Anthropic Transformer Circuits Thread (2025) & A cross-layer transcoder approximates MLP computations, and gradients in a prompt-local replacement model attribute contributions between features; selected features are intervened on to validate the graph. & \textbf{Operations:} Readout, Edit, Gradient, Record\newline \textbf{Workloads:} W12, W2, W8, W5\newline \textbf{Primitives:} P\_OTHER, P2, P7\newline \textbf{Fit:} PARTIAL \\ \midrule
\href{https://www.ijcai.org/proceedings/2025/0892.pdf}{Scalable Multi-Stage Influence Function for Large Language Models via Eigenvalue-Corrected Kronecker-Factored Parameterization}\newline IJCAI 2025 & The method estimates pretraining-data influence on a fine-tuned language model using gradients at both stages and EK-FAC approximations to curvature. & \textbf{Operations:} Gradient, Record\newline \textbf{Workloads:} W\_UNMAPPED\newline \textbf{Primitives:} P7, P\_OTHER\newline \textbf{Fit:} PARTIAL \\ \midrule
\href{https://proceedings.iclr.cc/paper_files/paper/2025/hash/65798a76cc176c29b6bfefe84b0a03ff-Abstract-Conference.html}{Scalable Influence and Fact Tracing for Large Language Model Pretraining}\newline ICLR 2025 & TrackStar computes parameter-gradient representations of training and query examples, using curvature approximations and stored encodings to retrieve influential pretraining data at scale. & \textbf{Operations:} Gradient, Record\newline \textbf{Workloads:} W\_UNMAPPED\newline \textbf{Primitives:} P7, P\_OTHER\newline \textbf{Fit:} PARTIAL \\ \midrule
\href{https://aclanthology.org/2025.acl-long.141.pdf}{Position-aware Automatic Circuit Discovery}\newline ACL 2025 & Position-aware attribution patching computes gradient-based edge scores separately by token position and evaluates circuits with position-sensitive edge interventions. & \textbf{Operations:} Edit, Gradient\newline \textbf{Workloads:} W8, W6\newline \textbf{Primitives:} P7, P\_OTHER\newline \textbf{Fit:} PARTIAL \\ \midrule
\href{https://proceedings.nips.cc/paper_files/paper/2025/hash/d029c97ee0db162c60f2ebc9cb93387e-Abstract-Conference.html}{EAP-GP: Mitigating Saturation Effect in Gradient-based Automated Circuit Identification}\newline NeurIPS 2025 & EAP-GP follows an adaptive gradient path between clean and corrupted inputs, repeatedly evaluating gradients to score circuit edges in GPT-2. & \textbf{Operations:} Edit, Gradient\newline \textbf{Workloads:} W8, W6\newline \textbf{Primitives:} P7, P\_OTHER\newline \textbf{Fit:} PARTIAL \\ \midrule
\href{https://arxiv.org/html/2601.22594}{Language Model Circuits Are Sparse in the Neuron Basis}\newline ICML 2026 & The authors use gradient attribution to rank MLP neurons for language-model circuits and evaluate their causal contribution by neuron interventions. & \textbf{Operations:} Edit, Gradient\newline \textbf{Workloads:} W8, W5\newline \textbf{Primitives:} P7, P5\newline \textbf{Fit:} YES \\ \midrule
\href{https://aclanthology.org/2024.acl-long.785/}{CausalGym: Benchmarking causal interpretability methods on linguistic tasks}\newline ACL 2024 & Tests causal localization across linguistic tasks with interchange interventions, learned rotations and linear probing on transformer states. & \textbf{Operations:} Record, Edit, Gradient\newline \textbf{Workloads:} W6, W9, W12\newline \textbf{Primitives:} P6, P7, P8\newline \textbf{Fit:} YES \\ \midrule
\href{https://papers.nips.cc/paper_files/paper/2024/hash/a8f7d43ae092d9a5295775eb17f3f4f7-Abstract-Datasets_and_Benchmarks_Track.html}{InterpBench: Semi-Synthetic Transformers for Evaluating Mechanistic Interpretability Techniques}\newline NeurIPS 2024 Datasets and Benchmarks Track & Constructs benchmark transformers using interchange intervention training and tests circuit discovery on their known circuits by intervention and comparison against ground truth. & \textbf{Operations:} Edit, Gradient\newline \textbf{Workloads:} W6, W\_UNMAPPED\newline \textbf{Primitives:} P6, P7, P\_OTHER\newline \textbf{Fit:} PARTIAL \\ \midrule
\href{https://aclanthology.org/2024.acl-long.470/}{RAVEL: Evaluating Interpretability Methods on Disentangling Language Model Representations}\newline ACL 2024 & Runs counterfactual prompts and interchanges featurized hidden-state subsets; MDAS learns a rotation by gradient optimization to isolate attributes. & \textbf{Operations:} Record, Readout, Edit, Gradient\newline \textbf{Workloads:} W2, W5, W6, W9, W12\newline \textbf{Primitives:} P2, P5, P6, P7, P8\newline \textbf{Fit:} YES \\ \midrule
\href{https://www.anthropic.com/research/probes-catch-sleeper-agents}{Simple probes can catch sleeper agents}\newline Anthropic Alignment Science report (2024) & Fits defection directions from contrastive prompt residuals and scores residual activations from backdoored model inputs to detect trigger-conditioned behavior. & \textbf{Operations:} Record\newline \textbf{Workloads:} W12\newline \textbf{Primitives:} P8\newline \textbf{Fit:} YES \\ \midrule
\href{https://arxiv.org/html/2407.04108}{Future Events as Backdoor Triggers: Investigating Temporal Vulnerabilities in LLMs}\newline arXiv, NYU interpretability research (2024) & Trains date probes from hidden states, applies them to detect future-event information, and adds a date direction to test effects on trigger behavior. & \textbf{Operations:} Record, Edit\newline \textbf{Workloads:} W3, W12\newline \textbf{Primitives:} P3, P8\newline \textbf{Fit:} YES \\ \midrule
\href{https://alignment.anthropic.com/2025/cheap-monitors/}{Cost-Effective Constitutional Classifiers via Representation Re-use}\newline Anthropic Alignment Science report (2025) & Fits prompt-level linear probes on hidden activations with mean, exponentially weighted or suffix aggregation; tests safety classification by applying them to the model's internal prompt representations. & \textbf{Operations:} Record, Readout\newline \textbf{Workloads:} W2, W12\newline \textbf{Primitives:} P2, P8\newline \textbf{Fit:} YES \\ \midrule
\href{https://proceedings.mlr.press/v267/goldowsky-dill25a.html}{Detecting Strategic Deception with Linear Probes}\newline ICML 2025 & Fits linear directions using contrastive hidden activations and scores token-level residual states from deceptive and honest responses. & \textbf{Operations:} Record\newline \textbf{Workloads:} W12, W13\newline \textbf{Primitives:} P8, P10\newline \textbf{Fit:} YES \\ \midrule
\href{https://proceedings.neurips.cc/paper_files/paper/2025/hash/105c4de1195135fae4974aa8c5e27bbf-Abstract-Conference.html}{Among Us: A Sandbox for Measuring and Detecting Agentic Deception}\newline NeurIPS 2025 & Evaluates linear probes and SAE features on activation traces from game agents and tests feature steering for deceptive behavior. & \textbf{Operations:} Record, Edit\newline \textbf{Workloads:} W4, W12\newline \textbf{Primitives:} P3, P8, P10\newline \textbf{Fit:} YES \\ \midrule
\href{https://arxiv.org/html/2503.09532}{SAEBench: A Comprehensive Benchmark for Sparse Autoencoders in Language Model Interpretability}\newline ICML 2025 & Evaluates pretrained SAE encoders on model activations and tests selected sparse features by zero ablation and reconstruction or downstream behavior. & \textbf{Operations:} Record, Readout, Edit\newline \textbf{Workloads:} W2, W5, W12\newline \textbf{Primitives:} P2, P5, P8\newline \textbf{Fit:} YES \\ \midrule
\href{https://arxiv.org/html/2506.10805}{Detecting High-Stakes Interactions with Activation Probes}\newline NeurIPS 2025 & Trains classifiers on labeled hidden activations and evaluates linear and attention-based probes that score high-stakes inputs. & \textbf{Operations:} Record, Readout\newline \textbf{Workloads:} W2, W12\newline \textbf{Primitives:} P2, P8\newline \textbf{Fit:} YES \\ \midrule
\href{https://arxiv.org/html/2504.13151}{MIB: A Mechanistic Interpretability Benchmark}\newline ICML 2025 & Evaluates circuit discovery with ablation, activation and attribution patching, and causal-variable localization through interchange interventions and learned feature masks. & \textbf{Operations:} Edit, Gradient\newline \textbf{Workloads:} W5, W6, W8, W9, W\_UNMAPPED\newline \textbf{Primitives:} P5, P6, P7\newline \textbf{Fit:} YES \\ \midrule
\href{https://arxiv.org/html/2501.17148}{AxBench: Steering LLMs? Even Simple Baselines Outperform Sparse Autoencoders}\newline ICML 2025 & Compares concept detectors on hidden states and intervenes on representations while generating responses, including learned low-rank representation finetuning baselines. & \textbf{Operations:} Readout, Edit, Gradient\newline \textbf{Workloads:} W2, W4, W9\newline \textbf{Primitives:} P2, P3, P6, P7, P10\newline \textbf{Fit:} YES \\ \midrule
\href{https://arxiv.org/html/2412.09565}{Obfuscated Activations Bypass LLM Latent-Space Defenses}\newline ICLR 2026 & Applies probes and latent-space detectors to intermediate states while optimizing attacks that preserve target behavior and evade the monitors. & \textbf{Operations:} Readout, Gradient\newline \textbf{Workloads:} W2, W\_UNMAPPED\newline \textbf{Primitives:} P2, P7, P\_OTHER\newline \textbf{Fit:} PARTIAL \\ \midrule
\href{https://www.goodfire.com/research/reward-hacking-activation-monitors}{Monitoring and Discovering Reward Hacking with Internal Representations during LLM Evaluations}\newline Goodfire research publication (2026) & Fits contrastive reward-hacking directions from model activations, monitors responses with them, and steers generation along the direction to test its causal effect. & \textbf{Operations:} Record, Readout, Edit\newline \textbf{Workloads:} W2, W4, W12\newline \textbf{Primitives:} P2, P3, P8, P10\newline \textbf{Fit:} YES \\ \midrule
\href{https://proceedings.iclr.cc/paper_files/paper/2026/hash/4f697305ef1f868ad77c3c0027989a6f-Abstract-Conference.html}{Constitutional Classifiers++: Efficient Production-Grade Defenses against Universal Jailbreaks}\newline ICLR 2026 & Uses linear probes on concatenated internal layers throughout generation, escalating flagged exchanges to an external classifier; evaluates the cascade on shadow production traffic. & \textbf{Operations:} Readout\newline \textbf{Workloads:} W2\newline \textbf{Primitives:} P2, P10\newline \textbf{Fit:} YES \\ \midrule
\href{https://arxiv.org/html/2601.11516}{Building Production-Ready Probes For Gemini}\newline Google DeepMind research publication (2026) & Trains and evaluates classifiers on Gemini internal activations for harmfulness and safety monitoring, including robustness and compute considerations. & \textbf{Operations:} Record, Readout\newline \textbf{Workloads:} W2, W12\newline \textbf{Primitives:} P2, P8\newline \textbf{Fit:} YES \\ \midrule
\href{https://proceedings.iclr.cc/paper_files/paper/2026/hash/5a829e299ebc1c1615ddb09e98fb6ce8-Abstract-Conference.html}{Beyond Linear Probes: Dynamic Safety Monitoring for Language Models}\newline ICLR 2026 & Trains polynomial classifiers on LLM hidden representations and evaluates them progressively or in an adaptive cascade to classify risky inputs. & \textbf{Operations:} Record\newline \textbf{Workloads:} W12\newline \textbf{Primitives:} P8\newline \textbf{Fit:} YES \\ \midrule
\href{https://arxiv.org/html/2603.04069}{Monitoring Emergent Reward Hacking During Generation via Internal Activations}\newline ICLR 2026 Principled Design for Trustworthy AI Workshop & Trains sparse autoencoders on residual activations and a linear classifier over standardized SAE features; scores per-token states for reward hacking during generation. & \textbf{Operations:} Record, Readout\newline \textbf{Workloads:} W2, W12, W13\newline \textbf{Primitives:} P2, P8, P10\newline \textbf{Fit:} YES \\ \midrule
\end{longtable}
\endgroup
  
\end{document}